\pdfoutput=1
\documentclass{article}

\let\savedaddcontentsline\addcontentsline
\PassOptionsToPackage{table,dvipsnames,svgnames}{xcolor}

\usepackage[utf8]{inputenc}
\usepackage[T1]{fontenc}
\usepackage{microtype}
\usepackage{graphicx}
\usepackage{booktabs}
\usepackage{multirow}
\usepackage{tabularx}
\usepackage{colortbl}
\usepackage{array}
\usepackage{enumitem}
\usepackage{listings}
\usepackage{pifont}
\usepackage{nicefrac}
\usepackage{titletoc}
\usepackage[most]{tcolorbox}
\usepackage[colorlinks=true,linkcolor=RoyalBlue,citecolor=RoyalBlue,urlcolor=RoyalBlue,linktoc=all]{hyperref}

\usepackage[preprint]{icml2026}
\hypersetup{pdfsubject={Preprint}}
\renewcommand{\today}{December 28, 2026}
\usepackage{amsmath,amssymb,amsfonts,amsthm,mathtools,bm}

\definecolor{SDGray}{gray}{0.44}
\definecolor{OursRow}{HTML}{EAF4F0}
\definecolor{ZoneRow}{HTML}{F3F5F8}
\definecolor{app_blue}{HTML}{2E5478}
\definecolor{propText}{HTML}{2E5478}
\definecolor{propBack}{HTML}{F3F6FA}
\definecolor{defText}{HTML}{3B6E5C}
\definecolor{defBack}{HTML}{F2F7F4}
\definecolor{sageMark}{HTML}{2E7D63}
\definecolor{terraMark}{HTML}{B05646}
\definecolor{codebg}{HTML}{F8F9FA}
\definecolor{codeframe}{HTML}{D0D7DE}

\newcommand{\sd}[1]{\textcolor{SDGray}{\ensuremath{_{\pm#1}}}}
\newcommand{\cmark}{\textcolor{sageMark}{\ding{51}}}
\newcommand{\xmark}{\textcolor{terraMark}{\ding{55}}}

\newcommand{\gain}[1]{\textcolor{sageMark}{\textbf{#1}}}

\newenvironment{qbox}
{\begin{tcolorbox}[enhanced jigsaw, colback=propBack, colframe=app_blue!45!white, boxrule=0.45pt, arc=1.0mm, width=0.98\linewidth, center, left=6pt, right=6pt, top=3.5pt, bottom=3.5pt, before skip=4pt, after skip=5pt]}
{\end{tcolorbox}}

\theoremstyle{plain}
\newtheorem{proposition}{Proposition}
\newtheorem{lemma}{Lemma}
\theoremstyle{definition}
\newtheorem{definition}{Definition}
\theoremstyle{remark}

\tcolorboxenvironment{definition}{
  enhanced, frame hidden,
  colback=defBack, arc=1.0mm,
  left=6pt, right=6pt, top=4pt, bottom=4pt,
  before skip=4pt, after skip=4pt
}

\tcolorboxenvironment{proposition}{
  enhanced, frame hidden,
  colback=propBack, arc=1.0mm,
  left=6pt, right=6pt, top=4pt, bottom=4pt,
  before skip=4pt, after skip=4pt
}

\tcolorboxenvironment{lemma}{
  enhanced, frame hidden,
  colback=propBack, arc=1.0mm,
  left=6pt, right=6pt, top=4pt, bottom=4pt,
  before skip=4pt, after skip=4pt
}

\newtcolorbox{casestudy}[1]{
  enhanced,
  colback=white,
  colframe=app_blue!80!black,
  boxrule=0.75pt,
  colbacktitle=app_blue!85!black,
  coltitle=white,
  fonttitle=\bfseries\small,
  title={#1},
  arc=1.0mm,
  left=6pt, right=6pt, top=5pt, bottom=5pt,
  before skip=8pt, after skip=8pt
}

\lstdefinestyle{physcicode}{
  language=Python,
  basicstyle=\ttfamily\scriptsize,
  backgroundcolor=\color{codebg},
  frame=single,
  rulecolor=\color{codeframe},
  framesep=3.5pt,
  xleftmargin=3pt,
  xrightmargin=3pt,
  numbers=none,
  showstringspaces=false,
  breaklines=true,
  columns=fullflexible,
  keepspaces=true
}

\icmltitlerunning{SchemaRUA: Bootstrapping and Re-Bootstrapping Motor Skills for Robot-Use Agents}

\begin{document}

\twocolumn[
  \icmltitle{SchemaRUA: Bootstrapping and Re-Bootstrapping\\Motor Skills for Robot-Use Agents}

  \icmlsetsymbol{corr}{*}

  \begin{icmlauthorlist}
    \icmlauthor{Dongze He}{nuaa,ict}
    \icmlauthor{Qianqian Xu}{ict,baai,corr}
    \icmlauthor{Zitai Wang}{ict}
    \icmlauthor{Cong Hua}{ict,ucas}
    \icmlauthor{Qingming Huang}{ucas,ict,corr}
  \end{icmlauthorlist}

  \icmlaffiliation{nuaa}{Nanjing University of Aeronautics and Astronautics, Nanjing, China}
  \icmlaffiliation{ict}{State Key Laboratory of AI Safety, Institute of Computing Technology, Chinese Academy of Sciences, Beijing, China}
  \icmlaffiliation{ucas}{School of Computer Science and Technology, University of Chinese Academy of Sciences, Beijing, China}
  \icmlaffiliation{baai}{Beijing Academy of Artificial Intelligence, Beijing, China}

  \icmlcorrespondingauthor{Qianqian Xu}{xuqianqian@ict.ac.cn}
  \icmlcorrespondingauthor{Qingming Huang}{qmhuang@ucas.ac.cn}

  \icmlkeywords{Robot-Use Agents, Legged Control, Foundation Models, Continual Skill Learning, Damage Recovery}

  \vskip 0.22in
]

\printAffiliationsAndNotice{}

\begin{abstract}
Embodied agents in changing environments need to learn motor skills from scratch, reuse earlier skills when conditions return, and redesign broken gaits without losing prior ones. Existing robot-use agents (RUAs) often rely on pre-built actions or edit one script in place, overwriting earlier skills and struggling with structural faults. Inspired by cognitive schemas, we introduce \textbf{SchemaRUA}, a two-timescale RUA framework that builds a library of local joint-control programs with a frozen foundation model and no between-stage resets. Local programs drive joints at hundreds of steps per second during each trial. Between trials, SchemaRUA tests saved programs on short calibration walks at zero new model calls, and rewrites and archives a new gait from fault-label-free motion reports only when stored skills fail. Across simulated quadruped, biped, and hexapod tasks from an empty library, SchemaRUA passes $951/960$ five-phase quadruped trials and recovers $745/768$ returning trials on replayed 20-phase histories (vs.\ $435/768$ keeping the current program). Under a $10\,\text{ms}$ delayed unpowered leg, rewriting outperforms fixed-template tuning ($93.0\%$ vs.\ $23.4\%$, exact pose), and iterative feedback reaches $92.2\%$ with estimated pose and external scoring ($+28.1\text{ pp}$ over independent drafts).
\end{abstract}

\section{Introduction}
\label{sec:intro}

A child learns to stand, then to take a step without falling. Once steady, the child links standing, walking, and stopping into one continuous move. Back on dry ground, the familiar stride works again. On slippery ice or with a sore ankle, the child reshapes the stride into shorter steps. Developmental psychology calls such a reusable movement pattern a \textbf{schema}~\cite{piaget1952origins}. Bringing this four-step cycle to low-level robot control from an empty skill library, without updating foundation-model weights, remains an open challenge.

\begin{figure*}[t!]
  \centering
  \includegraphics[width=0.99\textwidth]{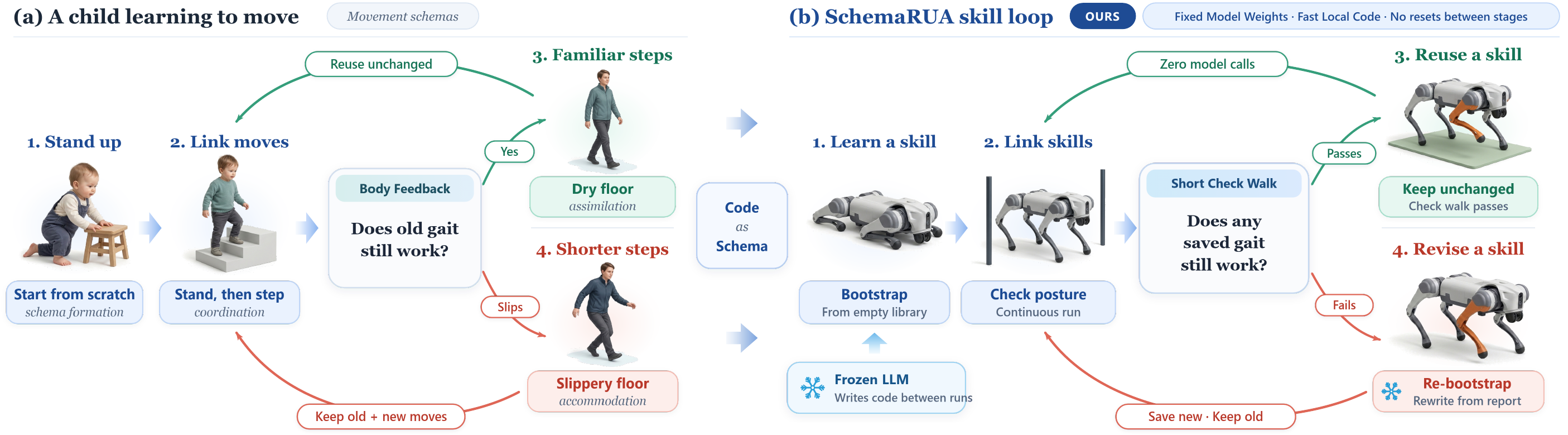}
  \vspace{1.5pt}
  \includegraphics[width=0.99\textwidth]{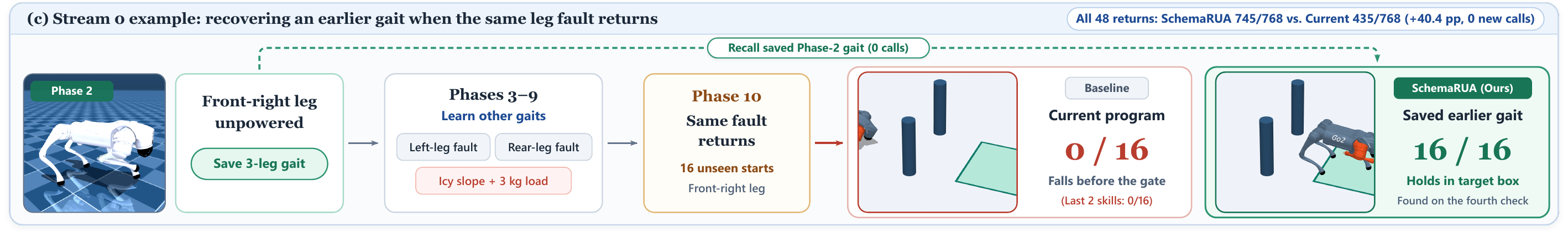}
  \caption{\textbf{SchemaRUA tests saved gaits before requesting a new one.} \textbf{(a, b)} Four everyday actions parallel developmental schemas~\cite{piaget1952origins}: learning a first move (\emph{schema formation}), linking moves (\emph{coordination}), reusing a familiar move (\emph{assimilation}), and reshaping a broken move (\emph{accommodation}). \textbf{(c)} In Stream~0, the front-right motor outage from Phase~2 returned in Phase~10: keeping the current program passed $0/16$ unseen starts (keeping the last two skills also passed $0/16$), whereas the saved Phase~2 gait passed calibration after three newer candidates failed and solved $16/16$ starts. Across all $48$ returns on shared 20-phase histories, searching saved programs passed $745/768$ trials versus $435/768$ for keeping the current program ($85$ calibration walks, zero new model calls).}
  \label{fig:intro_teaser}
\end{figure*}

Current embodied agents handle perception, high-level planning, and single-task control well, yet struggle when terrain or actuator health shifts unexpectedly~\cite{bongard2006resilient,cully2015robots}. Mirroring the child in Fig.~\ref{fig:intro_teaser}a, we argue that mastering a changing physical world \textbf{from scratch} with an empty starting library ($\mathcal{S}_0 = \varnothing$) calls for four abilities (Fig.~\ref{fig:intro_teaser}b): \textbf{(1) learning a first skill (bootstrapping)} directly over joint commands without pre-built controllers; \textbf{(2) linking skills} across stages in one uninterrupted run without resetting the robot between stages~\cite{caluwaerts2023barkour}; \textbf{(3) reusing a saved skill unchanged} when a familiar condition returns, corresponding to \textbf{schema assimilation (recall)}~\cite{piaget1952origins}; and \textbf{(4) rewriting a broken skill} from trial feedback when a new fault or terrain shift invalidates saved gaits, corresponding to \textbf{schema accommodation (re-bootstrapping)}~\cite{raibert1986legged}.

Existing control families cover parts of this loop rather than all four abilities together (Table~\ref{tab:app_extended_taxonomy}, App.~\ref{app:related}). \emph{High-level planners and vision-language-action (VLA) models} assume working low-level actions already exist~\cite{liang2023cap,wang2023voyager,cheng2024navila}, skipping \textbf{(1)} from scratch and struggling with \textbf{(3)}--\textbf{(4)} once motor loss invalidates those built-in actions. \emph{Deep reinforcement learning (RL)} learns \textbf{(1)} from scratch~\cite{lee2020learning,ma2024eureka} and adapts quickly inside pre-trained fault ranges~\cite{kumar2021rma,li2026rapidembodiment}, yet fine-tuning neural weights online for out-of-distribution faults typically takes extensive interaction and can overwrite earlier gaits. \emph{Classical parameter search} tunes gains inside a fixed walking pattern without weight updates~\cite{rubinstein1999cem,hansen2001cmaes}, compensating weak motors yet losing balance when an unpowered leg calls for \textbf{(4)} a new gait structure.

Recent foundation models~\cite{romera2024funsearch} have enabled \textbf{robot-use agents (RUAs)} that connect frozen coding models to robots to write and revise control code from trial results~\cite{chu2026openrua,wu2026worldrua,lou2026knowbody,tian2026physevo,ahmed2026codetocontrol,liu2026robopi,mao2026cohere}. Fast local control programs run hundreds of steps per second without waiting for the model at each tick, while remaining readable and editable between trials. Yet treating control code as one active script edited on a fixed schedule leaves three practical gaps. \emph{First}, switching stages on a fixed timer can miss downstream targets when rising from a crouch or aligning with a narrow ramp takes variable time. \emph{Second}, editing one active file in place discards earlier gaits: adapting to a front-left leg outage replaces the opposite front-right gait needed when the first fault returns. \emph{Third}, tuning gains inside a fixed gait template cannot shift static support onto the remaining legs once an unpowered leg and command delay invalidate the original gait pattern. A central question follows:

\begin{qbox}
\textit{Starting with no saved skills, how can a robot learn to walk, reuse an old gait when it works, and change it when it fails?}
\end{qbox}

We address this question with \textbf{SchemaRUA} (\emph{Schema-Driven Robot-Use Agent}), a two-timescale framework that builds and maintains a library of fast local control programs without weight updates or between-stage resets (Fig.~\ref{fig:intro_teaser}b). Starting from an empty library, the frozen model \textbf{(1) bootstraps} syntax-checked joint controllers from body specifications and practice runs. Within each trial, SchemaRUA \textbf{(2) links stages} by checking whether body posture is ready before switching, pairing modular stage slots with exit-pose alignment reports on multi-obstacle courses. Between trials, SchemaRUA first tests saved programs on short calibration walks, \textbf{(3) recalling} the first passing version at zero new model calls. Only when tested programs fail does the model read fault-label-free motion summaries to \textbf{(4) re-bootstrap} the gait structure and archive the new version alongside earlier ones (Fig.~\ref{fig:intro_teaser}c). Code, prompt-reply transcripts, and rollout videos will be released upon publication.

Our main contributions are threefold:
\begin{itemize}[leftmargin=1.25em,itemsep=1.2pt,topsep=1.5pt]
  \item \textbf{Building skills from scratch.} In SchemaRUA, a frozen model writes local movement programs between runs, while the robot checks its posture before switching actions.
  \item \textbf{Recovering earlier skills.} Testing saved programs before editing reveals when a robot needs a gait learned several faults ago, even after acquiring newer skills.
  \item \textbf{Understanding when feedback helps.} Controlled comparisons show when repeated motion-report revisions improve walking and when starting fresh produces better solutions.
\end{itemize}

\section{Problem Setup}
\label{sec:prelim}

\subsection{Continuous Multi-Stage Trials and Phases}
\label{sec:prelim_formulation}

The task asks a simulated four-legged robot to start from a crouch, stand up, walk through a narrow gate, and stop inside a target box. We call one complete attempt a \textbf{trial}, and standing, walking, and stopping are three \textbf{stages} of that trial. If the robot leans to the left as it finishes standing, it enters the walk with that lean: we neither straighten the torso nor reload the simulator between stages ($N_{\text{snap}} = 0$). A group of trials under one physical condition forms a \textbf{phase}. In one phase the front-right leg loses motor power; in the next, the front-left leg loses power; a later phase may bring the first fault back. The harness signals \emph{when} a phase begins, while withholding \emph{what} changed physically unless fault disclosure is explicitly tested.

\textbf{Control loop and starting inputs.} Every $\Delta t$ seconds during a trial, the active local controller $p$ maps current sensor readings $o_k$ and working variables $m_k$ to joint commands $\bm{a}_k$ without querying the language model:
\begin{equation}
  (\bm{a}_k, m_{k+1}) = p(o_k, \Delta t, m_k), \qquad m_0 = \varnothing.
  \label{eq:stateful_step}
\end{equation}
Throughout the paper, we refer to each executable local controller $p$ as a \textbf{skill} (or programmatic schema), stored in a skill library $\mathcal{S}_t$. The dictionary $m_k$ holds short-term runtime state such as a phase counter or timer, distinct from both the model's prompt history and the library $\mathcal{S}_t$. In an empty-library experiment ($\mathcal{S}_0 = \varnothing$), Phase~1 begins with no working movement code and no pre-trained walking policy; the prompt supplies nominal body dimensions, joint limits, and task rules, plus obstacle coordinates or stage-handoff guidance on multi-obstacle courses (Table~\ref{tab:app_full_priors}, App.~\ref{app:protocols}).

\textbf{Evaluation protocol.} Calibration walks select among saved skills, practice runs score candidate drafts and produce motion reports without fault names, and final tests evaluate the locked skill on held-out starts where every fall or early stop counts as a failure. Calibration and practice steps are logged separately, excluding final tests; from-scratch runs start with $\mathcal{S}_0 = \varnothing$, model weights remain fixed ($\Delta\bm{\theta} = \bm{0}$), and calibration hits make zero new model calls (for Exp.~06's five-phase stream, App.~\ref{app:more_results} reports both disjoint re-probed selection and original logged probes).

\subsection{Why Single-Script and Fixed-Gait Control Fall Short}
\label{sec:prelim_bottlenecks}

\begin{figure}[t!]
  \centering
  \includegraphics[width=\linewidth]{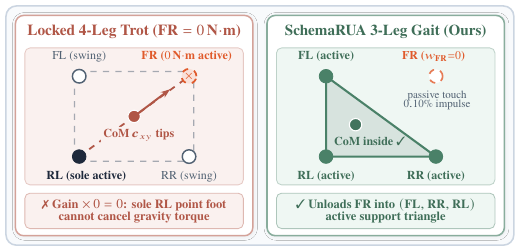}
  \caption{\textbf{Support geometry when the front-right (FR) leg supplies zero motor torque ($\alpha=0$).} \textbf{Left:} With only the rear-left (RL) foot providing effective support in a fixed 4-leg trot, an offset center of mass (CoM) produces a gravity torque that the point contact alone cannot balance. \textbf{Right:} Rewriting the gait shifts weight inside the $(\text{FL},\text{RR},\text{RL})$ three-foot triangle.}
  \label{fig:prop1_contrast}
\end{figure}

Three failure modes motivate our design. \emph{(i) Handoff timing:} rising from a tilted crouch takes variable time, so switching stages on a fixed timer can trigger walking while the torso is off-balance; on multi-obstacle courses, stages also need to align exit posture with the next obstacle while keeping independent local clocks. \emph{(ii) Returning faults:} unloading the front-right leg shifts weight onto the front-left leg, whereas a front-left outage demands the reverse; overwriting a single script discards the earlier gait, so the robot has to relearn it when the first fault returns. \emph{(iii) Zero active torque:} let $\alpha \in [0,1]$ denote the fraction of commanded torque delivered by a damaged leg's motors. For partial weakness ($\alpha > 0$), higher software gains can amplify remaining torque within actuator limits; for complete motor outage ($\alpha = 0$), active motor torque vanishes for every command, even though the unpowered limb can still touch the floor passively.

\begin{proposition}[When One Supporting Foot Cannot Hold the Robot Up]
\label{prop:rank_deficiency}
Consider slow, quasi-static motion where inertial forces are negligible and each foot acts as a point contact exerting force without ankle torque. Suppose only one point foot provides effective support, and no other contact (including the unpowered leg) supplies a balancing moment. If the vertical line through the center of mass misses that supporting foot, static ground force cannot balance gravity (proof in App.~\ref{app:proofs}).
\end{proposition}

\noindent\textbf{Physical Interpretation and Scope.} Force through a single contact point has zero lever arm about that point, whereas an offset center of mass induces a tipping torque (Fig.~\ref{fig:prop1_contrast}, left). Proposition~\ref{prop:rank_deficiency} does not rule out fast dynamic steps or passive sliding (in a separate zero-delay \texttt{GPT-6.2} test, 16-parameter trot tuning passed $121/128$ trials vs.\ $123/128$ for rewriting). Under a matched \texttt{GPT-6.3} setting with one unpowered leg and a $10\,\text{ms}$ command delay, rewriting the skill passed $119/128$ tests ($88$ clean foot-only walks), whereas tuning a fixed 16-parameter trot passed $30/128$ ($0$ clean walks; Sec.~\ref{sec:exp_q3}).

\section{SchemaRUA}
\label{sec:method}

\begin{figure*}[t!]
  \centering
  \includegraphics[width=0.99\textwidth]{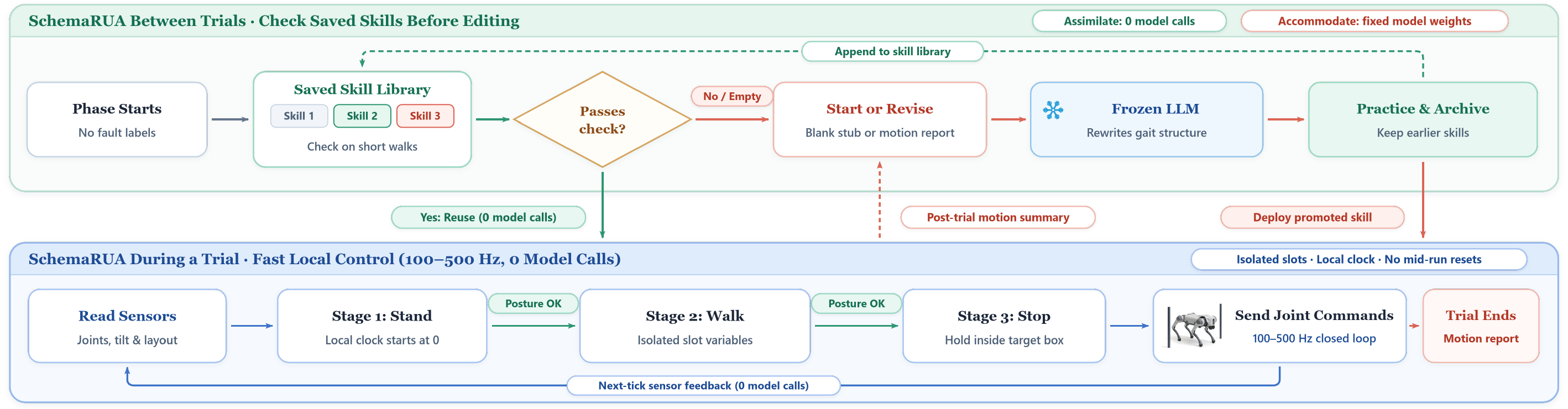}
  \caption{\textbf{Two-band overview of SchemaRUA.} \textbf{Top (Between Trials):} When a phase starts without fault labels, SchemaRUA checks saved skills on short calibration walks first. A passing skill is deployed unchanged at zero new model calls. If all checks fail, replay mode ($\texttt{allow\_learn}=0$) uses the top scorer unchanged. With learning enabled, the robot tries the top scorer in practice before requesting edits. The frozen model uses motion reports without fault labels to revise skills, while earlier versions remain available. \textbf{Bottom (During a Trial):} The deployed skill runs locally at $100\text{--}500\,\text{Hz}$ with isolated stage slots, local clocks, posture gates, and zero mid-run simulator resets.}
  \label{fig:architecture}
\end{figure*}

SchemaRUA separates slow code synthesis between trials from fast local joint control during each trial (Fig.~\ref{fig:architecture}). Algorithm~\ref{alg:physci} summarizes how SchemaRUA checks saved skills, edits code on demand, and updates the library.

\begin{algorithm}[t!]
\caption{SchemaRUA: Try Saved Skills Before Editing}
\label{alg:physci}
\footnotesize
\begin{algorithmic}[1]
\REQUIRE Skill library $\mathcal{S}_t$, candidate selection rule, edit round cap $R$, learning flag $\texttt{allow\_learn}$.
\ENSURE Deployed skill $p^\star$, updated library $\mathcal{S}_{t+1}$.
\IF{$\mathcal{S}_t \neq \varnothing$}
  \STATE Shortlist and order saved skills from $\mathcal{S}_t$ using the selection rule.
  \STATE Check each in turn until one passes.
  \IF{a checked skill $p$ passes} \RETURN $p,\; \mathcal{S}_t$ \hfill $\triangleright$ \emph{Assimilate unchanged (0 calls)} \ENDIF
  \STATE $p_{\text{init}} \leftarrow$ best-scoring checked skill.
  \IF{\textbf{not} $\texttt{allow\_learn}$} \RETURN $p_{\text{init}},\; \mathcal{S}_t$ \hfill $\triangleright$ \emph{Replay mode: no edits} \ENDIF
\ELSE
  \STATE \textbf{if} $\texttt{allow\_learn}=0$ \textbf{then return} \emph{no skill}, $\varnothing$
  \STATE $p_{\text{init}} \leftarrow$ blank zero-command stub.
\ENDIF
\STATE $p^\star \leftarrow p_{\text{init}}$; run practice trials on $p^\star$.
\FOR{up to $R$ rounds while practice trials are not all passed}
  \STATE Build the allowed post-trial motion report without fault names.
  \STATE Query the frozen model for revised skill $p_{\text{cand}}$; if syntax-valid, run practice trials and update $p^\star$ if improved.
\ENDFOR
\STATE \textbf{return} $p^\star,\; \mathcal{S}_t \cup \{p^\star\}$ \hfill $\triangleright$ \emph{Archive new skill; keep earlier ones}
\end{algorithmic}
\end{algorithm}

\subsection{A Five-Phase Walkthrough on a Quadruped}
\label{sec:method_walkthrough}

Consider \texttt{GPT-6.3} modular Run~00 on Go2. In Phase~1 (four working legs, $\mathcal{S}_0 = \varnothing$), the model writes a skill in one call to stand up, clear the narrow gate, and stop in the box; SchemaRUA archives Version~1 ($16/16$ test passes). In Phase~2, the front-right leg loses all active torque. Version~1 tips over on a $9\,\text{s}$ calibration check. Without naming the fault, the motion report shows the torso pitching forward-right while the front-right joints barely sweep; after three calls, the replacement shifts load onto the remaining three legs ($16/16$ test passes), and SchemaRUA archives Version~2 alongside Version~1. In Phase~3, the front-left leg loses power instead, and one call produces Version~3.

When the front-right outage returns in Phase~4, Version~3 fails calibration, Version~2 passes from the same start and solves $16/16$ held-out starts, and SchemaRUA makes zero new model calls. Phase~5 similarly recalls Version~3 when the front-left outage returns. Hash deduplication, tie-breaking, and step accounting appear in Alg.~\ref{alg:app_full_physci} (App.~\ref{app:algorithms}).

\subsection{Linking Stages Without Mid-Run Resets}
\label{sec:method_slots}

Before any rollout, a static abstract-syntax-tree (AST) verifier blocks external imports, global variables, file access, and simulator handles (App.~\ref{app:algorithms}). Static verification sandboxes execution, while physical trials test balance.

\textbf{Design Property (Separate Clocks and Variables).} At runtime, each stage executes in an isolated slot with a private variable dictionary and a local clock reset to $0\,\text{s}$ upon entry. Slot isolation prevents two common bugs (formalized for identical full simulator entry states in Lemma~\ref{prop:slot_isolation}, App.~\ref{app:proofs}): after a $3.0\,\text{s}$ stand-up, the walking skill still executes its $0.0\text{--}0.35\,\text{s}$ start-up ramp; and two stages that both write \texttt{memory["phase"]} do not overwrite each other. The physical body itself stays continuous, carrying its real velocity and tilt across stage boundaries.

During a trial, a lightweight router checks physical posture (torso height and tilt) before advancing slots. Across practice rounds on multi-obstacle courses such as five-obstacle Barkour, \texttt{SchemaRUA-AutoBridge} locks an upstream stage once it meets practice criteria and reports measured exit poses, heading errors, and alignment targets so subsequent edits focus on the next obstacle while every rollout still runs from the start pad.

\subsection{Skill Assimilation: Library Retrieval Before Editing}
\label{sec:method_bank}

SchemaRUA appends accepted skills to $\mathcal{S}_t$ and skips exact code duplicates by SHA-256 hash. On compact libraries (3--4 conditions), it checks the active skill first and remaining skills from newest to oldest on one short calibration walk $\xi_{\text{cal}}$ ($6\text{--}9\,\text{s}$ from a tilted start disjoint from practice and final tests):
\begin{equation}
  j^\star = \begin{cases}
    j_{k^\star}, & \text{first pass } k^\star \text{ on } \xi_{\text{cal}}, \\
    \arg\max_{j} J(p_j,\xi_{\text{cal}}), & \text{if all fail } \xi_{\text{cal}}.
  \end{cases}
  \label{eq:bank_selector}
\end{equation}
Here ``one probe'' denotes one calibration walk per tested skill until the first pass. If all tested skills fail $\xi_{\text{cal}}$, replay mode ($\texttt{allow\_learn}=0$) deploys the top scorer unchanged, whereas active learning initializes editing from that top scorer $p_{\text{init}}$.

\begin{proposition}[Can a Saved Skill Pass a Short Check and Fail Later?]
\label{prop:probe_bound}
Fix the candidate order independently of calibration and test starts drawn independently from the same start distribution. Suppose the first suitable skill fails on a random start with probability at most $\delta < 1$, and each of the $m$ unsuitable skills ahead of it passes calibration with probability at most $\beta$. Let $G$ be the event that the suitable skill passes calibration ($\Pr[G] \ge 1 - \delta > 0$). Conditioned on $G$, stopping at the first pass checks at most $m+1$ skills, makes zero model calls, and satisfies (proof in App.~\ref{app:proofs}):
\[
  \Pr[\text{test failure} \mid G] \;\le\; \min\{1,\, m\beta + \delta\}.
\]
\end{proposition}

\noindent\textbf{Intuition.} By the union bound, the chance that any of the $m$ unsuitable skills ahead of the suitable one passes the short check is at most $m\beta$. With $\delta = 2\%$ and $\beta = 3\%$, this distributional bound grows from $2\%$ ($m=0$) to $17\%$ ($m=5$), whereas skills ranked \emph{after} the first pass do not affect the bound.

For 20-phase streams, \texttt{SchemaRUA-Lifelong} caps retrieval checks at a fixed budget regardless of library size (Alg.~\ref{alg:app_lifelong_fp}, App.~\ref{app:algorithms}). Once Phase~1's skill $p_1$ exists, the robot runs $p_1$ for $2.0\,\text{s}$ ($1{,}000$ steps) at a phase boundary to record an 18-number physical response \emph{fingerprint} (torso tilt, drift, joint motion, and foot contact shares) and shortlists the \textbf{Top-2} saved skills closest in Euclidean fingerprint distance. Starting with the closer candidate, each shortlisted skill is accepted only if it passes \textbf{two} calibration starts; failing the first start ends that candidate's check early, capping retrieval at two candidates and four confirmation walks beyond the $2.0\,\text{s}$ fingerprint rollout. Because a Top-2 shortlist can omit a suitable skill and calibration starts can share failure modes, Proposition~\ref{prop:probe_bound} motivates rather than proves optimality of this rule.

\subsection{Skill Accommodation: Rewriting Gaits from Motion Summaries}
\label{sec:method_ci}

If the initial draft fails practice and learning is enabled, the model revises it for up to $R$ rounds. Our post-trial filter strips all fault and terrain names and builds structured motion reports from a 19-field whitelist ($18$ populated fields in our gate and delayed-walk streams: time-sampled body and joint trajectories, per-foot contact shares, per-leg root-mean-square joint speeds, score, stop status, and compile error; App.~\ref{app:sanitization}). We also test a stateless step mode ($m_k \equiv \varnothing$) that clears working variables each tick while keeping saved library skills intact; on icy cross-slopes this mode outperformed stateful filtering, although replacing the velocity filter with instantaneous velocity alone did not rescue a failed stateful skill (Case Study~G.4, App.~\ref{app:case_studies}).

\section{Experiments}
\label{sec:exp}

\begin{table}[t!]
\centering
\caption{\textbf{Key mechanism comparisons and within-paradigm boundaries indexed by task.} \textbf{Block A} compares SchemaRUA against external baselines and single-factor ablations on identical unseen starts; \textbf{Block B} reports design boundaries between internal SchemaRUA variants (full 26-row ledger in Table~\ref{tab:app_capability_ablations}, App.~\ref{app:related}).}
\label{tab:ablation_summary}
\scriptsize
\setlength{\tabcolsep}{1.9pt}
\begin{tabularx}{\linewidth}{l>{\raggedright\arraybackslash}Xrrr}
\toprule
\textbf{Task} & \textbf{Comparison (SchemaRUA vs.\ Control)} & \textbf{Ours} & \textbf{Comp.} & \textbf{Gain} \\
\midrule
\rowcolor{ZoneRow}\multicolumn{5}{l}{\textbf{A: Gains Over Baselines \& Key Mechanism Ablations}} \\
3-Stg Gate & Posture gate vs.\ $1.1/3.6\,\text{s}$ timer & $\mathbf{191/192}$ & $0/192$ & \gain{$+99.5\,\text{pp}$} \\
3-Stg Gate & Keep vs.\ clear step memory each tick & $\mathbf{191/192}$ & $150/192$ & \gain{$+21.4\,\text{pp}$} \\
Barkour-60s & AutoBridge vs.\ $12{+}12{+}12$ / CMA / 1-File & $\mathbf{47/160}$ & $0/160$ & \gain{$+29.4\,\text{pp}$} \\
20-Ph.\ Gate & Full library vs.\ current skill ($0$ calls) & $\mathbf{745/768}$ & $435/768$ & \gain{$+40.4\,\text{pp}$} \\
20-Ph.\ Gate & Full library vs.\ last $2$ skills ($0$ calls) & $\mathbf{745/768}$ & $617/768$ & \gain{$+16.7\,\text{pp}$} \\
Dead+$10\text{ms}$ & Rewrite vs.\ 16-param trot (exact pose) & $\mathbf{119/128}$ & $30/128$ & \gain{$+69.5\,\text{pp}$} \\
Dead+$10\text{ms}$ & Motion report vs.\ score $+$ steps (est.) & $\mathbf{118/128}$ & $0/128$ & \gain{$+92.2\,\text{pp}$} \\
Dead+$10\text{ms}$ & Iter.\ vs.\ Indep.\ drafts (est.\ pose, pass) & $\mathbf{118/128}$ & $82/128$ & \gain{$+28.1\,\text{pp}$} \\
\midrule
\rowcolor{ZoneRow}\multicolumn{5}{l}{\textbf{B: Within-Paradigm Design Scope (Both SchemaRUA Variants)}} \\
3-Stg Gate & Private slots vs.\ shared dict $+$ global clock & $\mathbf{191/192}$ & $190/192$ & $+0.5\,\text{pp}$ \\
Dead+$10\text{ms}$ & Iter.\ vs.\ Indep.\ clean walks (exact pose) & $88/128$ & $\mathbf{122/128}$ & $-26.6\,\text{pp}$ \\
\bottomrule
\end{tabularx}
\end{table}

\begin{table*}[t]
\centering
\caption{\textbf{Five-phase continual loop from an empty library (Block A, $960$ unseen trials/row) and four-condition online library scope (Block B, $768$ unseen trials/row) on Go2.} \textbf{Block A:} One robot learns a $9\,\text{s}$ three-stage gate course across healthy legs, front-right $0\,\text{N}\cdot\text{m}$ outage, and front-left $0\,\text{N}\cdot\text{m}$ outage, then revisits two earlier conditions at zero model calls ($12$ runs $\times 16$ unseen starts/phase). \textbf{Return Gain} lists each SchemaRUA library's return-phase improvement over \texttt{No-History Overwrite} / \texttt{Keep Latest}. \textbf{Block B:} Extends the $12$ \texttt{GPT-6.3} modular libraries online to an icy cross-slope with a rigidly attached $3.0\,\text{kg}$ offset load ($18.21\,\text{kg}$ total mass), then checks all four conditions.}
\label{tab:fullloop_main}
\footnotesize
\setlength{\tabcolsep}{4.0pt}
\resizebox{\textwidth}{!}{%
\begin{tabular}{llrrrrr}
\toprule
\textbf{A: 5-Phase Loop} & \textbf{Continual Strategy} & \textbf{First ($/576$)} & \textbf{Return ($/384$)} & \textbf{Full ($/960$)} & \textbf{Ret.\ Checks} & \textbf{Return Gain (vs.\ Overw.\ / Latest)} \\
\midrule
GPT-6.2 Modular & No-History Overwrite & $435$ ($75.5\%$) & $134$ ($34.9\%$) & $569$ ($59.3\%$) & $0$ & Baseline (in-place edit) \\
GPT-6.2 Modular & Keep Latest ($v_3$) & $446$ ($77.4\%$) & $161$ ($41.9\%$) & $607$ ($63.2\%$) & $0$ & Baseline (1-skill memory) \\
GPT-6.2 Modular & SchemaRUA (2-Slot Switch, Ours)$^\ddagger$ & $446$ ($77.4\%$) & $253$ ($65.9\%$) & $699$ ($72.8\%$) & $24$ & $+31.0$ / $+24.0\,\text{pp}$ \\
\rowcolor{OursRow} GPT-6.2 Modular & \textbf{SchemaRUA Library (Ours)}$^\ast$ & $\mathbf{446}$ ($\mathbf{77.4\%}$) & $\mathbf{257}$ ($\mathbf{66.9\%}$) & $\mathbf{703}$ ($\mathbf{73.2\%}$) & $49$ & \gain{$+32.0$ / $+25.0\,\text{pp}$} \\
\cmidrule(lr){1-7}
GPT-6.2 Single-File & No-History Overwrite & $\mathbf{445}$ ($\mathbf{77.3\%}$) & $132$ ($34.4\%$) & $577$ ($60.1\%$) & $0$ & Baseline (in-place edit) \\
GPT-6.2 Single-File & Keep Latest ($v_3$) & $404$ ($70.1\%$) & $91$ ($23.7\%$) & $495$ ($51.6\%$) & $0$ & Baseline (1-skill memory) \\
GPT-6.2 Single-File & SchemaRUA (1-File, 2-Slot, Ours)$^\ddagger$ & $404$ ($70.1\%$) & $225$ ($58.6\%$) & $629$ ($65.5\%$) & $24$ & $+24.2$ / $+34.9\,\text{pp}$ \\
\rowcolor{OursRow} GPT-6.2 Single-File & \textbf{SchemaRUA (1-File Library, Ours)} & $404$ ($70.1\%$) & $\mathbf{283}$ ($\mathbf{73.7\%}$) & $\mathbf{687}$ ($\mathbf{71.6\%}$) & $56$ & \gain{$+39.3$ / $+50.0\,\text{pp}$} \\
\cmidrule(lr){1-7}
GPT-6.3 Modular & No-History Overwrite & $\mathbf{573}$ ($\mathbf{99.5\%}$) & $224$ ($58.3\%$) & $797$ ($83.0\%$) & $0$ & Baseline (in-place edit) \\
GPT-6.3 Modular & Keep Latest ($v_3$) & $\mathbf{573}$ ($\mathbf{99.5\%}$) & $192$ ($50.0\%$) & $765$ ($79.7\%$) & $0$ & Baseline (1-skill memory) \\
GPT-6.3 Modular & SchemaRUA (2-Slot Switch, Ours)$^\ddagger$ & $\mathbf{573}$ ($\mathbf{99.5\%}$) & $\mathbf{378}$ ($\mathbf{98.4\%}$) & $\mathbf{951}$ ($\mathbf{99.1\%}$) & $24$ & $+40.1$ / $+48.4\,\text{pp}$ (3-cond.\ tie) \\
\rowcolor{OursRow} GPT-6.3 Modular & \textbf{SchemaRUA Library (Ours)} & $\mathbf{573}$ ($\mathbf{99.5\%}$) & $\mathbf{378}$ ($\mathbf{98.4\%}$) & $\mathbf{951}$ ($\mathbf{99.1\%}$) & $40$ & \gain{$+40.1$ / $+48.4\,\text{pp}$} \\
\cmidrule(lr){1-7}
GPT-6.3 Single-File & No-History Overwrite & $\mathbf{569}$ ($\mathbf{98.8\%}$) & $246$ ($64.1\%$) & $815$ ($84.9\%$) & $0$ & Baseline (in-place edit) \\
GPT-6.3 Single-File & Keep Latest ($v_3$) & $\mathbf{569}$ ($\mathbf{98.8\%}$) & $192$ ($50.0\%$) & $761$ ($79.3\%$) & $0$ & Baseline (1-skill memory) \\
GPT-6.3 Single-File & SchemaRUA (1-File, 2-Slot, Ours)$^\ddagger$ & $\mathbf{569}$ ($\mathbf{98.8\%}$) & $\mathbf{381}$ ($\mathbf{99.2\%}$) & $\mathbf{950}$ ($\mathbf{99.0\%}$) & $24$ & $+35.2$ / $+49.2\,\text{pp}$ (3-cond.\ tie) \\
\rowcolor{OursRow} GPT-6.3 Single-File & \textbf{SchemaRUA (1-File Library, Ours)} & $\mathbf{569}$ ($\mathbf{98.8\%}$) & $\mathbf{381}$ ($\mathbf{99.2\%}$) & $\mathbf{950}$ ($\mathbf{99.0\%}$) & $40$ & \gain{$+35.2$ / $+49.2\,\text{pp}$} \\
\midrule
\textbf{B: 4-Cond.\ Scope} & \textbf{Retained History} & \textbf{Phase-2 ($/192$)} & \textbf{Ice+Load ($/192$)} & \textbf{All 4 ($/768$)} & \textbf{Ret.\ Checks} & \textbf{All-4 Gain vs.\ Latest-1 / 2-Skill} \\
\midrule
GPT-6.3 Modular & Latest-1 Phase & $16$ ($8.3\%$) & $\mathbf{184}$ ($\mathbf{95.8\%}$) & $488$ ($63.5\%$) & $0$ & Baseline (1-skill memory) \\
4 Online Conditions & Last-2 Phases & $16$ ($8.3\%$) & $\mathbf{184}$ ($\mathbf{95.8\%}$) & $584$ ($76.0\%$) & $60$ & $+12.5\,\text{pp}$ vs.\ Latest-1 \\
($12 \times 4 \times 16$) & Last-2 Distinct Skills & $112$ ($58.3\%$) & $\mathbf{184}$ ($\mathbf{95.8\%}$) & $680$ ($88.5\%$) & $66$ & $+25.0\,\text{pp}$ vs.\ Latest-1 \\
 & SchemaRUA (Last-3 Phases, Ours) & $\mathbf{187}$ ($\mathbf{97.4\%}$) & $\mathbf{184}$ ($\mathbf{95.8\%}$) & $\mathbf{755}$ ($\mathbf{98.3\%}$) & $72$ & $+34.8$ / $+9.8\,\text{pp}$ \\
\rowcolor{OursRow} & \textbf{SchemaRUA Full Library (Ours)}$^\dagger$ & $\mathbf{187}$ ($\mathbf{97.4\%}$) & $178$ ($92.7\%$) & $749$ ($97.5\%$) & $73$ & \gain{$+34.0$ / $+9.0\,\text{pp}$} \\
\bottomrule
\end{tabular}%
}
\par\vspace{1.5pt}
\parbox{0.98\textwidth}{\footnotesize \texttt{Keep Latest}, \texttt{2-Slot Switch$^\ddagger$} (internal two-skill variant checking the active version once and switching between frozen Versions~2--3 on failure), and \texttt{SchemaRUA Library} share identical Phase~1--3 archives; \texttt{No-History Overwrite} edits Version~2 in place at Phase~3 without Phase-1 fallback. $^\ast$Two-pose confirmation lifts GPT-6.2 Modular returns to $269/384$ ($70.1\%$). $^\dagger$Includes one single-probe misselection on Run~07 ($-6$ trials); two-pose confirmation in \texttt{SchemaRUA-Lifelong} reaches $97.2\%$ over $20$ phases (App.~\ref{app:lifelong20}).}
\end{table*}

We evaluate SchemaRUA across four questions: from-scratch skill acquisition across robot bodies (Sec.~\ref{sec:exp_q1}), multi-stage linking and long-horizon skill recall (Sec.~\ref{sec:exp_fullloop}), structural gait rewriting and feedback detail under actuator delay (Sec.~\ref{sec:exp_q3}), and when starting from saved code speeds or limits adaptation (Sec.~\ref{sec:exp_rq4}). Key comparisons are indexed by task in Table~\ref{tab:ablation_summary}.

\subsection{Experimental Setup}
\label{sec:exp_setup}

All benchmarks run in MuJoCo 3.17.0~\cite{todorov2012mujoco} with frozen \texttt{gpt-6.2-astra} and \texttt{gpt-6.3-astra} (\texttt{xhigh} reasoning effort on 36-round Barkour-60s, \texttt{high} elsewhere unless noted), zero mid-run resets ($N_{\text{snap}}=0$), and zero weight updates ($\Delta\bm{\theta}=\bm{0}$). Local skills send $500\,\text{Hz}$ joint torques on a 12-joint Unitree Go2 quadruped, a 10-joint 3D biped, and an 18-joint 3D hexapod, and $100\,\text{Hz}$ joint targets on our MuJoCo adaptation of Google Barkour v0~\cite{caluwaerts2023barkour}. Practice rounds ($3\text{--}4$ starts) and final tests ($16\text{--}32$ held-out starts per run) use disjoint seeds, counting every fall or early stop in the denominator; pooled percentages sum held-out passes across runs, and paired $95\%$ percentile bootstrap intervals resample complete runs (or complete streams on 20-phase benchmarks). On gate and Barkour courses, running skills read joint sensors alongside simulator-supplied body pose, velocity, and obstacle layout; phase starts are signaled without naming the physical change, while delayed straight-walk experiments compare three interfaces (all scored at final test by an independent simulator referee): \texttt{Ex./Ext.} (simulator pose + external practice evaluation), \texttt{Est./Ext.} (online estimated pose with simulator contact flags + external practice evaluation), and \texttt{Est./Self} (estimated pose and contacts + onboard proxy practice scoring; Table~\ref{tab:app_full_priors}, App.~\ref{app:protocols}).

\begin{table*}[t]
\centering
\caption{\textbf{Acquiring skills from an empty library ($\mathcal{S}_0 = \varnothing$) and linking stages across three robot bodies (\texttt{gpt-6.2-astra}).} Means and sample standard deviations ($N{-}1$) include all runs ($N=5$ on Barkour-60s and Go2-4Stage; $N=3$ on Biped, Hexapod, and warm-start Shifted-Barkour). \textbf{Calls\,$\downarrow$} counts completed synthesis rounds (excluding final tests) and is highlighted among working methods ($\text{Pass} \ge 50\%$, or the sole passing method on Barkour).}
\label{tab:q1_bootstrapping}
\footnotesize
\setlength{\tabcolsep}{3.8pt}
\resizebox{\textwidth}{!}{%
\begin{tabular}{lllcrrrr}
\toprule
\textbf{Body} & \textbf{Task (Starts/Run)} & \textbf{Method (External vs.\ SchemaRUA Variants)} & \textbf{Pooled} & \textbf{Pass\,\%\,$\uparrow$} & \textbf{Score\,$\uparrow$} & \textbf{Calls\,$\downarrow$} & \textbf{Steps\,$\downarrow$} \\
\midrule
3D Biped & Biped-Walk+Stop ($16$) & 10-D Oscillator CEM (External) & $0/48$ & $0.0\sd{0.0}$ & $0.004\sd{0.003}$ & $0.0$ & $8.3\text{k}$ \\
3D Biped & Biped-Walk+Stop ($16$) & SchemaRUA (With Gait Hint, Ours) & \underline{$21/48$} & \underline{$43.8$}$\sd{43.3}$ & \underline{$0.626$}$\sd{0.308}$ & $7.0$ & $33.9\text{k}$ \\
\rowcolor{OursRow} 3D Biped & Biped-Walk+Stop ($16$) & \textbf{SchemaRUA (Zero Hint, Ours)} & $\mathbf{46/48}$ & $\mathbf{95.8}\sd{7.2}$ & $\mathbf{0.974}\sd{0.045}$ & $\mathbf{4.3}$ & $\mathbf{42.1\text{k}}$ \\
\rowcolor{OursRow} 3D Biped & Biped-Stand+Push ($16$) & \textbf{SchemaRUA (Zero Hint, Ours)} & $\mathbf{48/48}$ & $\mathbf{100.0}\sd{0.0}$ & $\mathbf{1.000}\sd{0.000}$ & $\mathbf{1.3}$ & $\mathbf{17.0\text{k}}$ \\
\cmidrule(lr){1-8}
Quadruped & Barkour-60s ($32$, 36R) & Zero-Skill 24-D CMA-ES (External) & $0/160$ & $0.0\sd{0.0}$ & $0.109\sd{0.031}$ & $0.0$ & $3.72\text{M}$ \\
Quadruped & Barkour-60s ($32$, 36R) & Single-Script Overwrite (36R) & $0/160$ & $0.0\sd{0.0}$ & $0.201\sd{0.030}$ & $36.0$ & $5.77\text{M}$ \\
Quadruped & Barkour-60s ($32$, 36R) & Fixed-Schedule ($12{+}12{+}12$, No Bridge) & $0/160$ & $0.0\sd{0.0}$ & \underline{$0.224$}$\sd{0.046}$ & $36.0$ & $4.52\text{M}$ \\
\rowcolor{OursRow} Quadruped & Barkour-60s ($32$, 36R)$^\dagger$ & \textbf{SchemaRUA-AutoBridge (Ours)} & $\mathbf{47/160}$ & $\mathbf{29.4}\sd{43.5}$ & $\mathbf{0.380}\sd{0.265}$ & $\mathbf{36.0}$ & $\mathbf{3.69\text{M}}$ \\
Quadruped & Shifted-Barkour ($36$, Warm)$^\ddagger$ & SchemaRUA (Single-File, Ours) & \underline{$26/108$} & \underline{$24.1$}$\sd{21.6}$ & \underline{$0.442$}$\sd{0.145}$ & $6.0$ & $1.62\text{M}$ \\
\rowcolor{OursRow} Quadruped & Shifted-Barkour ($36$, Warm)$^\ddagger$ & \textbf{SchemaRUA (Modular, Ours)} & $\mathbf{33/108}$ & $\mathbf{30.6}\sd{19.4}$ & $\mathbf{0.506}\sd{0.056}$ & $\mathbf{6.0}$ & $\mathbf{1.62\text{M}}$ \\
\cmidrule(lr){1-8}
\rowcolor{OursRow} 3D Hexapod & Hexapod-Walk ($16$) & \textbf{SchemaRUA (Empty Library, Ours)} & $\mathbf{48/48}$ & $\mathbf{100.0}\sd{0.0}$ & $\mathbf{1.000}\sd{0.000}$ & $\mathbf{2.0}$ & $\mathbf{12.0\text{k}}$ \\
\cmidrule(lr){1-8}
\rowcolor{OursRow} Quadruped & Go2-4Stage ($16$, Short) & \textbf{SchemaRUA (Single-File, Ours)} & $\mathbf{80/80}$ & $\mathbf{100.0}\sd{0.0}$ & $\mathbf{1.000}\sd{0.000}$ & $\mathbf{4.0}$ & \underline{$69.5\text{k}$} \\
\rowcolor{OursRow} Quadruped & Go2-4Stage ($16$, Short) & \textbf{SchemaRUA (Modular, Ours)} & \underline{$77/80$} & \underline{$96.2$}$\sd{8.4}$ & \underline{$0.980$}$\sd{0.044}$ & $\mathbf{4.0}$ & $\mathbf{67.5\text{k}}$ \\
\bottomrule
\end{tabular}%
}
\par\vspace{1.5pt}
\parbox{0.97\textwidth}{\footnotesize $^\dagger$Including request retries, Barkour-60s averaged $37.0, 36.8, 37.2$ raw requests/run across Single-Script, Fixed-Schedule, and AutoBridge; on $90$ shifted-layout Barkour trials from $\mathcal{S}_0=\varnothing$, AutoBridge passes $28/90$ ($31.1\%$) vs.\ $\le 1/90$ for baselines (Table~\ref{tab:app_barkour_stages}). $^\ddagger$Warm-started from an existing modular Barkour skill (scorer sensitivity in App.~\ref{app:more_results}). All $46/48$ Zero-Hint biped passes also cleared a stricter post-hoc two-foot stop check (App.~\ref{app:protocols}).}
\end{table*}

\textbf{Baselines and runtime costs.} External baselines include fixed-pattern continuous optimizers (CEM~\cite{rubinstein1999cem}, diagonal CMA-ES~\cite{hansen2001cmaes}, CPG + Raibert~\cite{raibert1986legged,ijspeert2008cpg}, and MPPI-inspired episodic parameter search~\cite{williams2017information}), 16-parameter LLM trot tuning, our matched-budget one-shot template + CMA-ES baseline (\texttt{C2C-Inspired}, adapted from multi-template ARS search in \emph{Code to Control}~\cite{ahmed2026codetocontrol}), fixed-schedule stage locking, and our single-script in-place overwrite baseline; we also compare internal SchemaRUA variants (modular vs.\ single-file code and multi-round vs.\ independent single-trace sampling). Calibration and practice steps measure simulated physical interaction (excluding final tests), whereas cloud inference dominates wall-clock waiting time: on our eight-run three-stage leg-fault test, \texttt{high} effort spent $3{,}606\,\text{s}$ across $8$ calls ($\approx 7.5\,\text{min}$/call) and \texttt{xhigh} spent $5{,}998\,\text{s}$ across $9$ calls ($\approx 11.1\,\text{min}$/call; Table~\ref{tab:app_boundaries_and_offline}B).

\subsection{Can SchemaRUA Build Skills from an Empty Library?}
\label{sec:exp_q1}

\textbf{Five phases on Go2 (Table~\ref{tab:fullloop_main}A).} Starting with no saved skills, Go2 learned both opposite front-leg gaits without fault labels and recovered them on returns at zero new model calls. Across six balanced orders of healthy, front-right unpowered, and front-left unpowered phases ($960$ unseen trials/row), \texttt{GPT-6.3} with a modular SchemaRUA library passed $573/576$ first-encounter trials and $378/384$ return trials ($951/960 = 99.1\%$ overall, using $40$ return checks plus $36$ Phase~2--3 checks; our single-file library variant passed $950/960$). By contrast, no-history overwriting passed $797/960$ and keeping only latest Version~3 passed $765/960$ ($+40.1$ and $+48.4\,\text{pp}$ return gains for SchemaRUA). On \texttt{GPT-6.2}, library recall lifted returns by $+32.0\,\text{pp}$ on modular code ($257$ vs.\ $134/384$ returns; $703$ vs.\ $569/960$ full loop) and $+39.3\,\text{pp}$ on single-file code ($283$ vs.\ $132/384$ returns; $687$ vs.\ $577/960$ full loop). Across the $381$ passing first-encounter dead-leg gate trials (out of $384$) on \texttt{GPT-6.3} Modular, zero non-foot contacts occurred after stand-up, and the unpowered foot carried $0.75\%$ of contact duty and $0.10\%$ of four-foot vertical support impulse (Table~\ref{tab:app_contact_impulse}).

\textbf{Two, four, and six legs, plus five-obstacle Barkour (Tables~\ref{tab:q1_bootstrapping}, \ref{tab:q3_rebootstrapping}B).} From an empty library, SchemaRUA synthesized working skills across all three morphologies. Without gait hints, the 3D biped walked and stopped in $46/48$ trials ($95.8\%$ vs.\ $0/48$ for 10-D CEM) and absorbed pushes in $48/48$; the 18-joint hexapod walked in $48/48$ trials and adapted to two opposite unpowered legs in $48/48$ trials by switching from $3{+}3$ tripods to $2{+}2$ diagonal pairs ($36.0\text{k}$ steps vs.\ $60.0\text{k}$ for \texttt{C2C-Inspired}, $30/48$ CEM, and $9/48$ CMA-ES; App.~\ref{app:case_studies}). On the short four-stage Go2 course, both our single-file ($80/80$) and modular ($77/80$) SchemaRUA variants saturated near ceiling; on $60\,\text{s}$ five-obstacle Barkour ($5$-cone slalom with $6$ gates, $145^\circ$ hairpins, $30^\circ$ A-frame, broad jump, and end table), \texttt{SchemaRUA-AutoBridge} finished $47/160$ standard trials ($29.4\%$, succeeding in $2/5$ runs; $28/90$ on shifted layouts), whereas Fixed-Schedule, Single-Script, and 24-D CMA-ES all scored $0/160$.

\subsection{What Enables Stage Linking and Long-Horizon Recall?}
\label{sec:exp_fullloop}

\begin{figure*}[t]
\centering
\includegraphics[width=0.96\textwidth]{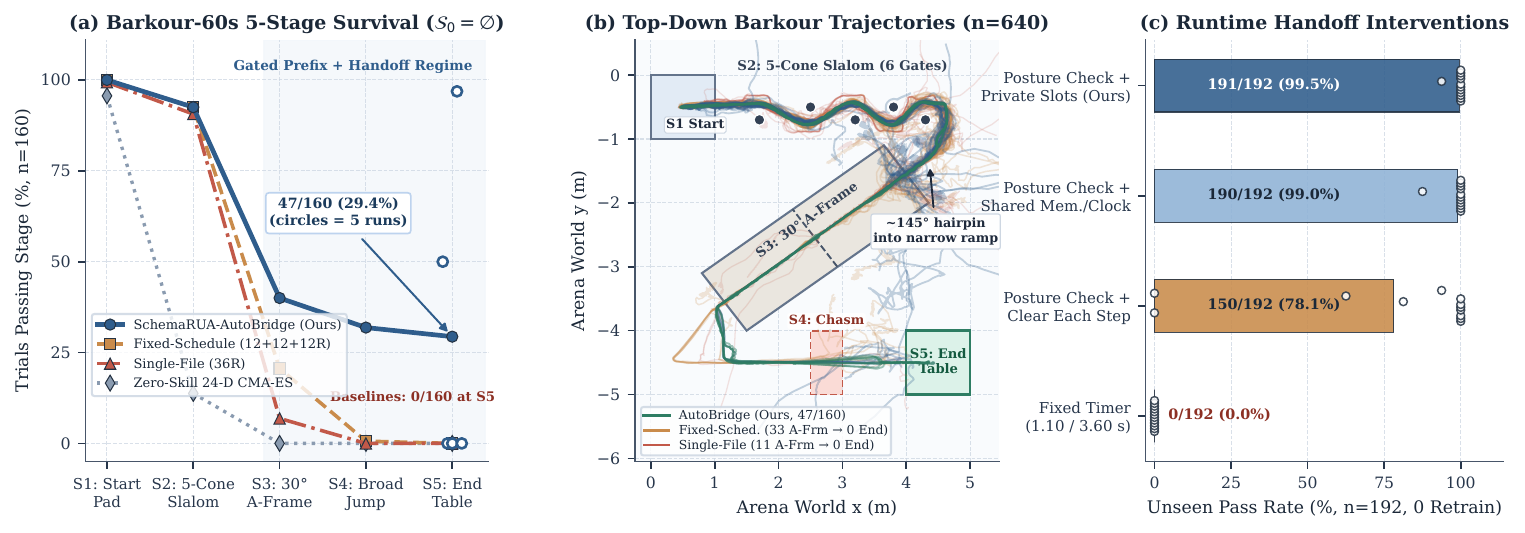}
\caption{\textbf{Linking stages on five-obstacle Barkour and three-stage gate runs.} \textbf{(a)} Stage-by-stage survival across $160$ unseen Barkour-60s trials from an empty library: SchemaRUA-AutoBridge finishes $47/160$ (per-run counts $[16, 0, 0, 31, 0]/32$, open circles) versus $0/160$ for all baselines. \textbf{(b)} Top-down base-position trajectories across $640$ Barkour rollouts through the $5$-cone slalom ($6$ gates), $145^\circ$ hairpins, $30^\circ$ A-frame, broad jump, and end table. \textbf{(c)} Runtime handoff tests across $12$ frozen three-stage gate skills ($192$ unseen trials, zero retraining).}
\label{fig:q1_bootstrapping}
\end{figure*}

\begin{figure*}[t]
\centering
\includegraphics[width=0.96\textwidth]{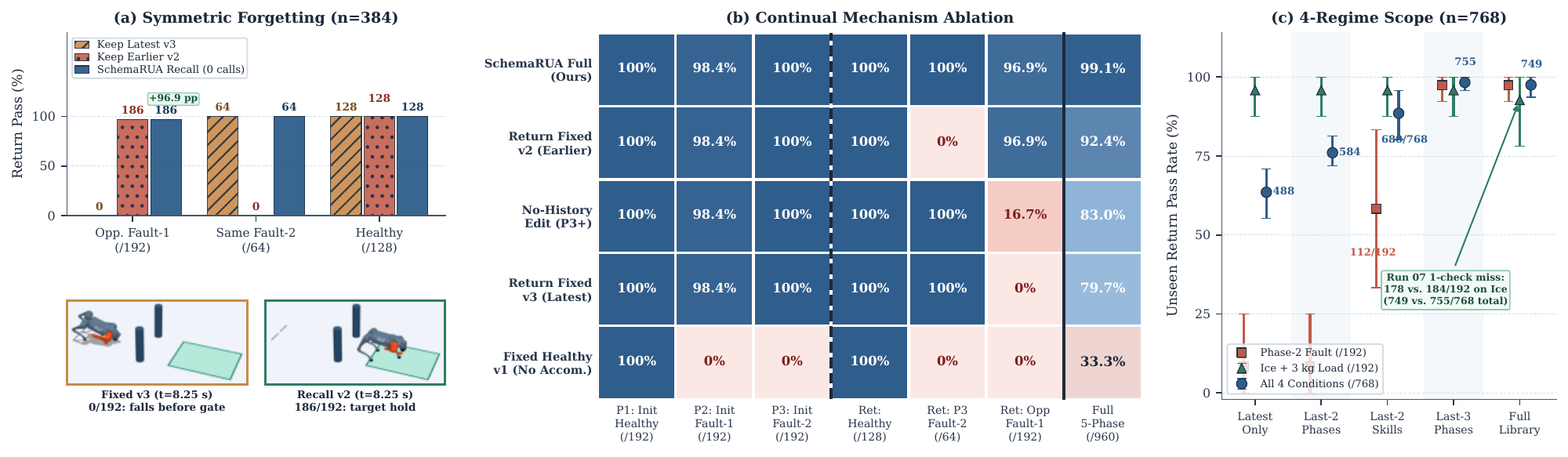}
\caption{\textbf{Recovering earlier gaits and varying library size on Go2.} \textbf{(a)} Symmetric forgetting across $384$ \texttt{GPT-6.3} Modular returns: keeping latest Version~3 fails opposite-leg outages ($0/192$) while keeping earlier Version~2 fails same-leg outages ($0/64$); SchemaRUA calibration checks recover both ($186/192$ and $64/64$; bottom: paired $t=8.25\,\text{s}$ frames). \textbf{(b)} Continual mechanism comparison across $960$ unseen trials/row separating first-encounter learning from zero-call return recall. \textbf{(c)} Return pass rates across four online conditions ($768$ unseen trials; means and $95\%$ bootstrap intervals).}
\label{fig:fullloop_window}
\end{figure*}

\textbf{1. Posture-gated handoffs drive stage linking (Fig.~\ref{fig:q1_bootstrapping}).}
Re-running the same $12$ frozen three-stage gate skills passed $191/192$ trials with posture gates and private slots and $190/192$ with shared memory and global clock, yet dropped to $0/192$ under fixed $1.10/3.60\,\text{s}$ transition times ($+99.5\,\text{pp}$: all $192$ timed runs completed standing and $140$ cleared the gate, yet none reached the $x \ge 1.20\,\text{m}$ target box) and $150/192$ when clearing child memory each tick ($+21.4\,\text{pp}$; Fig.~\ref{fig:q1_bootstrapping}c). On $60\,\text{s}$ Barkour, both staged arms received gait and waypoint guidance and cleared the slalom ($148/160$); combining mastery-gated promotion with measured exit poses and transition-specific alignment advice in \texttt{SchemaRUA-AutoBridge} lifted A-frame passes from $33/160$ to $64/160$ and complete finishes from $0/160$ to $47/160$ (Fig.~\ref{fig:q1_bootstrapping}a,b).

\begin{table}[t!]
\centering
\caption{\textbf{Return performance across $12$ \texttt{GPT-6.3} Modular libraries ($384$ unseen return trials, zero model calls).} \textbf{Retention Gap\,$\downarrow$} is first-encounter pass rate minus return pass rate.}
\label{tab:matched_retention}
\footnotesize
\setlength{\tabcolsep}{3.1pt}
\begin{tabularx}{\linewidth}{>{\raggedright\arraybackslash}Xrrrr}
\toprule
\textbf{Return Condition} & \textbf{First} & \textbf{Keep $v_3$} & \textbf{Keep $v_2$} & \textbf{SchemaRUA} \\
\midrule
Healthy ($/128$) & $128$ & $128$ & $128$ & $\mathbf{128}$ \\
Same-Leg Fault ($/64$) & $64$ & $64$ & $0$ & $\mathbf{64}$ \\
Opposite-Leg Fault ($/192$) & $189$ & $0$ & $186$ & $\mathbf{186}$ \\
\midrule
\textbf{Total ($/384$)} & $\mathbf{381}$ & $192$ & $314$ & $\mathbf{378}$ \\
\textbf{Return Rate} & $99.2\%$ & $50.0\%$ & $81.8\%$ & $\mathbf{98.4\%}$ \\
\rowcolor{OursRow} \textbf{Retention Gap\,$\downarrow$} & Ref. & $49.2\,\text{pp}$ & $17.4\,\text{pp}$ & $\mathbf{0.8\,\text{pp}}$ \\
\bottomrule
\end{tabularx}
\end{table}

\begin{table*}[t]
\centering
\caption{\textbf{Adapting to leg faults under a $10\,\text{ms}$ command delay (Block A, $8$ runs $\times 16 = 128$ unseen trials/row; 8-run total Calls and Practice Steps) and $0\,\text{ms}$ delay (Block B, $3$ runs $\times 16 = 48$ unseen trials/row; per-run mean Calls and Steps).} Rows separate external baselines from internal \textbf{SchemaRUA} rewriting variants (\texttt{Iter.} multi-round feedback vs.\ \texttt{Indep.} single-trace sampling) and the onboard self-scoring stress test. \textbf{Clean} counts passing trials with zero non-foot floor contacts after $0.4\,\text{s}$; efficiency metrics are bolded only among passing methods ($\text{Pass} \ge 50\%$).}
\label{tab:q3_rebootstrapping}
\footnotesize
\setlength{\tabcolsep}{2.3pt}
\resizebox{\textwidth}{!}{%
\begin{tabular}{llllcrrrrr}
\toprule
\textbf{A: $10\,\text{ms}$ Delay} & \textbf{Method (External vs.\ SchemaRUA Variants)} & \textbf{Model} & \textbf{Pose/Eval} & \textbf{Cap} & \textbf{Pass (/128) \& Gain} & \textbf{Clean $>0.4\text{s}$} & \textbf{Score} & \textbf{Calls} & \textbf{Practice} \\
\midrule
Weak FR ($28\%$) & 32-D CMA-ES ($28$; $104$ ep) & \text{--} & Ex./Ext. & $28$; $104$e & $0/128$; $2/128$ ($1.6\%$) & \text{--} & $0.090$; $0.318$ & $0$ & $126\text{k}$; $761\text{k}$ \\
 & 16-Param Trot Tuning (Fixed Template) & 6.2 & Ex./Ext. & $6$ calls & $104/128$ ($81.2\%$) & \text{--} & $0.846$ & $37$ & $265\text{k}$ \\
 & SchemaRUA-Indep; Iter (Ours, GPT-6.2) & 6.2 & Ex./Ext. & $6$ calls & $122/128$; $126/128$ ($98.4\%$) & \text{--} & $0.990$; $0.997$ & $19$; $19$ & $221\text{k}$; $200\text{k}$ \\
\rowcolor{OursRow} & \textbf{SchemaRUA-Iter (Ours, Exact Pose)} & \textbf{6.3} & Ex./Ext. & $6$ calls & $\mathbf{128/128}$ ($\mathbf{100.0\%}$) & \text{--} & $\mathbf{1.000}$ & $\mathbf{11}$ & $\mathbf{147\text{k}}$ \\
\rowcolor{OursRow} & \textbf{SchemaRUA-Iter (Ours, Est.\ Pose)} & \textbf{6.3} & Est./Ext. & $6$ calls & $\mathbf{128/128}$ ($\mathbf{100.0\%}$) & \text{--} & $\mathbf{1.000}$ & $17$ & $197\text{k}$ \\
 & SchemaRUA-Iter (Onboard Self-Eval) & 6.3 & Est./Self & $6$ calls & $108/128$ ($84.4\%$) & \text{--} & $0.936$ & $39$ & $473\text{k}$ \\
\midrule
\rowcolor{ZoneRow}\multicolumn{10}{l}{\textbf{Dead FR ($0\,\text{N}\cdot\text{m}$) $\cdot$ Zone A1: External Baselines vs.\ SchemaRUA Program Rewriting (Exact Pose, \texttt{Ex./Ext.})}} \\
Dead FR & 32-D CMA-ES ($28$; $104$ ep) & \text{--} & Ex./Ext. & $28$; $104$e & $0/128$; $1/128$ ($0.8\%$) & $0/128$; $0/128$ & $0.024$; $0.201$ & $0$ & $111\text{k}$; $655\text{k}$ \\
($0\,\text{N}\cdot\text{m}$) & 16-Param Trot Tuning (GPT-6.2) & 6.2 & Ex./Ext. & $6$ calls & $13/128$ ($10.2\%$) & $0/128$ ($0.0\%$) & $0.137$ & $48$ & $85\text{k}$ \\
 & 16-Param Trot Tuning (GPT-6.3) & 6.3 & Ex./Ext. & $6$ calls & $30/128$ ($23.4\%$) & $0/128$ ($0.0\%$) & $0.525$ & $45$ & $260\text{k}$ \\
 & SchemaRUA-Iter (Ours, GPT-6.2) & 6.2 & Ex./Ext. & $6$ calls & $20/128$ ($15.6\%$) & $16/128$ ($12.5\%$) & $0.215$ & $45$ & $174\text{k}$ \\
\rowcolor{OursRow} & \textbf{SchemaRUA-Iter (Ours, Multi-Round)} & \textbf{6.3} & Ex./Ext. & $6$ calls & $119/128$ ($93.0\%$) \gain{$+69.5\,\text{pp}$} & $88/128$ ($68.8\%$) & $0.957$ & $\mathbf{12}$ & $\mathbf{145\text{k}}$ \\
\rowcolor{OursRow} & \textbf{SchemaRUA-Indep (Ours, 1-Shot Trace)} & \textbf{6.3} & Ex./Ext. & $6$ calls & $\mathbf{124/128}$ ($\mathbf{96.9\%}$) \gain{$+73.4\,\text{pp}$} & $\mathbf{122/128}$ ($\mathbf{95.3\%}$) & $\mathbf{0.995}$ & $18$ & $177\text{k}$ \\
\rowcolor{ZoneRow}\multicolumn{10}{l}{\textbf{Dead FR ($0\,\text{N}\cdot\text{m}$) $\cdot$ Zone A2: Realistic Onboard Odometry (Estimated Pose, \texttt{Est./Ext.})}} \\
 & SchemaRUA-Indep (Ours, 1-Shot Trace) & 6.3 & Est./Ext. & $6$ calls & $82/128$ ($64.1\%$) & $79/128$ ($61.7\%$) & $0.817$ & $37$ & $332\text{k}$ \\
\rowcolor{OursRow} & \textbf{SchemaRUA-Iter (Ours, Multi-Round)} & \textbf{6.3} & Est./Ext. & $6$ calls & $\mathbf{118/128}$ ($\mathbf{92.2\%}$) \gain{$+28.1\,\text{pp}$} & $\mathbf{104/128}$ ($\mathbf{81.2\%}$) & $\mathbf{0.941}$ & $\mathbf{23}$ & $\mathbf{247\text{k}}$ \\
\rowcolor{ZoneRow}\multicolumn{10}{l}{\textbf{Dead FR ($0\,\text{N}\cdot\text{m}$) $\cdot$ Zone A3: Onboard Scoring in Practice $\cdot$ External Scoring on Held-Out Trials (\texttt{Est./Self})}} \\
 & SchemaRUA-Indep (Self-Eval) & 6.3 & Est./Self & $6$ calls & $67/128$ ($52.3\%$) & \text{--} & $0.664$ & $48$ & $389\text{k}$ \\
 & SchemaRUA-Iter (Self-Eval) & 6.3 & Est./Self & $6$ calls & $42/128$ ($32.8\%$) & \text{--} & $0.568$ & $41$ & $427\text{k}$ \\
\midrule
\textbf{B: $0\,\text{ms}$ Delay} & \multicolumn{3}{l}{\textbf{Matched External Baselines (\texttt{GPT-6.2} Era)}} & \textbf{Cap} & \multicolumn{2}{r}{\textbf{SchemaRUA (Ours, $/48$)}} & \textbf{Score} & \textbf{Calls/Run} & \textbf{Steps/Run} \\
\midrule
\rowcolor{OursRow} Weak ($28\%$) & \multicolumn{3}{l}{CEM / CMA-ES: $32/48$ ($66.7\%$, $72.0\text{k}$ steps)} & $5$ rds & \multicolumn{2}{r}{$\mathbf{48/48}$ ($\mathbf{100.0\%}$)} & $\mathbf{1.000}$ & $2.0$ & $\mathbf{24.0\text{k}}$ \\
\rowcolor{OursRow} Dead ($0\,\text{N}\cdot\text{m}$) & \multicolumn{3}{l}{CEM/CMA: $0/48$; C2C-Inspired: $4/48$ ($8.3\%$)} & $5$ rds & \multicolumn{2}{r}{$\mathbf{29/48}$ ($\mathbf{60.4\%}$)} & $\mathbf{0.840}$ & $4.3$ & $\mathbf{48.7\text{k}}$ \\
\rowcolor{OursRow} Ice Slope$^\ddagger$ & \multicolumn{3}{l}{CEM: $2/48$; C2C-Inspired: $16/48$ ($33.3\%$)} & $5$ rds & \multicolumn{2}{r}{$\mathbf{48/48}$ ($\mathbf{100.0\%}$)} & $\mathbf{1.000}$ & $4.0$ & $\mathbf{48.0\text{k}}$ \\
\rowcolor{OursRow} Hex.\ Dual-Loss & \multicolumn{3}{l}{CMA: $9/48$; CEM: $30/48$; C2C: $48/48$ ($60.0\text{k}$)} & $5$ rds & \multicolumn{2}{r}{$\mathbf{48/48}$ ($\mathbf{100.0\%}$, $-40\%$ steps)} & $\mathbf{1.000}$ & $2.0$ & $\mathbf{36.0\text{k}}$ \\
\bottomrule
\end{tabular}%
}
\par\vspace{1.5pt}
\parbox{0.98\textwidth}{\footnotesize Semicolon-paired entries report both configurations' exact pass counts, referee scores, calls, and practice steps. Block~B reports stateful SchemaRUA on Weak ($28\%$), stateless SchemaRUA on Dead ($0\,\text{N}\cdot\text{m}$) and Ice Slope, and structural rewriting on Hexapod (both Go2 memory modes in Table~\ref{tab:app_per_learner}). $^\ddagger$Evaluated at nominal $15.21\,\text{kg}$ whole-robot mass; icy cross-slope with rigidly attached $3.0\,\text{kg}$ load ($18.21\,\text{kg}$ total) reaches $178/192$ ($92.7\%$) in Table~\ref{tab:fullloop_main}B.}
\end{table*}

\textbf{2. Archiving earlier skills mitigates opposite-fault forgetting, and four conditions exceed two-skill memory (Table~\ref{tab:matched_retention}, Fig.~\ref{fig:fullloop_window}).}
On five-phase returns, keeping latest Version~3 scored $0/192$ on opposite-leg outages while keeping earlier Version~2 scored $0/64$ on same-leg outages; sequential calibration checks recovered $378/384$ ($98.4\%$, $0.8\,\text{pp}$ retention gap) at zero model calls. On three conditions, our two-skill switch variant matched the full library ($951/960$) in fewer return checks ($24$ vs.\ $40$) because one three-leg gait also walked on healthy ground; adding a fourth icy $3\,\text{kg}$-load cross-slope separated larger SchemaRUA libraries ($749/768 = 97.5\%$ full library; $755/768 = 98.3\%$ last three phases) from last-two-skills memory ($680/768 = 88.5\%$, $+9.0\,\text{pp}$ in Table~\ref{tab:fullloop_main}B).

\begin{figure}[t!]
\centering
\includegraphics[width=\linewidth]{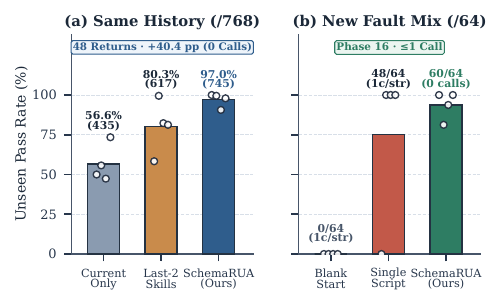}
\caption{\textbf{Twenty-phase Go2 experiments from an empty library (\texttt{GPT-6.3}; circles denote four streams).} \textbf{(a)} Replaying selection rules on identical saved histories across $48$ returns ($768$ trials, zero new model calls) lifts pass rate from $56.6\%$ (current skill) and $80.3\%$ (last two skills) to $97.0\%$ (full library, $+40.4\,\text{pp}$). \textbf{(b)} On Phase~16's unseen compound fault within $\le 1$ call/stream, archived three-leg skills pass $60/64$ ($93.8\%$) at zero calls versus $48/64$ for single-script editing and $0/64$ from a blank start (App.~\ref{app:lifelong20}).}
\label{fig:lifelong20_compact}
\end{figure}

\textbf{3. Twenty phases across eight conditions (Fig.~\ref{fig:lifelong20_compact}; App.~\ref{app:lifelong20}).}
Across four 20-phase Go2 streams spanning healthy legs, four individual leg outages, two opposing icy $3\,\text{kg}$-load slopes, and an unseen compound fault ($512$ first-encounter and $768$ return trials), three findings stand out:
\begin{itemize}[leftmargin=1.25em,itemsep=1pt,topsep=1.2pt]
  \item \textbf{Full-library search mitigates long-horizon forgetting on shared histories (Fig.~\ref{fig:lifelong20_compact}a).} With learning disabled across all $48$ returns ($\texttt{allow\_learn}=0$, zero new calls), full-library search passed $\mathbf{745/768}$ ($97.0\%$ in $85$ calibration walks) versus $617/768$ ($80.3\%$, checking $70$ candidates across $109$ two-pose walks) for last-two-skills search and $\mathbf{435/768}$ ($56.6\%$, $+40.4\,\text{pp}$ gain) for keeping the current skill. Full search selected a skill older than the last two distinct programs on $11$ returns, passing $16/16$ versus $0/16$ for last-two-skills on $8$ of them.
  \item \textbf{Archived gaits transfer to an unseen compound fault without code edits (Fig.~\ref{fig:lifelong20_compact}b).} When Phase~16 combined front-right motor outage, a $\mu=0.20$ slippery cross-slope, and a $3\,\text{kg}$ load under a one-call cap per stream, archived three-leg skills passed $\mathbf{60/64}$ ($93.8\%$) with zero model calls and zero code edits ($9.0\text{k}$ calibration $+$ $3.4\text{k}$ practice steps/stream; Stream~2 passed all $3$ practice starts unedited after calibration missed), compared with $48/64$ for single-script editing ($56/64$ in $7$ calls) and $0/64$ from a blank start ($64/64$ in $12$ calls).
  \item \textbf{Online performance and editing cost across twenty phases.} Online \texttt{SchemaRUA-Lifelong} passed $\mathbf{1{,}244/1{,}280}$ trials ($97.2\%$: $497/512$ first encounters, $747/768$ returns) using $28$ first-encounter calls and $3$ Stream~3 return calls ($1.50\text{M}$ steps), whereas novel-only single-script editing grew to $1{,}399$ lines and passed $\mathbf{1{,}045/1{,}280}$ ($81.6\%$, $+15.5\,\text{pp}$ gain) using $34$ first-encounter calls and $0$ return calls ($1.27\text{M}$ steps). On Streams~0--2, where neither method called the model on returns, \texttt{SchemaRUA-Lifelong} passed $561/576$ ($97.4\%$) versus $395/576$ ($68.6\%$, $+28.8\,\text{pp}$; \texttt{AutoTrigger} conditional replay in App.~\ref{app:lifelong20}).
\end{itemize}

\subsection{When Does Structural Gait Rewriting Help?}
\label{sec:exp_q3}

\begin{figure*}[t]
\centering
\includegraphics[width=0.98\textwidth]{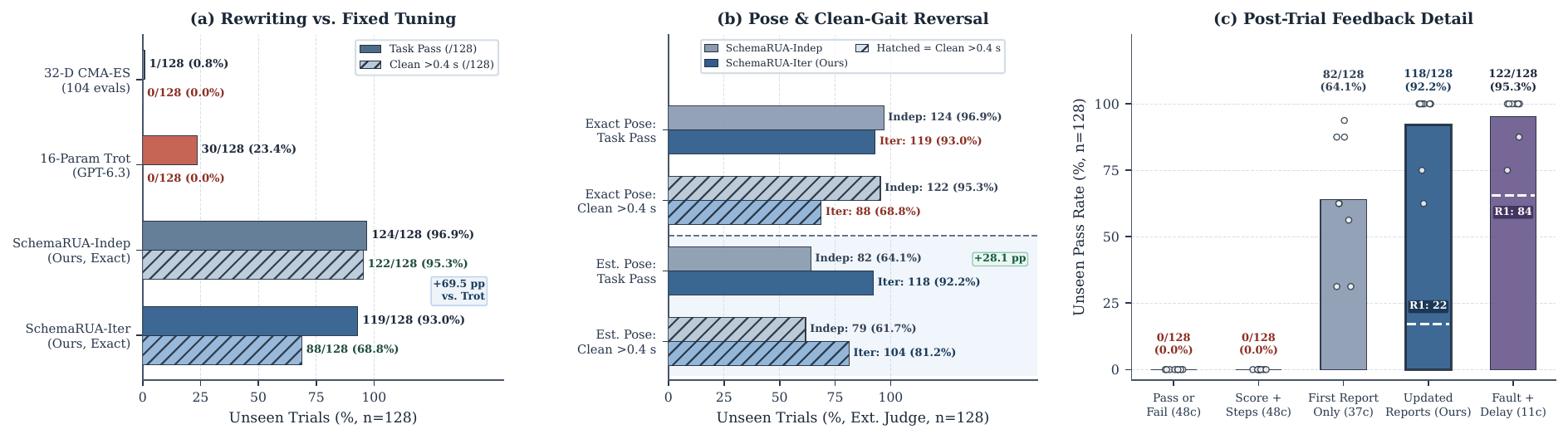}
\caption{\textbf{Rewriting, pose estimation, and feedback detail under $10\,\text{ms}$ delayed front-right motor loss on Go2 ($128$ unseen trials/bar).} \textbf{(a)} Under exact pose and external scoring, SchemaRUA rewriting variants outperform 16-parameter trot tuning on both task passes ($119\text{--}124$ vs.\ $30/128$, $+69.5$ to $+73.4\,\text{pp}$) and clean walks after $0.4\,\text{s}$ ($88\text{--}122$ vs.\ $0/128$). \textbf{(b)} Independent versus iterative SchemaRUA drafts across exact and estimated pose: independent drafts walk more cleanly under exact pose ($122$ vs.\ $88$), whereas iterative drafts lead on both passes ($118$ vs.\ $82$, $+28.1\,\text{pp}$) and clean walks ($104$ vs.\ $79$) under estimated pose. \textbf{(c)} Varying post-trial feedback detail under estimated pose (\texttt{R1} marks Round-1 unseen passes).}
\label{fig:q3_rebootstrapping}
\end{figure*}

We evaluate Go2 straight walking when the attached front-right leg supplies $0\,\text{N}\cdot\text{m}$ active torque (adding $1.8\,\text{N}\cdot\text{m}\cdot\text{s/rad}$ passive joint damping for $1.9\,\text{N}\cdot\text{m}\cdot\text{s/rad}$ total) and commands arrive $10\,\text{ms}$ late ($8$ runs $\times 16 = 128$ unseen trials/row; Table~\ref{tab:q3_rebootstrapping}A, Fig.~\ref{fig:q3_rebootstrapping}). Alongside primary \textbf{Pass}, \textbf{Clean} counts trials that pass with zero non-foot floor contacts after the first $0.4\,\text{s}$ ($200$ ticks; passive foot touches remain permitted).

\textbf{1. Rewriting vs.\ fixed-pattern tuning (Fig.~\ref{fig:q3_rebootstrapping}a).} Under exact pose and external scoring (\texttt{Ex./Ext.}, Zone~A1), \texttt{SchemaRUA-Iter} outperformed 16-parameter trot tuning by $+69.5\,\text{pp}$ on task passes ($119/128 = 93.0\%$ in $12$ calls vs.\ $30/128 = 23.4\%$ in $45$ calls) and $+68.8\,\text{pp}$ on clean walks ($88/128$ vs.\ $0/128$), while \texttt{SchemaRUA-Indep} reached $124/128$ ($+73.4\,\text{pp}$, $122$ clean). Under the same delayed setting, 32-D CMA-ES passed at most $1/128$ ($0$ clean), and \texttt{GPT-6.2} passed $13/128$ by tuning versus $20/128$ ($16$ clean) by rewriting (a separate zero-delay \texttt{GPT-6.2} control with a $5$-call cap finished at $121$ vs.\ $123/128$; App.~\ref{app:more_results}).

\textbf{2. Structured motion reports vs.\ scalar scores (Fig.~\ref{fig:q3_rebootstrapping}c).} Under estimated online pose (\texttt{Est./Ext.}), updating the structured motion report reached $118/128$ ($92.2\%$), whereas binary pass/fail ($0/128$, $48$ calls) and score-plus-status ($0/128$, $48$ calls) produced zero passing controllers; both coarse-feedback arms diagnosed the front-right fault and delay oscillation in $5/8$ runs, showing that fault diagnosis alone did not yield a working rewrite without trajectory feedback. Explicit fault disclosure raised Round-1 passes from $22/128$ to $84/128$ and finished at $122/128$ ($95.3\%$) in $11$ calls; iterative motion reports thus narrowed the Round-1 gap to explicit fault disclosure from $48.4\,\text{pp}$ to $3.1\,\text{pp}$ (paired $95\%$ CI $[-9.4, +15.6]$, saving calls under disclosure without proving equivalence).

\textbf{3. Multi-round vs.\ independent SchemaRUA drafts (Fig.~\ref{fig:q3_rebootstrapping}b).} Comparing two internal variants of our paradigm (\texttt{SchemaRUA-Indep}, sampling up to six drafts independently from the Round-0 failure trace, and \texttt{SchemaRUA-Iter}, conditioning on each round's new rollouts) clarifies where iterative editing helps:
\begin{itemize}[leftmargin=1.25em,itemsep=1pt,topsep=1.2pt]
  \item \textbf{Estimated online pose (\texttt{Est./Ext.}, Zone~A2): iterative drafts led on passes, clean walks, and call count.} From $22/128$ on Round~1, \texttt{SchemaRUA-Iter} outperformed \texttt{SchemaRUA-Indep} by $+28.1\,\text{pp}$ on task passes ($\mathbf{118/128}$ in $23$ calls vs.\ $\mathbf{82/128}$ in $37$ calls, $-38\%$ calls; paired $95\%$ CI $[+8.6, +46.1]$, $7$ wins and $1$ loss) and $+19.5\,\text{pp}$ on clean walks ($\mathbf{104}$ vs.\ $\mathbf{79/128}$).
  \item \textbf{Exact pose (\texttt{Ex./Ext.}, Zone~A1): independent drafts walked more cleanly.} Iterative Round-1 drafts already passed $92/128$ tests ($5/8$ runs stopped after one draft); \texttt{SchemaRUA-Indep} finished with $124/128$ passes ($18$ calls) and $\mathbf{122/128}$ ($95.3\%$) clean walks, compared with $119/128$ passes ($12$ calls) and $\mathbf{88/128}$ ($68.8\%$) clean walks for \texttt{SchemaRUA-Iter}.
  \item \textbf{Onboard sensing and self-scoring stress test (\texttt{Est./Self}, Zone~A3).} With estimated contacts and onboard proxy ranking, iterative editing passed $108/128$ ($84.4\%$) at $28\%$ remaining motor authority ($72\%$ loss), and passed $42/128$ (\texttt{Iter.}) and $67/128$ (\texttt{Indep.}) at $0\,\text{N}\cdot\text{m}$ motor loss; because \texttt{Est./Self} alters both execution contact sensing and practice scoring, it measures their combined stress rather than the judge alone.
\end{itemize}

\subsection{When Does Starting from Saved Code Help?}
\label{sec:exp_rq4}

\begin{table}[t!]
\centering
\caption{\textbf{Warm-starting SchemaRUA from saved skills versus a blank file (\texttt{GPT-6.3}).} \textbf{R1} lists Round-1 practice passes; \textbf{Probe}, \textbf{Prac.}, and \textbf{Total} report pre-test simulation steps.}
\label{tab:e3_warmstart}
\scriptsize
\setlength{\tabcolsep}{1.35pt}
\begin{tabularx}{\linewidth}{l>{\raggedright\arraybackslash}Xrrrrrr}
\toprule
\textbf{Task} & \textbf{Initializer (Within SchemaRUA)} & \textbf{R1} & \textbf{Calls} & \textbf{Probe} & \textbf{Prac.} & \textbf{Total} & \textbf{Pass} \\
\midrule
\rowcolor{ZoneRow}\multicolumn{8}{l}{\textbf{A: 3-Stage Gate Course $\cdot$ Positive Transfer ($-46\%$ Calls, $-12.9\%$ Steps)}} \\
3-Stg & Blank stub ($\mathcal{S}_0{=}\varnothing$) & $0/36$ & $26$ & $0$ & $513\text{k}$ & $513\text{k}$ & $190$ ($99.0\%$) \\
P3 & Opposite-leg skill $v_2$ & $26/36$ & $16$ & $0$ & $366\text{k}$ & $\mathbf{366\text{k}}$ & $\mathbf{192}$ ($\mathbf{100\%}$) \\
\rowcolor{OursRow} ($/192$) & \textbf{Library-checked $p_{\text{init}}$ (Ours)} & $\mathbf{32/36}$ & $\mathbf{14}$ & $104\text{k}$ & $\mathbf{343\text{k}}$ & $447\text{k}$ & $\mathbf{192}$ ($\mathbf{100\%}$) \\
\midrule
\rowcolor{ZoneRow}\multicolumn{8}{l}{\textbf{B: Single-Stage Severe Fault $\cdot$ Structural-Anchor Trade-Off}} \\
Dead & Blank stub (from scratch) & $0/32$ & $\mathbf{22}$ & $0$ & $294\text{k}$ & $294\text{k}$ & $\mathbf{126}$ ($\mathbf{98.4\%}$) \\
\rowcolor{OursRow} $+10\text{ms}$ & \textbf{Healthy 4-leg parent (Default)} & $4/32$ & $23$ & $0$ & $\mathbf{247\text{k}}$ & $\mathbf{247\text{k}}$ & $118$ ($92.2\%$) \\
($/128$) & Weak-leg gait ($28\%$ prior) & $\mathbf{9/32}$ & $25$ & $0$ & $340\text{k}$ & $340\text{k}$ & $112$ ($87.5\%$) \\
\bottomrule
\end{tabularx}
\end{table}

\textbf{Multi-stage gate course: saved skills cut calls and total steps (Table~\ref{tab:e3_warmstart}A).} Initializing Phase~3 from the best checked library skill $p_{\text{init}}$ rather than a blank stub lifted Round-1 practice passes from $0/36$ to $32/36$, reached $192/192$ versus $190/192$ unseen passes, and cut model calls by $46\%$ ($14$ vs.\ $26$). Practice steps fell from $513\text{k}$ to $343\text{k}$ ($-33.2\%$); including the $104\text{k}$ calibration steps spent selecting $p_{\text{init}}$ yields $447\text{k}$ versus $513\text{k}$ total pre-test steps ($-12.9\%$).

\textbf{Single-stage delayed outage: early warm-start gain vs.\ final blank-file performance (Table~\ref{tab:e3_warmstart}B).} Under \texttt{Est./Ext.}, starting from a weak-motor gait gave the strongest first drafts ($35/128$ held-out passes vs.\ $0/128$ from a blank stub; $9/32$ vs.\ $0/32$ on practice). By the end of six rounds, however, the blank initializer led at $126/128$ ($98.4\%$, $22$ calls), followed by the healthy gait at $118/128$ ($92.2\%$, $23$ calls; $95\%$ CI $[-17.2, +3.1]\,\text{pp}$) and the weak-leg gait at $112/128$ ($87.5\%$, $25$ calls; CI $[-21.9, -1.6]\,\text{pp}$), showing that an early warm-start lead did not persist on this severe single-stage shift.

\section{Related Work}
\label{sec:related}

\textbf{Skill Memory and Code-Writing Agents.}
Code-generating agents store reusable skills across digital and embodied tasks~\cite{wang2023voyager,wang2024codeact,chen2026recursia}. Among recent robot-use agents, \emph{SEEK} stores executable manipulation procedures and observed action effects for direct reuse~\cite{guan2026seek}, and \emph{Continual RUAs} maintain spatial memory across mobile tasks~\cite{ma2026continualrua}. High-level planners and RUAs typically compose existing skills or ROS actions~\cite{liang2023cap,chu2026openrua,wu2026worldrua,tziafas2024lrll,li2026solve,cheng2024navila,lu2026aspire,tang2026adahvla,cai2026esi}. For fast control loops, \emph{Robo-Pi} pairs slow LLM reasoning with persistent local code~\cite{liu2026robopi}, \emph{Code to Control} searches across synthesized feature templates with black-box parameter optimization~\cite{ahmed2026codetocontrol}, \emph{RegHarness} revises skills and execution rules through repeated tests~\cite{liu2026regharness}, and \emph{SealedLoop} uses an external judge to evaluate policy updates~\cite{huang2026sealedloop} (surveyed in~\cite{li2026worldtestsuite}). SchemaRUA executes fast local joint code between model calls while studying how calibration walks select archived joint skills when unnamed physical faults return.

\textbf{Physical Feedback and Fault Adaptation.}
Recent embodied harnesses refine skills from execution traces: \emph{Know Your Body} updates explicit body specifications~\cite{lou2026knowbody}, \emph{PhysEvo}, \emph{PyRUA-REAL}, and \emph{COHERE} evolve manipulation programs~\cite{tian2026physevo,wang2026pyrua,mao2026cohere}, \emph{Body-of-Thought} benchmarks humanoid control with real-to-sim feedback~\cite{li2026bodyofthought}, and \emph{RUA-Arena} evaluates foundation models across robot embodiments~\cite{zhang2026ruaarena}. Classical damage recovery instead updates self-models~\cite{bongard2006resilient}, searches pre-computed behavioral maps (\emph{IT\&E}~\cite{cully2015robots}), trains world models online (\emph{DayDreamer}~\cite{wu2022daydreamer}), or deploys neural policies and adapters trained across fault distributions~\cite{lee2020learning,kumar2021rma,ma2024eureka,ma2024dreureka,schulman2017ppo,haarnoja2018sac,tunyasuvunakool2020dmcontrol}, including locked-joint quadruped adaptation (\emph{Rapid Embodiment Adaptation}~\cite{li2026rapidembodiment}) and bus-flagged wheel-legged recovery (\emph{ReLimb}~\cite{chen2026relimb}). Archiving distinct skills also parallels parameter-isolation continual learning~\cite{rusu2016progressive} and test-time program search~\cite{romera2024funsearch,snell2024scaling,gaven2025magellan}. Complementing these studies, SchemaRUA starts from an empty skill library without fault labels or multi-fault pre-training and isolates how feedback detail and pose estimation affect unpowered-leg rewriting (App.~\ref{app:related}).

\section{Conclusion}
\label{sec:conclusion}

A simulated legged robot can retain useful gaits across shifts in motor function and terrain by archiving the joint controllers a frozen model has written and testing them before requesting new code. Across four recorded 20-phase quadruped histories, searching saved skills recovered $310$ more returning trials than keeping the current controller ($745/768$ vs.\ $435/768$), using $85$ short calibration walks and zero new model calls. When one leg lost all active torque and commands arrived $10\,\text{ms}$ late, rewriting the gait passed $119/128$ tests under exact pose versus $30/128$ for fixed-template tuning, while updated motion reports under estimated pose and external evaluation raised passes from $82/128$ to $118/128$. Two primary limitations remain: our learning streams received phase-boundary signals, and onboard self-scoring degraded under complete motor loss. Detecting shifts autonomously and judging recovery reliably on physical hardware are the direct next steps.

\section*{Impact Statement}
This work investigates continual motor skill synthesis and actuator-fault recovery using human-readable control programs. Explicit joint controllers allow engineers to inspect torque limits, feedback signs, and load-sharing equations line by line prior to execution. Deploying generated motor code on physical robots still poses collision risks if unguarded; hardware deployment therefore requires static AST sandboxing, joint torque and velocity limiters, tilt emergency stops, and simulation screening before physical trials (App.~\ref{app:limitations}).

\bibliography{references}
\bibliographystyle{icml2026}

\clearpage
\appendix
\onecolumn
\let\addcontentsline\savedaddcontentsline

\noindent{\color{app_blue}\rule{\linewidth}{1.2pt}}
\vspace{1pt}
\begin{center}
  {\Large\bfseries\color{app_blue} Appendix for \emph{SchemaRUA: Bootstrapping and Re-Bootstrapping Motor Skills for Robot-Use Agents}}
\end{center}
\vspace{-2pt}
\noindent{\color{app_blue}\rule{\linewidth}{0.6pt}}

\startcontents[appendices]
\vspace{-4pt}
\section*{\textcolor{app_blue}{\large Appendix Contents}}
\vspace{-6pt}
\noindent{\color{app_blue}\rule{\linewidth}{0.4pt}}
{\small\printcontents[appendices]{l}{1}{\setcounter{tocdepth}{2}}}
\noindent{\color{app_blue}\rule{\linewidth}{0.4pt}}
\clearpage

\section{Extended Related Work, Paradigm Taxonomy, and Master Ablation Ledger}
\label{app:related}

Complementing Sec.~\ref{sec:related} and Sec.~\ref{sec:exp} in the main text, Appendix~\ref{app:related} compares SchemaRUA against representative embodied control, robot-use agent (RUA), and damage-adaptation frameworks, including recent continual and hardware RUA studies (Table~\ref{tab:app_extended_taxonomy}), and indexes all baseline comparisons, controlled interventions, and regime boundaries across Capabilities~(1)--(4) with uniform sign conventions (Table~\ref{tab:app_capability_ablations}).

\subsection{High-Level Action-Primitive Planners vs.\ Programmatic Skill Formation and Coordination}
Prior primitive-calling frameworks such as \emph{Code as Policies}~\cite{liang2023cap}, \emph{Voyager}~\cite{wang2023voyager}, \emph{LRLL}~\cite{tziafas2024lrll}, \emph{Agentic Skill Discovery}~\cite{zhao2024agenticskill}, \emph{ASPIRE}~\cite{lu2026aspire}, \emph{AdaHVLA}~\cite{tang2026adahvla}, \emph{SOLVE}~\cite{li2026solve}, and \emph{ESI}~\cite{cai2026esi}, alongside recent agentic skill-library and manipulation systems~\cite{zhang2026playful,zhou2026roboaware,wang2026sear,chen2026recursia,feng2026metarobot,guan2026seek,wang2026chase,lai2026towardagentic}, assume a pre-stabilized low-level action layer. This layer typically consists of symbolic game APIs in Minecraft~\cite{wang2023voyager}, Cartesian keypose actions on fixed-base tabletop arms~\cite{liang2023cap,tziafas2024lrll,li2026solve}, or pre-trained neural locomotion skills on legged robots~\cite{lee2020learning,cheng2024navila,nayak2026mimicagent}. Code-library agents such as \emph{Voyager} retrieve saved programs using natural-language task embeddings. Under our unlabeled physical shifts ($\mathcal{S}_0 = \varnothing$, zero fault labels), high-level text retrieval has no fault description to query and no pre-built joint primitive to invoke, motivating SchemaRUA's closed-loop $100\text{--}500\,\text{Hz}$ \textbf{(1) skill formation (bootstrapping)} and rollout-driven \textbf{(3) skill assimilation (recall)}.

Recent robot-use agents (RUAs) and self-improving harness systems, including \emph{OpenRUA}~\cite{chu2026openrua}, \emph{WorldRUA}~\cite{wu2026worldrua}, \emph{Robo-Pi}~\cite{liu2026robopi}, \emph{Continual RUAs}~\cite{ma2026continualrua}, \emph{SEEK}~\cite{guan2026seek} (storing reusable manipulation procedures and observed action effects), \emph{COHERE}~\cite{mao2026cohere}, \emph{Body-of-Thought}~\cite{li2026bodyofthought}, \emph{RUA-Arena}~\cite{zhang2026ruaarena}, \emph{Know Your Body}~\cite{lou2026knowbody}, \emph{PhysEvo}~\cite{tian2026physevo}, \emph{EmbodiedRSI}~\cite{song2026embodiedrsi}, inherited physical RSI~\cite{yang2026compounding}, \emph{PyRUA-REAL}~\cite{wang2026pyrua}, \emph{Skeptic}~\cite{sun2026skeptic}, \emph{RegHarness}~\cite{liu2026regharness} (regulating skill and execution-rule updates across tests), out-of-loop policy judges~\cite{huang2026sealedloop}, and \emph{RoboEvo$^2$}~\cite{liu2026roboevo2} (surveyed in~\cite{li2026worldtestsuite}), show that coding models can operate robots and revise control logic from execution traces~\cite{romera2024funsearch}. Editing motor code in place as a single active script nevertheless exposes two continual hazards: state coupling across multi-stage \textbf{(2) skill coordination (linking)} and program-space forgetting when \textbf{(4) skill accommodation (re-bootstrapping)} overwrites mechanically incompatible prior gaits. SchemaRUA addresses both by combining isolated runtime slots (Def.~\ref{def:slot_call}), training-time prefix locking with terminal-pose handoff reports (\texttt{SchemaRUA-AutoBridge}), append-only archiving with zero-LLM sequential probing (Eq.~\eqref{eq:bank_selector}), and task-selectable memory modes.

\subsection{Reward Synthesis, Repertoire Search, and One-Shot Parameterized Templates}
In reward-design RL frameworks such as \emph{Eureka}~\cite{ma2024eureka} and \emph{DrEureka}~\cite{ma2024dreureka}, an LLM writes a dense reward function while PPO~\cite{schulman2017ppo} or SAC~\cite{haarnoja2018sac} optimizes neural weights in physics suites (\textit{e.g.}, \texttt{dm\_control}~\cite{tunyasuvunakool2020dmcontrol}), whereas \emph{DayDreamer} trains world models online at $20\,\text{Hz}$ on hardware~\cite{wu2022daydreamer}. Adaptive neural controllers such as \emph{RMA}~\cite{kumar2021rma}, \emph{Rapid Embodiment Adaptation}~\cite{li2026rapidembodiment} (locked joints and payloads), and \emph{ReLimb}~\cite{chen2026relimb} (flagged motor-bus faults on wheel-legged hardware) run without deploy-time gradients once pre-trained, yet depend on prior multi-condition neural training or explicit bus fault flags. Repertoire-based damage recovery (\emph{IT\&E / Map-Elites}~\cite{cully2015robots}) avoids online weight updates by pre-computing thousands of parameterized gaits offline prior to deployment and searching that fixed behavioral map via Bayesian trials after damage. SchemaRUA instead starts from an empty archive ($\mathcal{S}_0 = \varnothing$) with zero offline repertoire pre-computation, grows modular programmatic schemas online, and rewrites the control law's structural topology when unpowered limbs invalidate fixed parameterizations, mirroring parameter-isolation continual learning~\cite{rusu2016progressive} in executable program space.

Among programmatic control approaches, \emph{Code to Control}~\cite{ahmed2026codetocontrol} searches across multiple LLM-proposed candidate feature templates with augmented random search (ARS). Our matched-budget one-shot template baseline (\texttt{C2C-Inspired}; Table~\ref{tab:q3_rebootstrapping} and App.~\ref{app:case_studies}) isolates single-round template synthesis plus diagonal CMA-ES against iterative multi-round \textbf{(4) skill accommodation}. When the Round-1 template structure matches the shift, such as Go2 partial torque loss ($48/48$ in $72.0\text{k}$ steps) or the 4-leg-functional hexapod ($48/48$ in $60.0\text{k}$ steps), one-shot template synthesis plus CMA-ES recovers cleanly. When dead motors or icy cross-slopes require structural reorganization beyond the Round-1 template (Go2 M3: $4/48 = 8.3\%$; M2: $16/48 = 33.3\%$), multi-round SchemaRUA diagnoses failure from motion reports and rewrites the gait structure ($60.4\%$ on zero-delay M3; $92.2\%\text{--}93.0\%$ on $10\,\text{ms}$ delayed M3; $100.0\%$ stateless on M2).

\begin{table}[htbp]
\centering
\caption{\textbf{Comparison of representative embodied control, robot-use agent, damage-recovery, and programmatic synthesis frameworks across Capabilities~(1)--(4).} ``N/E'' denotes not evaluated in the cited paper's setup (rather than theoretical impossibility), and ``Pre-tr.'' denotes zero deploy-time gradients after offline neural pre-training. ``Form.'' denotes cold-start skill formation from $\mathcal{S}_0 = \varnothing$, ``Coord.'' denotes reset-free multi-stage coordination, ``Assim.'' denotes zero-call skill recall on returning physical regimes, and ``Accom.'' denotes unpowered-leg structural gait rewriting.}
\label{tab:app_extended_taxonomy}
\scriptsize
\setlength{\tabcolsep}{1.8pt}
\begin{tabularx}{\linewidth}{>{\raggedright\arraybackslash}Xlccccc}
\toprule
\textbf{System / Paradigm} & \textbf{Control Layer} & \textbf{Form.} & \textbf{Coord.} & \textbf{Assim.} & \textbf{Accom.} & \textbf{0-Grad.} \\
\midrule
Code as Policies~\cite{liang2023cap} & Tabletop API script & \xmark & \cmark & N/E & N/E & \cmark \\
Voyager~\cite{wang2023voyager} & Symbolic game API & \xmark & \cmark & Text-RAG & N/E & \cmark \\
LRLL~\cite{tziafas2024lrll} / SOLVE~\cite{li2026solve} & Keypose API & \xmark & \cmark & N/E & N/E & \cmark \\
NaVILA~\cite{cheng2024navila} / AdaHVLA~\cite{tang2026adahvla} & VLA high-level & \xmark & \cmark & N/E & N/E & Pre-tr. \\
ASPIRE~\cite{lu2026aspire} / ESI~\cite{cai2026esi} & Skill/VLA flywheel & \xmark & \cmark & N/E & N/E & Learned \\
\midrule
Eureka~\cite{ma2024eureka} / DrEureka~\cite{ma2024dreureka} & RL reward + DR & \cmark & N/E & N/E & \cmark (RL) & \xmark \\
RMA~\cite{kumar2021rma} / Rapid Embod.~\cite{li2026rapidembodiment} & Neural adapter & \xmark & N/E & Pre-tr. & Locked-Jt & Pre-tr. \\
ReLimb~\cite{chen2026relimb} & Bus-flagged RL & \xmark & N/E & Pre-tr. & Bus-Flag & Pre-tr. \\
DayDreamer~\cite{wu2022daydreamer} & Online world model & \cmark & \cmark & N/E & N/E & \xmark \\
\midrule
Map-Elites IT\&E~\cite{cully2015robots} & Offline gait map & \xmark & N/E & \cmark & Pre-comp. & \cmark \\
Fixed CEM / CMA-ES~\cite{rubinstein1999cem,hansen2001cmaes} & $\bm{\theta} \in \mathbb{R}^d$ template & \xmark & Single-Stg$^\ast$ & \cmark & Locked & \cmark \\
Adaptive CPG + Raibert~\cite{ijspeert2008cpg,raibert1986legged} & CPG/trim $\bm{\theta}$ & \xmark & Single-Stg$^\ast$ & \cmark & Locked & \cmark \\
MPPI-Inspired Search~\cite{williams2017information} & Episodic $\bm{\theta}$ & \xmark & Single-Stg$^\ast$ & \cmark & Locked & \cmark \\
\midrule
Code to Control~\cite{ahmed2026codetocontrol} & Feature templates + ARS & \cmark & Single-Stg & N/E & N/E & \cmark \\
OpenRUA~\cite{chu2026openrua} / WorldRUA~\cite{wu2026worldrua} & ROS / world-model RUA & \xmark & \cmark & N/E & N/E & \cmark \\
SEEK~\cite{guan2026seek} & Procedure + effect mem. & \xmark & \cmark & Proc-Mem & N/E & \cmark \\
Continual RUAs~\cite{ma2026continualrua} & Spatial-memory RUA & \xmark & \cmark & Spat-Mem & N/E & \cmark \\
Robo-Pi~\cite{liu2026robopi} & Async local loop & \cmark & \cmark & N/E & N/E & \cmark \\
Know Your Body~\cite{lou2026knowbody} & Body-spec + script & \cmark & N/E & N/E & Self-Spec & \cmark \\
PhysEvo~\cite{tian2026physevo} / COHERE~\cite{mao2026cohere} & Evolved manip.\ code & \cmark & \cmark & N/E & Manip. & \cmark \\
Body-of-Thought~\cite{li2026bodyofthought} / RUA-Arena~\cite{zhang2026ruaarena} & Whole-body code & \cmark & \cmark & N/E & N/E & \cmark \\
RegHarness~\cite{liu2026regharness} & Regulated skill library & N/E & \cmark & Rule-Reg & N/E & \cmark \\
SealedLoop~\cite{huang2026sealedloop} & Out-of-loop policy judge & N/E & \cmark & Rollback & N/E & Learned \\
\midrule
\rowcolor{OursRow} \textbf{SchemaRUA (Ours)} & \textbf{Joint skill library $\mathcal{S}_t$} & \cmark & \cmark & \cmark & \cmark & \cmark \\
\bottomrule
\multicolumn{7}{p{0.97\linewidth}}{\scriptsize $^\ast$Local matched-budget single-stage baselines (\texttt{C2C-Inspired} uses 1-shot template synthesis $+$ diagonal CMA-ES; Alg.~\ref{alg:app_baselines}) evaluated with $N_{\text{snap}}=0$.}
\end{tabularx}
\end{table}

\subsection{Master Index of Capability-Wise Comparisons, Controlled Ablations, and Boundaries}
\label{app:master_ablations}

Table~\ref{tab:app_capability_ablations} consolidates all cross-paradigm comparisons, single-factor runtime and training interventions, archive-selection ablations, and regime-boundary tests across Capabilities~(1)--(4). Every row reports unseen MuJoCo test pass counts with all failed and aborted trials included in the denominator, and every difference $\Delta$ is signed consistently as \textbf{SchemaRUA (reference setting) minus comparison/ablated setting}.

\begin{table}[!t]
\centering
\caption{\textbf{Master index of capability-wise baseline comparisons, single-factor component ablations, and regime boundaries.} Every difference $\Delta$ is computed as \textbf{Reference SchemaRUA $-$ Comparison/Control}. ``Baseline Comp.'' varies control representation and optimizer across paradigms; ``Runtime Interv.'' modifies execution of identical frozen programs ($0$ retraining); ``Single-Factor Abl.'' alters one mechanism while holding model, prompts, and budgets fixed.}
\label{tab:app_capability_ablations}
\scriptsize
\setlength{\tabcolsep}{2.2pt}
\begin{tabularx}{\linewidth}{ll>{\raggedright\arraybackslash}Xrrrl}
\toprule
\textbf{Capability} & \textbf{Control Type} & \textbf{MuJoCo Task \& Scale (Runs $\times$ Unseen Starts)} & \textbf{SchemaRUA (Ref.)} & \textbf{Control / Ablation} & \textbf{Diff.\ ($\Delta$)} & \textbf{Location} \\
\midrule
(1) Formation & Baseline Comp. & 10-DoF 3D Biped walk+stop from $\mathcal{S}_0{=}\varnothing$ ($3{\times}16$) & $46/48$ ($95.8\%$) & 10-D Oscillator CEM: $0/48$ & $\mathbf{+95.8\,\text{pp}}$ & Table~\ref{tab:q1_bootstrapping} \\
(1) Formation & Baseline Comp. & Barkour 60\,s 5-stage from $\mathcal{S}_0{=}\varnothing$ ($5{\times}32$) & $47/160$ ($29.4\%$) & 24-D CMA-ES / Mono.\ 36R: $0/160$ & $\mathbf{+29.4\,\text{pp}}$ & Table~\ref{tab:q1_bootstrapping} \\
\midrule
(2) Coord. & Runtime Interv. & Frozen 3-stage gate skills ($12{\times}16$, 6.2, $0$ retrain) & Pose gate: $191/192$ & Fixed $1.10/3.60\,\text{s}$ timer: $0/192$ & $\mathbf{+99.5\,\text{pp}}$ & Fig.\ref{fig:q1_bootstrapping}c \\
(2) Coord. & Runtime Interv. & Frozen 3-stage gate skills (step memory retention) & Keep slot $m_k$: $191/192$ & Wipe $m_k$ every tick: $150/192$ & $\mathbf{+21.4\,\text{pp}}$ & Fig.\ref{fig:q1_bootstrapping}c \\
(2) Boundary & Runtime Interv. & Frozen 3-stage gate skills (private slots vs.\ shared dict) & Private slots: $191/192$ & Shared dict+global $t$: $190/192$ & $+0.5\,\text{pp}$ & Fig.\ref{fig:q1_bootstrapping}c \\
(2) Coord. & Train Schedule & Barkour 60\,s 5-stage ($5{\times}32$, 36R matched cap) & \texttt{AutoBridge}: $47/160$ & Fixed $12{+}12{+}12$ lock: $0/160$ & $\mathbf{+29.4\,\text{pp}}$ & Fig.\ref{fig:q1_bootstrapping}a,b \\
\midrule
(3) Assim. & Single-Factor Abl. & 5-phase opposite-leg returns ($12{\times}16$, 6.3, $0$ calls) & Seq.\ probe: $186/192$ & Fixed latest $v_3$: $0/192$ & $\mathbf{+96.9\,\text{pp}}$ & Table~\ref{tab:matched_retention} \\
(3) Assim. & Single-Factor Abl. & 5-phase P3 same-leg returns ($4{\times}16$, 6.3, $0$ calls) & Seq.\ probe: $64/64$ & Fixed earlier $v_2$: $0/64$ & $\mathbf{+100.0\,\text{pp}}$ & Table~\ref{tab:matched_retention} \\
(3) Assim. & Single-Factor Abl. & 4-regime online returns \texttt{\{A,R,L,C\}} ($12{\times}4{\times}16$) & Full archive: $749/768$ & Last-2 distinct code: $680/768$ & $\mathbf{+9.0\,\text{pp}}$ & Table~\ref{tab:fullloop_main}B \\
(3) Assim. & Single-Factor Abl. & 20-phase shared-history returns ($4{\times}12{\times}16$, 6.3, $0$ calls) & Linear 1-probe: $745/768$ & Current-only: $435/768$ & $\mathbf{+40.4\,\text{pp}}$ & Fig.\ref{fig:lifelong20_compact}a \\
(3) Assim. & Single-Factor Abl. & Phase-16 novel compound shift ($4{\times}16$, $\le 1$ call/stream) & 15-ph.\ archive ($0\text{c}$): $60/64$ & Single-script ($1\text{c}$/str): $48/64$ & $\mathbf{+18.8\,\text{pp}}$ & Fig.\ref{fig:lifelong20_compact}b \\
(3) Boundary & Single-Factor Abl. & Mild shifts ($28\%$ FR torque + icy load) returns & Seq.\ probe: $376/384$ & Fixed latest $v_3$: $376/384$ & $0.0\,\text{pp}$ & App.\ref{app:more_results} \\
(3) Probe Cost & Single-Factor Abl. & Multi-archive 1-seed vs.\ 2-seed confirmation ($270$ sel.) & 2-seed pass: $85.6\%$ & 1-seed pass: $82.0\%$ & $+3.6\,\text{pp}$ & App.\ref{app:more_results} \\
\midrule
(4) Accom. & Single-Factor Abl. & Dead FR $+10\,\text{ms}$, Exact Pose ($8{\times}16$, 6.3) & Open code: $119/128$ & 16-Param template: $30/128$ & $\mathbf{+69.5\,\text{pp}}$ & Table~\ref{tab:q3_rebootstrapping}A \\
(4) Accom. & Single-Factor Abl. & Dead FR $+10\,\text{ms}$, Clean $>0.4\,\text{s}$ foot-only ($8{\times}16$) & Open code: $88/128$ & 16-Param template: $0/128$ & $\mathbf{+68.8\,\text{pp}}$ & Table~\ref{tab:q3_rebootstrapping}A \\
(4) Boundary & Single-Factor Abl. & Dead FR $0\,\text{ms}$ delay, Exact Pose ($8{\times}16$, 6.2) & Open code: $123/128$ & 16-Param numeric: $121/128$ & $+1.6\,\text{pp}$ & Table~\ref{tab:app_contact_impulse} \\
(4) Granularity & Single-Factor Abl. & \texttt{E7}: Structured report L3 vs.\ binary L1 / scalar L2 (Est.) & L3 ($23\text{c}$): $118/128$ & L1 / L2 ($48\text{c}$): $0/128$ & $\mathbf{+92.2\,\text{pp}}$ & Fig.\ref{fig:q3_rebootstrapping}c \\
(4) Feedback & Single-Factor Abl. & \texttt{E7}: Iterative L3 vs.\ up-to-6-draft L0 (Est., Pass) & Iterative L3: $118/128$ & Independent L0: $82/128$ & $\mathbf{+28.1\,\text{pp}}$ & Fig.~\ref{fig:q3_rebootstrapping}b,c \\
(4) Feedback & Single-Factor Abl. & Dead FR $+10\,\text{ms}$, Est.\ Pose, Clean $>0.4\,\text{s}$ ($8{\times}16$) & Iterative: $104/128$ & Independent: $79/128$ & $\mathbf{+19.5\,\text{pp}}$ & Fig.~\ref{fig:q3_rebootstrapping}b \\
(4) Oracle Gap & Single-Factor Abl. & \texttt{E7}: Label-free L3 ($23\text{c}$) vs.\ fault-label oracle L4 ($11\text{c}$) & Label-free L3: $118/128$ & Fault oracle L4: $122/128$ & $-3.1\,\text{pp}$ & Fig.~\ref{fig:q3_rebootstrapping}c \\
(4) Feedback & Single-Factor Abl. & Dead FR $0\,\text{ms}$, Exact Pose + Ext.\ Eval ($8{\times}16$, 6.2) & Iterative: $123/128$ & Independent: $76/128$ & $\mathbf{+36.7\,\text{pp}}$ & App.~\ref{app:more_results} \\
(4) Fbk.\ Bound. & Single-Factor Abl. & Dead FR $+10\,\text{ms}$, Exact Pose + Ext.\ Eval (Pass) & Iterative: $119/128$ & Independent: $124/128$ & $-3.9\,\text{pp}$ & Fig.~\ref{fig:q3_rebootstrapping}b \\
(4) Fbk.\ Bound. & Single-Factor Abl. & Dead FR $+10\,\text{ms}$, Exact Pose, Clean $>0.4\,\text{s}$ ($8{\times}16$) & Iterative: $88/128$ & Independent: $122/128$ & $-26.6\,\text{pp}$ & Fig.~\ref{fig:q3_rebootstrapping}b \\
(4) Fbk.\ Bound. & Joint Boundary & Dead FR $+10\,\text{ms}$, Est.\ Pose + Onboard Self-Eval & Iterative: $42/128$ & Independent: $67/128$ & $-19.5\,\text{pp}$ & Table~\ref{tab:q3_rebootstrapping}A \\
(4) Warm-Start & Single-Factor Abl. & \texttt{E3}A: 3-stage P3 archive prior ($14\text{c}$) vs.\ zero stub ($26\text{c}$) & Archive $p_{\text{init}}$: $192/192$ & Zero stub: $190/192$ & $+1.0\,\text{pp}$ ($-12\text{c}$) & Table~\ref{tab:e3_warmstart} \\
(4) Anchor Bias & Single-Factor Abl. & \texttt{E3}B: 1-stage Dead+$10\,\text{ms}$ Est.\ parent vs.\ zero stub & Healthy $p_{\text{init}}$: $118/128$ & Zero stub ($22\text{c}$): $126/128$ & $-6.2\,\text{pp}$ & Table~\ref{tab:e3_warmstart} \\
\bottomrule
\end{tabularx}
\end{table}

\section{Formal Definitions, Propositions, and Mechanistic Proofs}
\label{app:proofs}

To keep the main text concise, Sec.~\ref{sec:prelim} and Sec.~\ref{sec:method} present intuitive statements of Propositions~\ref{prop:rank_deficiency} and~\ref{prop:probe_bound}. Appendix~\ref{app:proofs} states their formal versions and proofs alongside our slot-isolation guarantee (Lemma~\ref{prop:slot_isolation}) and discrete-time slip filter analysis (Lemma~\ref{prop:slip_windup}).

\textbf{Formal Closed-Loop Rollout Semantics and Dual Cost Ledger.}
Under physical regime $w \in \mathcal{W}$ with discrete-time MuJoCo transition dynamics $s_{k+1} = \mathcal{T}_w\big(s_k, \mathrm{clip}(\bm{a}_k, \bm{a}_{\min}, \bm{a}_{\max})\big)$, an AST-verified stateful Python program $p \in \mathcal{P}$ induces a deterministic step map $(\bm{a}_k, m_{k+1}) = p(o_k, \Delta t, m_k)$ from $m_0 = \varnothing$ with zero mid-episode state restorations ($N_{\text{snap}} \equiv 0$). Every campaign records the primary cost pair $(N_{\text{LLM}},\, N_{\text{steps}} = N_{\text{dev}} + N_{\text{prefix}} + N_{\text{probe}})$ alongside $N_{\text{snap}} \equiv 0$; when returned by the model endpoint, per-call token counts $(T_{\text{in}}, T_{\text{out}}, T_{\text{reas}})$ are logged separately (present in \texttt{clean\_v1} transcripts; marked \texttt{N/A} rather than imputed on subscription proxy responses where \texttt{metrics.usage} is omitted by the transport wrapper).

\subsection{Formal Statement and Proof of Proposition~\ref{prop:rank_deficiency} (Support Limitation Under Limb Loss)}

\begin{tcolorbox}[enhanced, frame hidden, colback=propBack, arc=1.0mm, left=6pt, right=6pt, top=4pt, bottom=4pt, before skip=4pt, after skip=4pt]
\textbf{Formal Proposition~\ref{prop:rank_deficiency} (Quasi-Static Support Limitation of Fixed Stance Schedules).}
\emph{Suppose actuator loss sets motor authority $\bm{D}_{w,\ell} = \alpha \bm{I}_{n_\ell}$ on limb subset $\mathcal{F} \subset \{1,\dots,L\}$, so applied joint torques satisfy $\bm{\tau}^{\text{applied}}_\ell(o,\bm{\theta}) = \alpha\,\bm{\tau}_\ell(o,\bm{\theta})$.}
\emph{(1) \textbf{Weak Motor ($\alpha > 0$):} Holding the underlying command fixed inside unsaturated torque bounds, scaling $\gamma_\ell(\bm{\theta}) \in [0,\gamma_{\max}]$ recovers up to $\min(1, \alpha\gamma_{\max})$ of the nominal active torque command on $\ell \in \mathcal{F}$ ($\alpha\gamma_{\max}=0.70$ on Go2 M1).}
\emph{(2) \textbf{Dead Motor ($\alpha = 0$):} For every $\bm{\theta} \in \Theta$, $\bm{\tau}^{\text{applied}}_\ell(o,\bm{\theta}) \equiv \bm{0}$ and $\nabla_{\bm{\theta}}\bm{\tau}^{\text{applied}}_\ell \equiv \bm{0}$ on $\ell \in \mathcal{F}$. Whenever $|\mathcal{I}_{\text{stance}}(\phi) \setminus \mathcal{F}| = 1$ leaves a single active point foot $\bm{p}_{\ell^\star}$ grounded at CoM offset $\|\bm{c}_{xy} - \bm{p}_{\ell^\star,xy}\|_2 > \epsilon > 0$ and no other contact (including passive touches of $\ell \in \mathcal{F}$) supplies a balancing moment, no quasi-static ground force at $\bm{p}_{\ell^\star}$ cancels gravity $\|\bm{\tau}_{\text{grav}}(\bm{p}_{\ell^\star})\|_2 \ge M_{\text{tot}} g \epsilon > 0$. Accommodating $p' \in \mathcal{P}$ can instead shift support across a three-foot triangle on a quadruped or alternating two-foot diagonal pairs on a hexapod.}
\end{tcolorbox}

\begin{proof}
Consider a rigid torso of mass $M_{\text{tot}}$ with center of mass (CoM) $\bm{c} = (c_x, c_y, c_z)^\top \in \mathbb{R}^3$ ($c_z > 0$) and $L$ limbs indexed by $\ell \in \{1,\dots,L\}$. Under a parameterized fixed-template controller $p_{\bm{\theta}}$ ($\bm{\theta} \in \Theta \subset \mathbb{R}^d$), each limb $\ell$ has $n_\ell = 3$ actuated joints with foot Jacobian $\bm{J}_\ell(\bm{q}_\ell) \in \mathbb{R}^{3 \times 3}$ and template torque command $\bm{\tau}_\ell^{\text{nom}}(o, \bm{\theta}) = \gamma_\ell(\bm{\theta})\,\bm{u}_\ell(o, \bm{\theta}_{\setminus \gamma})$, where $\gamma_\ell(\bm{\theta}) \in [0, \gamma_{\max}]$ denotes per-limb gain scaling. Under motor authority matrix $\bm{D}_{w,\ell} = \alpha \bm{I}_3$ on damaged limb subset $\mathcal{F} \subset \{1,\dots,L\}$ and $\bm{D}_{w,\ell} = \bm{I}_3$ for $\ell \notin \mathcal{F}$, the applied joint torque is
\begin{equation}
  \bm{\tau}_\ell^{\text{applied}}(o, \bm{\theta}) = \bm{D}_{w,\ell}\,\bm{\tau}_\ell^{\text{nom}}(o, \bm{\theta}) =
  \begin{cases}
    \alpha\,\gamma_\ell(\bm{\theta})\,\bm{u}_\ell(o, \bm{\theta}_{\setminus \gamma}), & \ell \in \mathcal{F}, \\
    \gamma_\ell(\bm{\theta})\,\bm{u}_\ell(o, \bm{\theta}_{\setminus \gamma}), & \ell \notin \mathcal{F}.
  \end{cases}
\end{equation}

\textbf{Part 1 (Weak Motor, $\alpha > 0$):}
Let $\bm{\theta}_0 \in \Theta$ denote the healthy parent parameter vector with nominal gain $\gamma_\ell(\bm{\theta}_0) = 1$. Holding the underlying command fixed and assuming unsaturated actuation, setting $\gamma_\ell(\bm{\theta}) = \min(\gamma_{\max}, 1/\alpha)$ on $\ell \in \mathcal{F}$ recovers a fraction $\alpha\gamma_\ell(\bm{\theta}) = \min(1, \alpha\gamma_{\max})$ of the nominal active torque command. On Go2 Regime M1 ($\alpha = 0.28$, $\gamma_{\max} = 2.50$), this upper fraction is $0.70$ (realized contact force and whole-body stance stiffness also depend on closed-loop posture dynamics; empirically, CEM-16 and CMA-ES-16 reach $32/48 = 66.7\%$).

\textbf{Part 2 (Dead Motor, $\alpha = 0$):}
When $\alpha = 0$, $\bm{\tau}_\ell^{\text{applied}}(o, \bm{\theta}) \equiv \bm{0}$ and $\nabla_{\bm{\theta}} \bm{\tau}_\ell^{\text{applied}}(o, \bm{\theta}) \equiv \bm{0}$ for all $\bm{\theta} \in \Theta$ and $\ell \in \mathcal{F}$, so damaged limbs cannot generate active stance wrenches. Consider any phase interval $\Phi_{\text{single}}$ of the locked periodic schedule where $|\mathcal{I}_{\text{stance}}(\phi) \setminus \mathcal{F}| = 1$:
\begin{itemize}[leftmargin=1.5em,itemsep=1pt]
  \item \emph{Quadruped Diagonal Trot under $\mathcal{F} = \{\mathrm{FR}\}$:} During Pair~A stance ($\{\mathrm{FL}, \mathrm{RR}\}$ in swing), $\mathcal{I}_{\text{stance}}(\phi) \setminus \mathcal{F} = \{\mathrm{RL}\}$ (cardinality $1$).
  \item \emph{Hexapod $3{+}3$ Tripod under $\mathcal{F} = \{\mathrm{FR}, \mathrm{ML}\}$:} During Tripod~A stance ($\{\mathrm{FL}, \mathrm{MR}, \mathrm{RL}\}$ in swing), $\mathcal{I}_{\text{stance}}(\phi) \setminus \mathcal{F} = \{\mathrm{RR}\}$ (cardinality $1$).
\end{itemize}
Let $\ell^\star$ denote the sole active point foot at $\bm{p}_{\ell^\star} = (p_x, p_y, 0)^\top \in \mathbb{R}^3$ applying contact force $\bm{f}_{\ell^\star} = (f_x, f_y, f_z)^\top$ inside friction cone $\mathcal{K}_\mu = \{\bm{f} : f_z \ge 0,\; \sqrt{f_x^2 + f_y^2} \le \mu f_z\}$ with zero point-foot ankle torque. Taking moments about $\bm{p}_{\ell^\star}$, gravity produces
\begin{equation}
  \bm{\tau}_{\text{grav}}(\bm{p}_{\ell^\star}) = (\bm{c} - \bm{p}_{\ell^\star}) \times (0, 0, -M_{\text{tot}} g)^\top =
  \begin{bmatrix}
    -(c_y - p_y) M_{\text{tot}} g \\
    +(c_x - p_x) M_{\text{tot}} g \\
    0
  \end{bmatrix},
\end{equation}
whereas $\bm{f}_{\ell^\star}$ acts through $\bm{p}_{\ell^\star}$ and exerts zero moment $(\bm{p}_{\ell^\star} - \bm{p}_{\ell^\star}) \times \bm{f}_{\ell^\star} = \bm{0}$ for every $\bm{\theta} \in \Theta$. Whenever $\|\bm{c}_{xy} - \bm{p}_{\ell^\star,xy}\|_2 > \epsilon > 0$ (\textit{e.g.}, Go2 $\bm{p}_{\mathrm{RL}}$ lies $\approx 0.24\,\text{m}$ from nominal $\bm{c}_{xy}$ at standing angles $(0, 0.78, -1.56)$), the instantaneous centroidal angular momentum rate about $\bm{p}_{\ell^\star}$ satisfies $\|\dot{\bm{L}}_{\bm{p}_{\ell^\star}}\|_2 = \|\bm{\tau}_{\text{grav}}(\bm{p}_{\ell^\star})\|_2 \ge M_{\text{tot}} g \epsilon > 0$, showing that static or quasi-static single-foot balance is impossible. This instantaneous wrench limit does not preclude dynamic gaits or passive dragging (\textit{e.g.}, hexapod CEM-12 keeps $30/48$ via short-stroke dragging, and 16-parameter LLM trot tuning reaches $13/128$ and $30/128$ on delayed Go2 M3, whereas continuous Go2 optimizers score $0/48$ on zero-delay M3 and $\le 1/128$ for 32-D CMA-ES on delayed M3).

Conversely, structural accommodation $p' \in \mathcal{P}$ can reconfigure the programmed gait phases: (i) on the hexapod ($L=6, |\mathcal{F}|=2$), rewriting phases to $\bm{\phi}_{2+2} = (0, 0, 0.5, 0.5, 0, 0.5)$ pairs the four powered legs into alternating diagonal stances $\{\mathrm{FL}, \mathrm{RR}\}$ and $\{\mathrm{MR}, \mathrm{RL}\}$; and (ii) on the quadruped ($L=4, |\mathcal{F}|=1$), zeroing leg-0 weight $w_0 = 0$ shifts commanded stance load onto $\{\mathrm{FL}, \mathrm{RR}, \mathrm{RL}\}$.
\end{proof}

\subsection{Formal Definition~\ref{def:slot_call} and Proof of Lemma~\ref{prop:slot_isolation} (Slot Isolation)}

\begin{definition}[Slot-Isolated Skill Invocation]
\label{def:slot_call}
Given skill archive $\mathcal{S} = \{(\mathrm{id}_j, p_j, c_j)\}$ with clock mode $c_j \in \{\texttt{local}, \texttt{global}\}$, calling \texttt{call\_skill}$(\mathrm{id}_j, o_k, \Delta t, m_k, \sigma, r)$ at skill slot $\sigma \in \Sigma$ and reset flag $r \in \{\texttt{True}, \texttt{False}\}$ accesses sub-dictionary $m_k[\texttt{\_skill\_slots}][\sigma] = (\mathrm{id}_{\text{prev}}, t_{\text{start}}, m_k^{(\sigma)})$. When $\sigma$ is absent or $r = \texttt{True}$, the runtime initializes $(\mathrm{id}_j, o_k[\texttt{time\_s}], \varnothing)$ (raising \texttt{ValueError} if $\sigma$ is occupied by $\mathrm{id}_{\text{prev}} \neq \mathrm{id}_j$ with $r = \texttt{False}$ in \texttt{skill\_runtime.py}) and sets local time $\tilde{t}_k = o_k[\texttt{time\_s}] - t_{\text{start}}$ when $c_j = \texttt{local}$.
\end{definition}

\begin{lemma}[Memory Non-Interference and Full-State Time-Shift Invariance]
\label{prop:slot_isolation}
Assume deterministic, time-homogeneous dynamics and observations, identical complete entry states $s_{k_{m-1}}$ (including actuator-delay buffers, estimator state, and future external inputs/noise), exact integer-tick local counters $\tilde{t}_{k_{m-1}+\nu} = \nu\Delta t$, and a parent router that does not modify inactive slots over $0 = k_0 < k_1 < \dots < k_M \le H$. For AST-verified pure skills $(p_1,\dots,p_M)$ on distinct slots $\sigma_1,\dots,\sigma_M$, inactive slots satisfy $m_{k+1}^{(\sigma_{m'})} = m_k^{(\sigma_{m'})}$ for $m' \neq m$, and $p_m$'s rollout from $s_{k_{m-1}}$ matches standalone execution from $(s_{k_{m-1}}, \tilde{t}_0=0, m_0=\varnothing)$. Because the runtime subtracts floating-point timestamps, exact-counter invariance does not guarantee bitwise trajectory equality across threshold branches.
\end{lemma}

\begin{proof}
Let $\Sigma = \{\sigma_1,\dots,\sigma_M\}$ be pairwise distinct slot keys ($\sigma_m \neq \sigma_{m'}$ for $m \neq m'$). Each AST-verified skill $p_m$ obeys our static purity rules (Table~\ref{tab:app_ast_rules}), banning \texttt{global}/\texttt{nonlocal} statements, module mutation, closures over mutable outer state, and external I/O; thus $p_m$ is a pure deterministic function of $(\tilde{o}_k, \Delta t, \tilde{m})$.

\textbf{Claim (i) (Cross-Skill Memory Non-Interference):}
For $k \in [k_{m-1}, k_m)$ when the parent does not mutate inactive entries of \texttt{\_skill\_slots}, \texttt{call\_skill}$(\mathrm{id}_m, o_k, \Delta t, m_k, \sigma_m, r_k)$ passes a deep copy of $m_k^{(\sigma_m)}$ to $p_m$ and writes the returned dictionary exclusively back to $\sigma_m$; hence $m_{k+1}^{(\sigma_{m'})} = m_k^{(\sigma_{m'})}$ for all $m' \neq m$.

\textbf{Claim (ii) (Local-Clock Time-Shift Invariance Under Exact Tick Counters):}
At stage entry $k = k_{m-1}$ with $m_{k_{m-1}}^{(\sigma_m)} = \varnothing$ and identical complete state $s_{k_{m-1}}$ (generalized coordinates, velocities, contacts, delay/estimator buffers, and future external inputs), exact local tick timing $\tilde{t}_{k_{m-1}+\nu} = \nu\Delta t$ gives identical sensor inputs $\tilde{o}_{k_{m-1}+\nu}$ at $\nu=0$ for both the slot-invoked rollout and standalone execution from $(s_0' = s_{k_{m-1}}, \tilde{t}_0'=0, m_0'=\varnothing)$, yielding identical commands, updated memories, and next states by induction on $\nu \ge 0$. In Python floating-point arithmetic, $(k_{m-1}+\nu)\Delta t - k_{m-1}\Delta t$ can differ from $\nu\Delta t$ at machine precision ($\sim 10^{-15}\,\text{s}$). Small differences can grow over time or change a decision near a timing threshold.
\end{proof}

\subsection{Formal Statement and Proof of Proposition~\ref{prop:probe_bound} (Sequential Assimilation Probe Risk)}

\begin{tcolorbox}[enhanced, frame hidden, colback=propBack, arc=1.0mm, left=6pt, right=6pt, top=4pt, bottom=4pt, before skip=4pt, after skip=4pt]
\textbf{Formal Proposition~\ref{prop:probe_bound} (False-Acceptance Risk Bound of Sequential Priority Probe Assimilation).}
\emph{Draw calibration and test starts $(\xi_{\text{cal}}, \xi_{\text{test}}) \stackrel{\text{i.i.d.}}{\sim} \mathcal{D}_{\Xi}$. Let causal candidate set $\mathcal{S}_{\text{cand}}(q) = \{j \le K : \psi_{\text{pre},j}(q) = 1\}$ be ordered by deterministic priority $\pi = (j_1,\dots,j_m)$, and let $j^\star = j_{r^\star}$ be the first compatible skill in $\pi$ with failure probability $\Pr_{\xi \sim \mathcal{D}_{\Xi}}[\mathbb{I}_{\text{succ}}(\tau(p_{j^\star}, w, \xi)) = 0] \le \delta < 1$. Let $G = \{\mathbb{I}_{\text{succ}}(\tau(p_{j^\star}, w, \xi_{\text{cal}})) = 1\}$ ($\Pr[G] \ge 1-\delta$), and suppose each of the $m_{\text{bad}}^{\prec} = |\mathcal{S}_{\text{bad}}^{\prec j^\star}|$ mismatched skills ranked ahead of $j^\star$ passes $\xi_{\text{cal}}$ with probability at most $\beta_{\text{probe}}$. Under sequential early-stop assimilation (Eq.\eqref{eq:bank_selector}): (i) on event $G$, probing uses $0$ LLM calls and at most $r^\star H \le m H$ simulation steps; and (ii) test failure probability $F = \{\mathbb{I}_{\text{succ}}(\tau(p_{\hat{\jmath}}, w, \xi_{\text{test}})) = 0\}$ satisfies $\Pr[F \mid G] \le m_{\text{bad}}^{\prec}\beta_{\text{probe}} + \delta$ and $\Pr[F] \le m_{\text{bad}}^{\prec}\beta_{\text{probe}} + 2\delta$.}
\end{tcolorbox}

\begin{proof}
Let $E = E_{\text{bad}}^{\prec} = \bigcup_{j \in \mathcal{S}_{\text{bad}}^{\prec j^\star}} \{\mathbb{I}_{\text{succ}}(\tau(p_j, w, \xi_{\text{cal}})) = 1\}$ denote the event that at least one mismatched candidate ranked before $j^\star = j_{r^\star}$ passes $\xi_{\text{cal}}$. Boole's union bound gives
\begin{equation}
  \Pr_{\xi_{\text{cal}}}[E] \le \sum_{j \in \mathcal{S}_{\text{bad}}^{\prec j^\star}} \Pr_{\xi_{\text{cal}}}\big[\mathbb{I}_{\text{succ}}(\tau(p_j, w, \xi_{\text{cal}})) = 1\big] \le m_{\text{bad}}^{\prec}\beta_{\text{probe}}.
\end{equation}
Whenever $G$ holds, at least one candidate in $\{j_1,\dots,j_{r^\star}\}$ passes $\xi_{\text{cal}}$, so sequential probing terminates at some index $k^\star \le r^\star$, consuming $0$ LLM calls and at most $r^\star H \le m H$ steps (proving (i)). Because $\hat{\jmath}(\xi_{\text{cal}})$ depends only on $\xi_{\text{cal}}$ and $\xi_{\text{test}} \sim \mathcal{D}_{\Xi}$ is independent of $\xi_{\text{cal}}$: on $G \cap \neg E$, early-stop selects $\hat{\jmath} = j^\star$ and $\Pr[F \mid G \cap \neg E] \le \delta$; on $G \cap E$, $\Pr[F \mid G \cap E] \le 1$. Conditioning on $G$ (with $\Pr[G] \ge 1 - \delta > 0$, hence $(1-\delta)/\Pr[G] \le 1$) yields
\begin{align}
  \Pr[F \mid G] &\le \delta\big(1 - \Pr[E \mid G]\big) + 1 \cdot \Pr[E \mid G] = \delta + (1 - \delta)\,\frac{\Pr[E \cap G]}{\Pr[G]} \nonumber \\
  &\le \delta + \Pr[E \cap G] \le \delta + \Pr[E] \le \delta + m_{\text{bad}}^{\prec}\beta_{\text{probe}}.
\end{align}
Unconditionally, $\Pr[F] = \Pr[F \cap G] + \Pr[F \cap \neg G] \le (\delta\,\Pr[G] + \Pr[E \cap G]) + \Pr[\neg G] \le \delta + m_{\text{bad}}^{\prec}\beta_{\text{probe}} + \delta = m_{\text{bad}}^{\prec}\beta_{\text{probe}} + 2\delta$ (proving (ii)). If $\xi_{\text{cal}}$ is instead fixed deterministically, the bound applies with respect to the sampling distribution from which $(\xi_{\text{cal}}, \xi_{\text{test}})$ are drawn (\textit{e.g.}, seed randomization across runs).
\end{proof}

\subsection{Discrete-Time Integral Windup vs.\ Exponential Filter Lag Under Contact Slip}

\begin{lemma}[Integral Windup and Exponential Filter Lag vs.\ Stateless Control]
\label{prop:slip_windup}
Consider lateral corridor stabilization under cross-slope gravity bias and intermittent low-friction slip disturbances $\{\eta_k\}_{k=0}^{H-1}$ with bounded lateral ground force $|f_y| \le \mu M_{\text{tot}} g$.
\begin{enumerate}[leftmargin=1.6em,itemsep=1pt,topsep=2pt]
  \item \textbf{Unclamped Integral Accumulator ($\lambda = 1$):} For $\gamma, K_m, u_{\max} > 0$ and $m_0 \ge 0$, an unclamped integral state $m_{k+1} = m_k + \gamma y_k \Delta t$ driving $u_k = \mathrm{clip}(-K_p y_k - K_m m_k, -u_{\max}, u_{\max})$ grows monotonically over any interval where $y_k > 0$ persists up to zero-crossing $y_{k^\star} = 0$, leaving positive residual $m_{k^\star} > m_0 \ge 0$ (integrator windup).
  \item \textbf{First-Order Exponential Filter ($\lambda \in (0,1)$):} For $v_k = (y_k - y_{k-1})/\Delta t$ ($k \ge 1$), the same-tick filter $m_k = \lambda m_{k-1} + (1-\lambda) v_k$ satisfies $|m_k| \le \max\{|m_0|, \max_{1 \le j \le k} |v_j|\}$, remaining bounded while introducing low-frequency group delay $\tau_{\text{group}} = \lambda \Delta t / (1-\lambda)$ relative to its sampled velocity input $v_k$ ($81.3\,\text{ms}$ at $\lambda=0.976, \Delta t=2\,\text{ms}$; the common approximation $\Delta t / (1-\lambda) = 83.3\,\text{ms}$ represents a characteristic time scale rather than exact group delay).
  \item \textbf{Stateless Clock-Indexed Control ($m_k \equiv \varnothing$):} Conditioned on the complete current observation $o_k$ and clock $k\Delta t$, any memoryless controller $\bm{a}_k = \pi(o_k, (k\Delta t / T_p) \bmod 1)$ has zero dependence on prior disturbance history beyond $o_k$, incurring zero internal accumulator windup and zero software filter lag.
\end{enumerate}
\end{lemma}

\begin{proof}
For (1), if $y_j > 0$ for $j \in \{0,\dots,k^\star-1\}$ with $\gamma > 0$ and $m_0 \ge 0$, then $m_{k^\star} = m_0 + \gamma \sum_{j=0}^{k^\star-1} y_j \Delta t > m_0 \ge 0$, producing non-zero command $\mathrm{clip}(-K_m m_{k^\star}, -u_{\max}, u_{\max})$ at $y_{k^\star} = 0$. For (2), unrolling $m_k = \lambda m_{k-1} + (1-\lambda)v_k$ gives $m_k = \lambda^k m_0 + (1-\lambda)\sum_{j=1}^k \lambda^{k-j} v_j$; since $\lambda^k + (1-\lambda)\sum_{j=1}^k \lambda^{k-j} = 1$ with non-negative weights, $|m_k| \le \max\{|m_0|, \max_{1 \le j \le k} |v_j|\}$. Its discrete transfer function $H(z) = \frac{1-\lambda}{1 - \lambda z^{-1}}$ from $v_k$ to $m_k$ has low-frequency group delay $\tau_{\text{group}} = \frac{\lambda}{1-\lambda}\Delta t \approx 81.3\,\text{ms}$ at $\lambda=0.976, \Delta t=2\,\text{ms}$ (with continuous-velocity midpoint delay adding $\Delta t/2 = 1.0\,\text{ms}$ for $82.3\,\text{ms}$, whereas $\Delta t/(1-\lambda) \approx 83.3\,\text{ms}$ is a first-order time-scale approximation). Claim (3) holds immediately because $\pi(o_k, \phi_k)$ is a function of $(o_k, k\Delta t \bmod T_p)$ alone without recurrent software state $m_k$.
\end{proof}

\section{Algorithmic Pseudocode and Runtime Sandbox Governance}
\label{app:algorithms}

Appendix~\ref{app:algorithms} provides the full implementation-level continual episode-boundary pseudocode (Alg.~\ref{alg:app_full_physci}, complementing the high-level overview in Alg.~\ref{alg:physci}), together with our deterministic slot executor, AST sandbox verifier, and baseline optimization procedures.

\begin{algorithm}[htbp]
\caption{Implementation-Level SchemaRUA Continual Loop (Hash Deduplication, Mode Flags, and Dual Cost Ledger)}
\label{alg:app_full_physci}
\footnotesize
\begin{algorithmic}[1]
\REQUIRE Kinematics, gate criteria, seeds $(\xi_{\text{cal}}, \Xi_{\text{dev}})$, round cap $R$, learning flag $\texttt{allow\_learn} \in \{0,1\}$, memory mode $\mu_{\text{mem}} \in \{\texttt{slot}, \texttt{stateless}\}$, skill archive $\mathcal{S}_t$, active controller $p_{\text{act}}$.
\ENSURE Deployed controller $p^\star$, updated archive $\mathcal{S}_{t+1}$, cost ledger $(N_{\text{LLM}}, N_{\text{steps}})$ with $N_{\text{snap}} = 0$.
\IF{$\mathcal{S}_t \neq \varnothing$}
  \STATE Deduplicate $\mathcal{S}_{\text{cand}} \subseteq \mathcal{S}_t$ by SHA-256 code hash into priority list $\pi = (j_1,\dots,j_m)$ ($p_{\text{act}}$ first, then newest-to-oldest or static contract match).
  \FOR{$k = 1, \dots, m$}
    \STATE Roll out $p_{j_k}$ on $\xi_{\text{cal}}$; charge simulation ticks to $N_{\text{steps}}$ (Eq.\eqref{eq:bank_selector}).
    \IF{$\mathrm{Pass}(p_{j_k}, \xi_{\text{cal}}) = 1$} \RETURN $p_{j_k}, \mathcal{S}_t, (N_{\text{LLM}}, N_{\text{steps}})$ \ENDIF
  \ENDFOR
  \STATE Set $p_{\text{init}} \leftarrow \arg\max_{p \in \pi} J(p, \xi_{\text{cal}})$ (tie-broken by priority order $\pi$).
  \IF{$\texttt{allow\_learn} = 0$} \RETURN $p_{\text{init}}, \mathcal{S}_t, (N_{\text{LLM}}, N_{\text{steps}})$ \ENDIF
\ELSE
  \IF{$\texttt{allow\_learn} = 0$} \RETURN \textsc{NoAvailableSkill}, $\varnothing, (0, 0)$ \ENDIF
  \STATE Set $p_{\text{init}} \leftarrow$ zero-command stub.
\ENDIF
\STATE Evaluate $p_{\text{init}}$ on $\Xi_{\text{dev}}$ under $\mu_{\text{mem}}$ (charging ticks to $N_{\text{steps}}$); set $p_{\text{best}} \leftarrow p_{\text{init}}$, $p_{\text{base}} \leftarrow p_{\text{init}}$.
\FOR{round $r = 1, \dots, R$}
  \IF{$\mathrm{PassCount}(p_{\text{best}}, \Xi_{\text{dev}}) = |\Xi_{\text{dev}}|$} \STATE \textbf{break} \ENDIF
  \STATE Sanitize $\Xi_{\text{dev}}$ rollouts into structured motion report from 19-field whitelist ($0$ fault or terrain labels).
  \STATE Query frozen LLM from $p_{\text{base}}$ for candidate $p_{\text{cand}}$; $N_{\text{LLM}} \leftarrow N_{\text{LLM}} + 1$.
  \IF{$p_{\text{cand}}$ passes AST sandbox (\texttt{VerifyAndCompileAST})}
    \STATE Evaluate $p_{\text{cand}}$ on $\Xi_{\text{dev}}$ under $\mu_{\text{mem}}$; charge simulation ticks to $N_{\text{steps}}$.
    \IF{$(\mathrm{PassCount}, \bar{J})(p_{\text{cand}}) > (\mathrm{PassCount}, \bar{J})(p_{\text{best}})$ ($\ge$ in non-lifelong single-stage loops)} \STATE $p_{\text{best}} \leftarrow p_{\text{cand}}$ \ENDIF
    \STATE Update $p_{\text{base}} \leftarrow p_{\text{best}}$ (single-stage / locked-prefix) or $p_{\text{cand}}$ (full-package stream).
  \ENDIF
\ENDFOR
\STATE $\mathcal{S}_{t+1} \leftarrow \mathcal{S}_t \cup \{(p_{\text{best}}, \text{contract})\}$; \textbf{return} $p_{\text{best}}, \mathcal{S}_{t+1}, (N_{\text{LLM}}, N_{\text{steps}})$.
\end{algorithmic}
\end{algorithm}

\begin{algorithm}[htbp]
\caption{\texttt{SchemaRUA-Lifelong} Two-Second Response-Fingerprint Shortlist and Two-Pose Confirmation}
\label{alg:app_lifelong_fp}
\footnotesize
\begin{algorithmic}[1]
\REQUIRE Phase-1 diagnostic program $p_1$, deduplicated library $\mathcal{S}_t = \{(p_j, h_j, \tau_j, \mathcal{R}_j)\}_{j=1}^K$ (storing up to $6$ fingerprints $\bm{r} \in \mathcal{R}_j \subset \mathbb{R}^{18}$ per skill), active hash $h_{\text{act}}$, probe starts $(\xi_{\text{probe},0}, \xi_{\text{probe},1})$.
\ENSURE Selected program $p^\star$ (if confirmed) or starting draft $p_{\text{init}}$, calibration steps $N_{\text{cal}}$.
\STATE Roll out $p_1$ on $\xi_{\text{probe},0}$ for up to $1{,}000$ ticks ($2.0\,\text{s}$ at $500\,\text{Hz}$, stopping early if a constraint triggers after $d$ ticks); charge $d$ to $N_{\text{cal}}$.
\STATE Compute per-leg joint-speed RMS $r_\ell = \sqrt{\frac{1}{3d}\sum_{k=1}^d \|\dot{\bm{q}}_{\ell,k}\|_2^2}$, relative share $\tilde{r}_\ell = 4 r_\ell / (\sum_{j=1}^4 r_j + 10^{-6})$, support duty $u_\ell = c_\ell / d$, and high-rate sign-flip ratio $\omega_{\text{flip}} = n_{\text{flip}}(|\dot{q}| > 1.5\,\text{rad/s}) / (12 d)$.
\STATE Assemble standardized 18-D response fingerprint $\bm{v} \in \mathbb{R}^{18}$ (\texttt{extract\_2s\_fingerprint}):
  $\bm{v} = \big[2.6\bar{\phi},\; 2.6\bar{\theta},\; 1.6\bar{\psi},\; 1.5 x_d,\; 3.2 y_d,\; 2.0\bar{z},\; 1.5\bar{v}_x,\; 3.2\bar{v}_y,\; 2.4\tilde{r}_{1..4},\; 1.2 u_{1..4},\; 6.0\omega_{\text{flip}},\; 1.5(\mathbb{I}_{\text{stop}} + 1 - d/1000)\big]$.
\STATE Score each distinct entry $j \in \{1,\dots,K\}$ by $d_j = \mathrm{round}_6(\min_{\bm{r} \in \mathcal{R}_j} \|\bm{v} - \bm{r}\|_2)$; sort ascending by $(d_j,\; \mathbb{I}[h_j \neq h_{\text{act}}],\; -\tau_j)$ and retain the \textbf{Top-2} shortlist $\mathcal{C}_2$.
\FOR{each shortlisted skill $(p_j, d_j)$ in $\mathcal{C}_2$}
  \STATE Roll out $p_j$ on $\xi_{\text{probe},0}$ (charge steps to $N_{\text{cal}}$); \textbf{if} failed, record mean score and \textbf{continue} to next candidate.
  \STATE Roll out $p_j$ on $\xi_{\text{probe},1}$ (charge steps to $N_{\text{cal}}$); \textbf{if} passed, append $\bm{v}$ to $\mathcal{R}_j$ if $|\mathcal{R}_j| < 6$ and \textbf{return} confirmed $p^\star = p_j$ ($0$ model calls).
\ENDFOR
\STATE Set $p_{\text{init}} \leftarrow$ candidate in $\mathcal{C}_2$ with higher mean probe score (tie-broken by smaller $d_j$) and enter practice editing (Alg.~\ref{alg:app_full_physci}; if best practice passes $\le 1/3$ after $2$ edits, Round~3 allows a blank-stub fallback, triggered $0/80$ times).
\end{algorithmic}
\end{algorithm}

\subsection{Slot-Isolated Runtime Executor and Restricted-Python AST Verifier}
Alg.\ref{alg:app_slot_runtime} details the runtime execution of \texttt{call\_skill} (Def.\ref{def:slot_call}) and the static Restricted-Python Abstract Syntax Tree (AST) defense-in-depth verifier run prior to every simulation rollout. Table~\ref{tab:app_ast_rules} lists permitted and blocked Python constructs: candidate controllers cannot import external modules, access filesystem or network interfaces, read MuJoCo internals (\texttt{model}, \texttt{data}), or mutate global variables. Every $500\,\text{Hz}$ step call validates output dimensions and finite floats before the simulator clips commands to $[\bm{a}_{\min}, \bm{a}_{\max}]$, with periodic rollout-level CPU budgets ($20\text{--}25\,\text{s}$ depending on benchmark).

\begin{algorithm}[htbp]
\caption{Slot-Isolated Stateful Skill Invocation and AST Sandbox Verifier}
\label{alg:app_slot_runtime}
\small
\begin{algorithmic}[1]
\REQUIRE Candidate source string $s_{\text{code}}$, skill archive $\mathcal{S} = \{(\mathrm{id}_j, p_j, c_j)\}$, observation $o_k$, tick $\Delta t$, memory $m_k$.
\ENSURE Raw finite command vector $\bm{a}_{\text{raw}} \in \mathbb{R}^{n_u}$ (clipped by simulator to $[\bm{a}_{\min}, \bm{a}_{\max}]$), updated memory $m_{k+1}$.
\STATE \textbf{Procedure} \texttt{VerifyAndCompileAST}($s_{\text{code}}$):
\STATE \hspace{1.0em} Parse syntax tree $\mathcal{T} \leftarrow \texttt{ast.parse}(s_{\text{code}})$; require top-level \texttt{def step(obs, dt, memory)}.
\STATE \hspace{1.0em} \textbf{for} every node $\nu \in \texttt{ast.walk}(\mathcal{T})$ \textbf{do}
\STATE \hspace{2.0em} \textbf{if} $\nu \in \{\texttt{Import}, \texttt{ImportFrom}, \texttt{Global}, \texttt{Nonlocal}, \texttt{With}, \texttt{AsyncFunctionDef}, \texttt{Try}\}$ \textbf{or} identifier $(\nu) \in \{\texttt{open}, \texttt{eval}, \texttt{exec}, \texttt{\_\_import\_\_}, \texttt{getattr}, \texttt{setattr}, \texttt{globals}, \texttt{locals}\}$ \textbf{then}
\STATE \hspace{3.0em} \textbf{reject} $s_{\text{code}}$ with \texttt{SandboxSecurityViolation}
\STATE \hspace{2.0em} \textbf{end if}
\STATE \hspace{1.0em} \textbf{end for}
\STATE \hspace{1.0em} Compile $\mathcal{T}$ in restricted scope $\{\texttt{math}, \texttt{min}, \texttt{max}, \texttt{abs}, \texttt{sum}, \texttt{len}, \texttt{range}, \texttt{enumerate}, \texttt{zip}, \texttt{call\_skill}\}$.
\vspace{3pt}
\STATE \textbf{Procedure} \texttt{call\_skill}$(\mathrm{id}_j, o_k, \Delta t, m_k, \sigma, r)$:
\STATE \hspace{1.0em} Access slot table $S$ in copied $m_{k+1}$; \textbf{if} $\sigma \notin S$ \textbf{or} $r = \texttt{True}$ \textbf{then} initialize $(\mathrm{id}_{\text{prev}}, t_{\text{start}}, m_{\text{slot}}) \leftarrow (\mathrm{id}_j, o_k[\texttt{"time\_s"}], \{\})$.
\STATE \hspace{1.0em} \textbf{else if} $\mathrm{id}_{\text{prev}} \neq \mathrm{id}_j$ \textbf{then} \textbf{raise} \texttt{ValueError} (\texttt{skill\_runtime.py}).
\STATE \hspace{1.0em} Copy observation $\tilde{o}_k \leftarrow \texttt{deepcopy}(o_k)$; \textbf{if} $c_j = \texttt{local}$ \textbf{then} $\tilde{o}_k[\texttt{"time\_s"}] \leftarrow o_k[\texttt{"time\_s"}] - t_{\text{start}}$.
\STATE \hspace{1.0em} $(\bm{a}_{\text{raw}}, m'_{\text{slot}}) \leftarrow p_j(\tilde{o}_k, \Delta t, \texttt{deepcopy}(m_{\text{slot}}))$.
\STATE \hspace{1.0em} Validate $\dim(\bm{a}_{\text{raw}}) = n_u$, finite floats, and dict $m'_{\text{slot}}$; store $S[\sigma] \leftarrow (\mathrm{id}_j, t_{\text{start}}, m'_{\text{slot}})$.
\STATE \hspace{1.0em} \textbf{return} $(\bm{a}_{\text{raw}}, m_{k+1})$.
\end{algorithmic}
\end{algorithm}

\begin{table}[htbp]
\centering
\caption{\textbf{Restricted-Python AST sandbox rules enforced across all synthesized control programs.}}
\label{tab:app_ast_rules}
\scriptsize
\setlength{\tabcolsep}{5.0pt}
\begin{tabularx}{\linewidth}{llX}
\toprule
\textbf{Category} & \textbf{Enforcement} & \textbf{Permitted / Blocked Constructs} \\
\midrule
Math \& Control & \textbf{Permitted} & \texttt{math} (\texttt{sin}, \texttt{cos}, \texttt{tan}, \texttt{atan2}, \texttt{acos}, \texttt{asin}, \texttt{sqrt}, \texttt{exp}, \texttt{pi}, \texttt{fabs}), pure arithmetic, list/dict operations, bounded \texttt{for} loops, \texttt{call\_skill}. \\
External Modules \& I/O & \textbf{Blocked (AST)} & \texttt{import}, \texttt{from ... import}, \texttt{open}, \texttt{os}, \texttt{sys}, \texttt{subprocess}, \texttt{socket}, \texttt{pathlib}, \texttt{pickle}, \texttt{json}. \\
Dynamic Introspection & \textbf{Blocked (AST)} & \texttt{eval}, \texttt{exec}, \texttt{compile}, \texttt{\_\_import\_\_}, \texttt{getattr}, \texttt{setattr}, \texttt{delattr}, \texttt{globals}, \texttt{locals}, \texttt{\_\_dict\_\_}, \texttt{global}, \texttt{nonlocal}. \\
Simulator Handles & \textbf{Unreachable} & Controller receives only serialized Python \texttt{dict} $o_k$; \texttt{MjModel}, \texttt{MjData}, \texttt{mj\_setState}, friction arrays, and motor gain matrices are never exposed. \\
Actuator Safety & \textbf{Runtime Guard} & Per-tick NaN/Inf check, dimension check ($\mathbb{R}^{n_u}$), simulator actuator clamp $[\bm{a}_{\min}, \bm{a}_{\max}]$ before \texttt{mj\_step}, and benchmark rollout CPU budgets ($20\text{--}25\,\text{s}$). \\
\bottomrule
\end{tabularx}
\end{table}

\subsection{Matched-Budget Continuous Optimization and One-Shot Parameterized Baselines}
Alg.\ref{alg:app_baselines} summarizes our matched-budget continuous optimization baselines (\textbf{Fixed-Template CEM}, \textbf{Diagonal CMA-ES}, \textbf{Adaptive CPG+Raibert}, and \textbf{Episodic MPPI}) alongside \textbf{One-Shot Parameterized Synthesis + CMA-ES} (\texttt{C2C-Inspired}, adapted from \emph{Code to Control}~\cite{ahmed2026codetocontrol}). Every method starts from the verified $32/32$ healthy parent ($\bm{\theta}_0$), uses the same $4$ development starts $\Xi_{\text{dev}}$ without simulator resets ($N_{\text{snap}}=0$), and stops at the exact episode cap ($B_{\text{ep}} = 24$ episodes $= 72\text{k}$ max steps on Go2; $B_{\text{ep}} = 20$ episodes $= 60\text{k}$ max steps on Hexapod) prior to a single evaluation on the $16$ unseen starts $\Xi_{\text{test}}$.

\begin{algorithm}[htbp]
\caption{Matched-Budget Continuous Optimization and One-Shot Parameterized Synthesis (\texttt{C2C-Inspired})}
\label{alg:app_baselines}
\small
\begin{algorithmic}[1]
\REQUIRE Healthy parent vector $\bm{\theta}_0 \in [\bm{\theta}_{\min}, \bm{\theta}_{\max}] \subset \mathbb{R}^d$, episode cap $B_{\text{ep}}$, dev seeds $\Xi_{\text{dev}}$ ($|\Xi_{\text{dev}}|=4$).
\ENSURE Promoted controller $p_{\bm{\theta}^\star}$, total physics steps $N_{\text{steps}}$ ($N_{\text{snap}}=0$).
\STATE \textbf{Mode A (\texttt{clean\_v1} CEM / Diagonal CMA-ES / MPPI-Inspired Search on Verified Healthy Template):}
\STATE Initialize mean $\bm{\mu} \leftarrow \bm{\theta}_0$, normalized step-size $\bm{\sigma} \leftarrow 0.22(\bm{\theta}_{\max} - \bm{\theta}_{\min})$ ($0.20$ with fitness $\mathrm{PassCount} + 0.5\bar{J}$ in delayed 32-D CMA-ES), best $\bm{\theta}^\star \leftarrow \bm{\theta}_0$; evaluate $\bm{\theta}_0$ on $\Xi_{\text{dev}}$ ($4$ episodes).
\WHILE{episodes consumed $< B_{\text{ep}}$}
  \STATE Sample perturbations clipped to $[\bm{\theta}_{\min}, \bm{\theta}_{\max}]$ within budget $B_{\text{ep}}$; roll out over $\Xi_{\text{dev}}$ and promote $\bm{\theta}^\star$ lexicographically by $(\mathrm{PassCount}, \bar{J})$.
  \STATE Update search distribution sequentially from the top-2 evaluated points (\textbf{CEM}), via exponential weighting $w_i \propto \exp((\text{PassRate}_i + \bar{J}_i)/0.18)$ (\textbf{MPPI-Inspired}), or over the initial perturbation batch within $B_{\text{ep}}$ (\textbf{Diagonal CMA-ES}~\cite{hansen2001cmaes}).
\ENDWHILE
\vspace{3pt}
\STATE \textbf{Mode B (One-Shot Parameterized Synthesis + CMA-ES, Inspired by \emph{Code to Control}~\cite{ahmed2026codetocontrol}):}
\STATE Roll out healthy parent $p_{\text{healthy}}$ on $\Xi_{\text{dev}}$ ($4$ episodes); sanitize telemetry $\tilde{\mathcal{D}}_0 \leftarrow \texttt{WhitelistFilter}(\mathcal{D}_0)$.
\STATE Query frozen LLM \emph{once} ($N_{\text{LLM}} = 1$) to synthesize a parameterized template \texttt{step(obs, dt, memory)} with tokens \texttt{P0..P\{K-1\}}, default vector $\bm{P}_0 \in \mathbb{R}^K$, and bounds $[\bm{P}_{\min}, \bm{P}_{\max}]$.
\STATE Spend all remaining $B_{\text{ep}} - 4$ episodes evaluating $\bm{P}_0$ and Diagonal CMA-ES candidates in $[\bm{P}_{\min}, \bm{P}_{\max}]$; \textbf{return} best promoted controller.
\end{algorithmic}
\end{algorithm}

\section{Experimental Benchmarks, Evaluators, and Parameter Maps}
\label{app:protocols}

\subsection{Morphology Physical Specifications and Evaluator Equations}
Table~\ref{tab:app_morphologies} lists the physical parameters of our three floating-base MuJoCo models, followed by the exact success indicator $\mathbb{I}_{\text{succ}}(\tau)$ and progress score $J(\tau) \in [0,1]$ for each benchmark:

\begin{table}[htbp]
\centering
\caption{\textbf{Physical specifications of the three underactuated floating-base MuJoCo morphologies.}}
\label{tab:app_morphologies}
\scriptsize
\setlength{\tabcolsep}{3.5pt}
\begin{tabularx}{\linewidth}{>{\raggedright\arraybackslash}p{2.20cm}ccc>{\raggedright\arraybackslash}p{2.85cm}>{\raggedright\arraybackslash}X}
\toprule
\textbf{Morphology} & \textbf{Act.} & \textbf{Tot.} & \textbf{Rate $\Delta t$} & \textbf{Torque Bounds} & \textbf{Joint Ordering \& Nominal Geometry} \\
\midrule
Unitree Go2 Quadruped & $12$ & $18$ & $0.002\,\text{s}$ ($500\,\text{Hz}$) & Hip/Thigh: $\pm 23.7\,\text{N}\cdot\text{m}$; Calf: $\pm 45.43\,\text{N}\cdot\text{m}$ & $4$ legs $(\mathrm{FR}, \mathrm{FL}, \mathrm{RR}, \mathrm{RL}) \times (\text{hip}, \text{thigh}, \text{calf})$; whole-robot mass $15.21\,\text{kg}$; standing $z \approx 0.30\,\text{m}$, crouch start $z \approx 0.18\,\text{m}$. \\
3D Floating-Base Biped & $10$ & $16$ & $0.002\,\text{s}$ ($500\,\text{Hz}$) & Per leg: $\pm(50, 35, 75, 90, 55)\,\text{N}\cdot\text{m}$ & Left/Right legs $\times$ (hip roll, hip yaw, hip pitch, knee pitch, ankle pitch); held-out pelvis start $z \in [0.591, 0.618]\,\text{m}$; box-shaped soles. \\
3D Floating-Base Hexapod & $18$ & $24$ & $0.002\,\text{s}$ ($500\,\text{Hz}$) & All $18$ joints: $\pm 28.0\,\text{N}\cdot\text{m}$ & $6$ legs $(\mathrm{FR}, \mathrm{FL}, \mathrm{MR}, \mathrm{ML}, \mathrm{RR}, \mathrm{RL}) \times (\text{coxa yaw}, \text{femur pitch}, \text{tibia pitch})$; nominal standing $z \approx 0.22\,\text{m}$. \\
\bottomrule
\end{tabularx}
\end{table}

\begin{itemize}[leftmargin=1.6em,itemsep=2pt,topsep=2pt]
  \item \textbf{Go2 3-Stage Antagonistic Continual Loop \& 4-Regime Window ($T=9.0\,\text{s}, H=4{,}500, \Delta t=2\,\text{ms}$):} Starting from a perturbed crouch ($\mathcal{S}_0 = \varnothing$), each episode runs sequentially without resets through (i) \textbf{S1 Stand-Up} ($125$ consecutive clean ticks $= 0.25\,\text{s}$ before $x=0.72\,\text{m}$ with $z \ge 0.24\,\text{m}$, $\mathrm{tilt} \le 0.35\,\text{rad}$, zero non-foot contacts), (ii) \textbf{S2 Twin-Pillar Gate} (clearing $x \in [0.72, 0.88]\,\text{m}$ through a $0.57\,\text{m}$ clear gap with $|y| \le 0.24\,\text{m}$, $z \ge 0.20\,\text{m}$, $\mathrm{tilt} \le 0.42\,\text{rad}$, zero pillar or non-foot contacts), and (iii) \textbf{S3 Target-Box Braking Hold} (all final $500$ ticks $= 1.0\,\text{s}$ inside $x \in [1.20, 2.05]\,\text{m}$, $|y| \le 0.32\,\text{m}$, $z \ge 0.22\,\text{m}$, $\mathrm{tilt} \le 0.35\,\text{rad}$, $\|v_{xy}\|_2 \le 0.18\,\text{m/s}$, zero non-foot contacts). Conditions comprise healthy flat (\texttt{A}, $15.21\,\text{kg}$ whole-robot mass), front-right $0\,\text{N}\cdot\text{m}$ active torque adding $1.8\,\text{N}\cdot\text{m}\cdot\text{s/rad}$ passive joint damping ($1.9\,\text{N}\cdot\text{m}\cdot\text{s/rad}$ total, \texttt{R}), front-left $0\,\text{N}\cdot\text{m}$ active torque with added damping (\texttt{L}), partial $28\%$ remaining FR torque (\texttt{B}), and $\mu=0.12$ friction $+ 3.2^\circ$ cross-slope $+ 3.0\,\text{kg}$ rigidly attached offset load (\texttt{C}, $18.21\,\text{kg}$ whole-robot mass).
  \item \textbf{Go2 Unknown-Shift, $10\,\text{ms}$ Delayed Straight-Walk, Feedback Granularity (\texttt{E7}), \& Prior Compatibility (\texttt{E3}) ($T=6.0\,\text{s}, H=3{,}000$):} Define clean forward progression $x_{\text{clean}} = \max\{x_k : \mathrm{tilt}_k \le 0.42\,\text{rad},\; z_k \ge 0.21\,\text{m},\; |y_k| \le 0.35\,\text{m},\; n_{\text{nonfoot},k} = 0\}$. A rollout succeeds ($\mathbb{I}_{\text{succ}} = 1$) iff it finishes all $3{,}000$ ticks without workspace-exit, joint-position (limit $+0.10\,\text{rad}$), or joint-speed ($>35\,\text{rad/s}$) constraint stops and satisfies $x_{\text{clean}} \ge 1.05\,\text{m}$, $|y_H| \le 0.42\,\text{m}$, $z_H \ge 0.21\,\text{m}$, $\mathrm{tilt}_H \le 0.42\,\text{rad}$, and $n_{\text{nonfoot},H} = 0$. In Table~\ref{tab:q3_rebootstrapping}A (\texttt{exp\_f2\_delay\_and\_effort.py}), continuous held-out referee score is $J_{\text{ref}} = 1.0$ if $\mathbb{I}_{\text{succ}} = 1$ and $\min(0.90,\, 0.90 \max(0, x_{\text{clean}} / 1.05))$ otherwise (averaged over all $128$ unseen test trials including failures). Legacy \texttt{clean\_v1} M2 (Table~\ref{tab:q3_rebootstrapping}B) tests $\mu=0.12$ friction $+ 3.2^\circ$ cross-slope at nominal $15.21\,\text{kg}$ whole-robot mass (visual load geometry without added mass). In $10\,\text{ms}$ delayed runs, torques enter a 5-tick first-in-first-out queue (outputting zero during ticks $0\text{--}4$). Under \emph{Est.\ Online Pose} (\texttt{Est./Ext.}), the $500\,\text{Hz}$ controller reads noisy IMU/encoders, stance-foot displacement integration, and simulator-derived contact flags while post-trial summaries and dev ranking use external referee displacement; under \emph{Onboard-Est.\ Feedback \& Selection} (\texttt{Est./Self}), online kinematics use noisy-encoder forward kinematics with yaw drift and estimated contacts, and dev ranking/feedback also use onboard proxy estimates (requiring zero estimated non-foot ticks across all $3{,}000$ steps while simulator constraint stops remain active). In our five-level feedback granularity ablation (\texttt{E7}, $8$ runs $\times \le 6$ rounds under \texttt{Est./Ext.}), all levels branch from the identical Round-0 healthy parent and its four initial failure rollouts: \textbf{L0} samples up to six drafts independently from the Round-0 report; \textbf{L1} exposes binary \texttt{task\_passed} per dev trial (plus compile/regression notices); \textbf{L2} exposes \texttt{task\_passed}, continuous \texttt{score}, \texttt{steps}, \texttt{horizon\_steps}, and termination \texttt{status}; \textbf{L3} (SchemaRUA default) exposes $18$ populated keys from the 19-field whitelist; and \textbf{L4} (Oracle upper bound) supplies an explicit system disclosure of front-right $0\,\text{N}\cdot\text{m}$ motor outage, $+1.8\,\text{N}\cdot\text{m}\cdot\text{s/rad}$ added damping, $10\,\text{ms}$ FIFO delay, and stance-odometry estimation. In \texttt{E3} Part~B, \texttt{Est./Ext.} execution is paired with starting controllers trained under the same \texttt{Est./Ext.} sensor interface (\texttt{Weak FR $28\%$ $+ 10\,\text{ms}$ Est.}, healthy parent, or zero-torque stub).
  \item \textbf{18-DoF Hexapod Locomotion \& Contralateral Motor Zeroing (Exp~10B, $T=6.0\,\text{s}, H=3{,}000$):} Target clean forward distance is $x_{\text{target}} = 1.15\,\text{m}$ in Stage~1 (healthy cold-start) and $x_{\text{target}} = 0.95\,\text{m}$ in Stage~2 ($\mathrm{FR}+\mathrm{ML}=0\,\text{N}\cdot\text{m}$), requiring $3{,}000$-step survival with $\mathrm{tilt}_H \le 0.35\,\text{rad}$, $z_H \ge 0.145\,\text{m}$, $|y_H| \le 0.38\,\text{m}$, and torso-floor contact ticks $\le 15$ counted after the first $150$ ticks.
  \item \textbf{10-DoF 3D Biped Walk \& Upright Stop (Exp~10A, $T=8.0\,\text{s}, H=4{,}000$):} Starting from a perturbed crouch ($z_0 \in [0.591, 0.618]\,\text{m}$, mean $0.607\,\text{m}$, with nominal joint conventions, flat-sole relation, and \texttt{target\_com\_shift\_y\_m = 0.045} disclosed and no explicit gait-strategy hint), the original walk evaluator required $4{,}000$-step survival, $x_{\text{clean}} \ge 0.45\,\text{m}$, $x_H \ge 0.42\,\text{m}$, $z_H \ge 0.62\,\text{m}$, $|y_H| \le 0.30\,\text{m}$, and $\mathrm{tilt}_H \le 0.28\,\text{rad}$; we separately replayed the zero-hint controllers (\texttt{scripts/check\_biped\_stop.py}) to verify two-foot ground contact and $\|v_{xy}\|_2 < 0.18\,\text{m/s}$ throughout the final $0.6\,\text{s}$, and all $46/48$ original passes satisfied this stricter stop check.
  \item \textbf{Barkour-60s \& Shifted-Barkour Course (Exp~01, Exp~09, Exp~13, $T=60.0\,\text{s}$):} Adapting the Google Barkour v0 quadruped model and Z-folded arena~\cite{caluwaerts2023barkour} in MuJoCo with custom five-stage completion criteria ($12$ position-servo target angles commanded at $100\,\text{Hz}$ over $1\,\text{ms}$ physics substeps), the robot traverses five stages in one continuous rollout ($N_{\text{snap}}=0$): \textbf{S1} Start Pad $\to$ \textbf{S2} $5$-Cone Slalom Weave ($6$ sequential scoring gates) $\to$ \textbf{S3} Steep A-Frame Ramp $\to$ \textbf{S4} Broad-Jump Chasm $\to$ \textbf{S5} End-Table Perch Hold. Shifted-layout trials ($90$ in Exp~13 across $6$ shifted layouts $\times 3$ starts; $108$ in Exp~01) perturb cone spacings, lateral offsets, ramp placement, and jump-board position ($0.50\,\text{m}$ board width fixed), supplying updated gate coordinates via \texttt{course\_gates}. Full per-run 36-round histories and frozen controller replays are archived in \texttt{barkour\_36\_rounds/} and \texttt{scripts/replay\_barkour.py}.
\end{itemize}

\subsection{Complete Per-Benchmark Prior Disclosure, Random Seed Isolation, and Parameter Spaces}
Complementing the setup overview in Sec.\ref{sec:exp_setup}, Table~\ref{tab:app_full_priors} discloses the exact initial skill archive, kinematic priors, strategy hints, and online observation channels for every individual benchmark. Table~\ref{tab:app_seeds} documents the exact random seed ranges across all benchmarks. Unseen held-out test sets $\Xi_{\text{test}}$ and healthy validation sets (\texttt{50001..50032}, \texttt{100001..100032}) never overlap adaptation seeds. In Exp~06, our primary archive evaluation (\texttt{audit/exp06\_disjoint\_probe\_sensitivity.json}) uses strictly four-way disjoint calibration probes \texttt{62001..62005} re-selecting deterministically over the archived Phase~1--3 skills, while logged probes (\texttt{61000+p}) shared seed indices with $\Xi_{\text{dev}}$ (\texttt{61001..61004}) on $p \le 4$. Table~\ref{tab:app_go2_params} and Table~\ref{tab:app_hex_params} list every parameter, healthy parent value $\bm{\theta}_0$, and optimization interval for Go2 and Hexapod baselines.

\begin{table}[htbp]
\centering
\caption{\textbf{Complete per-benchmark disclosure of initial skill archives, kinematic priors, strategy hints, and online observation channels.} Every benchmark enforces $N_{\text{snap}} = 0$ (zero mid-episode simulator state resets).}
\label{tab:app_full_priors}
\scriptsize
\setlength{\tabcolsep}{3.4pt}
\begin{tabularx}{\linewidth}{p{2.05cm}p{1.55cm}>{\raggedright\arraybackslash}X>{\raggedright\arraybackslash}Xp{2.65cm}}
\toprule
\textbf{Benchmark} & \textbf{Init.\ Skills} & \textbf{Kinematic Priors} & \textbf{Strategy Hints} & \textbf{Online \texttt{obs} Channels} \\
\midrule
Go2-4Stage (Exp~02) & Zero ($\mathcal{S}_0{=}\varnothing$) & Joint limits, stand ref., PD bounds & Stage gate thresholds & Base pose/vel + 4-stage gates \\
Barkour-60s (Exp~09/13) & Zero ($\mathcal{S}_0{=}\varnothing$) & Barkour v0 IK, link lengths ($100\,\text{Hz}$) & Both staged: gait/waypoints; AutoBridge adds exit poses \& transition advice & Base/foot state + \texttt{course\_gates} \\
Biped-Stand/Walk (05B/10A) & Zero $[0]^{10}$ & 10-DoF order, axes, limits, flat-sole & Early 10A: rock note; \textbf{Final: no gait hint} & Pelvis pose/vel, $\bm{q},\dot{\bm{q}}$, 2 feet \\
Hexapod-Walk (10B-S1) & Zero $[0]^{18}$ & 18-DoF order, signs, limits & Healthy Stage-1 tripod example & Torso pose/vel, $\bm{q},\dot{\bm{q}}$, 6 feet \\
Shifted-Barkour (Exp~01) & Modular ($16/36$ std) & Quadruped limits + gate layout & \textbf{None} ($0/36$ shifted before adapt.) & Base state + shifted \texttt{course\_gates} \\
Archive-Recall / Grid (03/07) & $6$ arch.\ / $8$ skills & Go2 limits ($0$ test LLM calls) & \textbf{None} at test time & Precondition + 1 probe rollout \\
Go2-Damage / Stream (05/06) & $32/32$ Go2 & Nominal Go2 order, signs, limits & \textbf{None} (identical prompt) & $\bm{q},\dot{\bm{q}}$, IMU, base pose/vel, 4 feet \\
Hexapod Dual-Loss (10B-S2) & $32/32$ Hex. & Nominal 18-DoF order, signs, limits & \textbf{None} ($0$ fault/gait hints) & $\bm{q},\dot{\bm{q}}$, torso pose/vel, 6 feet \\
Go2 5-Ph.\ Loop (\texttt{A,R,L}) & Zero ($\mathcal{S}_0{=}\varnothing$) & Nominal Go2 limits, 3-stage gate bounds & \textbf{None} ($0$ fault hints) & $\bm{q},\dot{\bm{q}}$, IMU, base pose/vel, 4 feet \\
Go2 20-Ph.\ Lifelong ($8$ Reg.) & Zero ($\mathcal{S}_0{=}\varnothing$) & Nominal Go2 limits, 3-stage gate bounds & \textbf{None} ($0$ fault hints) & $\bm{q},\dot{\bm{q}}$, IMU, base pose/vel, 4 feet \\
Go2 $+10\,\text{ms}$ Outages & $32/32$ Go2 & Nominal Go2 limits ($10\,\text{ms}$ torque delay) & \textbf{None} ($0$ fault hints) & Exact pose, Est.\ pose, or Onboard-Est. \\
De-Priv.\ \& Push (04/08) & Stub / trot & Limits + $16\,\text{ms}$ delay / noise spec & \textbf{None} in 8A; goal spec in 4B/8B & Noisy IMU+$\bm{q},\dot{\bm{q}}$; \textbf{sim.\ noisy detector} \\
\bottomrule
\end{tabularx}
\end{table}

\begin{table}[htbp]
\centering
\caption{\textbf{Random seed ranges across adaptation and continual benchmarks.} Unseen held-out sets $\Xi_{\text{test}}$ never overlap any validation, development, or probe seed.}
\label{tab:app_seeds}
\scriptsize
\setlength{\tabcolsep}{2.2pt}
\begin{tabularx}{\linewidth}{>{\raggedright\arraybackslash}Xlcccc}
\toprule
\textbf{Benchmark} & \textbf{Body} & \textbf{Healthy Val.\ ($32$)} & \textbf{Dev Set $\Xi_{\text{dev}}$} & \textbf{Probe Seed $\xi_{\text{cal}}$} & \textbf{Unseen Held-Out $\Xi_{\text{test}}$} \\
\midrule
Exp~05 (Go2 M1/M2/M3) & Go2 & \texttt{50001..50032} & \texttt{51001..51004} ($4$) & N/A & \texttt{51101..51116} ($16$) \\
Exp~06 (Primary Disjoint) & Go2 & \texttt{50001..50032} & \texttt{61001..61004} ($4$/ph.) & \texttt{62001..62005} ($1$/ph.) & \texttt{61101..61116} ($16$/ph.) \\
Exp~06 (Logged Audit) & Go2 & \texttt{50001..50032} & \texttt{61001..61004} ($4$/ph.) & \texttt{61001..61005}$^\ast$ & \texttt{61101..61116} ($16$/ph.) \\
Exp~10B (Dual-Leg Loss) & Hexapod & \texttt{100001..100032} & \texttt{102001..102004} ($4$) & N/A & \texttt{102101..102116} ($16$) \\
Exp~10A (0-Hint Walk) & Biped & N/A ($\mathcal{S}_0{=}\varnothing$) & \texttt{101001..101004} ($4$) & N/A & \texttt{101101..101116} ($16$) \\
Exp~03 (Archive-Recall) & Go2 & N/A & Archive & \texttt{2026112799} ($1$) & $6$ unseen/query \\
Exp~13 (36R Barkour) & Barkour v0 & N/A ($\mathcal{S}_0{=}\varnothing$) & $3$ dev ($2$ std+$1$ shf) & N/A & $32$ std + $18$ shift \\
5-Ph.\ Loop \& 4-Cond.\ Scope & Go2 & N/A ($\mathcal{S}_0{=}\varnothing$) & $3$ dev/ph. & $1\text{--}2$ cal/ph. & $16$ unseen/ph.\ (disjoint) \\
20-Ph.\ Lifelong ($4$ Streams) & Go2 & N/A ($\mathcal{S}_0{=}\varnothing$) & \texttt{..000..002} ($3$) & \texttt{..010..012} ($2\text{--}3$) & \texttt{..060..075} ($16$/ph.) \\
$+10\,\text{ms}$ Delay / E7 / E3 & Go2 & $32/32$ parent & $4$ dev/run & N/A & $16$ unseen/run (disjoint) \\
\bottomrule
\multicolumn{6}{p{0.97\linewidth}}{\scriptsize $^\ast$In logged Exp~06 runs, $\xi_{\text{cal}} = 61000+p$ shared indices with $\Xi_{\text{dev}}$ on $p\le 4$; primary \texttt{62001..62005} probes enforce strict four-way disjointness.}
\end{tabularx}
\end{table}

\begin{table}[htbp]
\centering
\caption{\textbf{Complete 20-D Go2 parameter space.} Indices $0\text{--}15$ define the 16-D CEM, Diagonal CMA-ES, and MPPI space; indices $16\text{--}19$ extend this to the 20-D Adaptive CPG + Raibert + Trim baseline. At $\bm{\theta}_0$, $\max_t \|\bm{\tau}_{\text{standalone}} - \bm{\tau}_{\text{template}}(\bm{\theta}_0)\|_\infty = 0.0$ ($32/32$ healthy pass, mean clean $x = 1.551\,\text{m}$).}
\label{tab:app_go2_params}
\scriptsize
\setlength{\tabcolsep}{4.8pt}
\begin{tabularx}{\linewidth}{clccX}
\toprule
\textbf{Idx} & \textbf{Parameter Name} & \textbf{Healthy $\theta_{0,i}$} & \textbf{Search Bounds} & \textbf{Physical Role in $500\,\text{Hz}$ Control Law} \\
\midrule
0 & \texttt{kp\_hip} & $65.0$ & $[30.0,\, 110.0]$ & Hip abduction PD proportional stiffness ($\text{N}\cdot\text{m/rad}$) \\
1 & \texttt{kp\_thigh} & $74.0$ & $[35.0,\, 115.0]$ & Thigh flexion PD proportional stiffness ($\text{N}\cdot\text{m/rad}$) \\
2 & \texttt{kp\_calf} & $82.0$ & $[40.0,\, 125.0]$ & Calf knee flexion PD proportional stiffness ($\text{N}\cdot\text{m/rad}$) \\
3 & \texttt{kd\_joint} & $2.80$ & $[1.00,\, 6.00]$ & Uniform joint velocity derivative damping ($\text{N}\cdot\text{m}\cdot\text{s/rad}$) \\
4 & \texttt{stand\_thigh} & $0.78$ & $[0.55,\, 1.05]$ & Nominal standing thigh pitch reference angle ($\text{rad}$) \\
5 & \texttt{stand\_calf} & $-1.56$ & $[-1.95,\, -1.20]$ & Nominal standing calf knee reference angle ($\text{rad}$) \\
6 & \texttt{hip\_splay} & $0.05$ & $[-0.08,\, 0.22]$ & Outward lateral stance hip abduction splay ($\text{rad}$) \\
7 & \texttt{freq\_hz} & $3.00$ & $[1.60,\, 4.50]$ & Diagonal trot oscillator frequency ($\text{Hz}$) \\
8 & \texttt{duty\_factor} & $0.56$ & $[0.40,\, 0.78]$ & Fraction of gait cycle spent in ground stance \\
9 & \texttt{swing\_calf\_lift} & $0.38$ & $[0.12,\, 0.65]$ & Swing-phase knee clearance flexion amplitude ($\text{rad}$) \\
10 & \texttt{stride\_thigh\_amp} & $0.24$ & $[0.06,\, 0.45]$ & Fore-aft stance/swing thigh sweep amplitude ($\text{rad}$) \\
11 & \texttt{pitch\_comp} & $0.30$ & $[-0.20,\, 0.90]$ & IMU body-pitch stabilizing feedback gain onto fore/hind thighs \\
12 & \texttt{roll\_comp} & $0.35$ & $[-0.20,\, 0.95]$ & IMU body-roll stabilizing feedback gain onto left/right hips \\
13 & \texttt{yaw\_steer\_kp} & $0.55$ & $[-0.50,\, 1.50]$ & Heading yaw error differential stride steering gain \\
14 & \texttt{y\_corridor\_kp} & $0.35$ & $[-0.50,\, 1.40]$ & Lateral corridor drift $y$ feedback gain \\
15 & \texttt{fr\_leg\_scale} & $1.00$ & $[0.00,\, 2.50]$ & Asymmetric front-right limb torque multiplier $\gamma_{\mathrm{FR}}$ \\
\midrule
16 & \texttt{crab\_hip\_bias} (CPG-20) & $0.00$ & $[-0.22,\, 0.22]$ & Asymmetric lateral crab-walk hip abduction offset ($\text{rad}$) \\
17 & \texttt{pitch\_trim} (CPG-20) & $0.00$ & $[-0.25,\, 0.25]$ & Fore-aft CoM weight-shift pitch bias ($\text{rad}$) \\
18 & \texttt{roll\_trim} (CPG-20) & $0.00$ & $[-0.25,\, 0.25]$ & Left-right CoM weight-shift roll bias ($\text{rad}$) \\
19 & \texttt{fl\_support\_scale} (CPG-20) & $1.00$ & $[0.40,\, 1.80]$ & Contralateral front-left limb support stiffness multiplier \\
\bottomrule
\end{tabularx}
\end{table}

\begin{table}[htbp]
\centering
\caption{\textbf{Complete 16-D Hexapod parameter space.} Indices $0\text{--}11$ define the 12-D Fixed $3{+}3$ Tripod CEM and Diagonal CMA-ES space; indices $12\text{--}15$ extend this to the 16-D Adaptive CPG + Attitude/Side Trim baseline. At $\bm{\theta}_0$, $\max_t \|\bm{\tau}_{\text{standalone}} - \bm{\tau}_{\text{template}}(\bm{\theta}_0)\|_\infty = 0.0$ ($32/32$ healthy pass, mean clean $x = 1.862\,\text{m}$).}
\label{tab:app_hex_params}
\scriptsize
\setlength{\tabcolsep}{4.2pt}
\begin{tabularx}{\linewidth}{clccX}
\toprule
\textbf{Idx} & \textbf{Parameter Name} & \textbf{Healthy $\theta_{0,i}$} & \textbf{Search Bounds} & \textbf{Physical Role in $500\,\text{Hz}$ Hexapod Control Law} \\
\midrule
0 & \texttt{freq\_hz} & $2.80$ & $[1.40,\, 4.60]$ & Alternating tripod oscillator frequency ($\text{Hz}$) \\
1 & \texttt{duty\_factor} & $0.55$ & $[0.38,\, 0.74]$ & Tripod ground-stance duty fraction \\
2 & \texttt{stand\_femur} & $0.44$ & $[0.20,\, 0.75]$ & Downward stance femur pitch angle magnitude ($\text{rad}$) \\
3 & \texttt{stand\_tibia} & $-0.18$ & $[-0.60,\, 0.35]$ & Stance tibia knee pitch offset ($\text{rad}$) \\
4 & \texttt{coxa\_sweep\_amp} & $0.25$ & $[0.06,\, 0.46]$ & Fore-aft coxa yaw stride sweep amplitude ($\text{rad}$) \\
5 & \texttt{swing\_femur\_lift} & $0.38$ & $[0.12,\, 0.68]$ & Swing-phase upward femur clearance lift ($\text{rad}$) \\
6 & \texttt{kp\_joint} & $52.0$ & $[22.0,\, 78.0]$ & Uniform 18-DoF joint PD proportional stiffness ($\text{N}\cdot\text{m/rad}$) \\
7 & \texttt{kd\_joint} & $1.80$ & $[0.60,\, 3.80]$ & Uniform 18-DoF joint velocity damping ($\text{N}\cdot\text{m}\cdot\text{s/rad}$) \\
8 & \texttt{roll\_comp} & $0.32$ & $[-0.60,\, 0.85]$ & Torso roll stabilizing feedback gain onto left/right femurs \\
9 & \texttt{pitch\_comp} & $0.22$ & $[-0.60,\, 0.85]$ & Torso pitch stabilizing feedback gain onto fore/hind femurs \\
10 & \texttt{yaw\_steer\_kp} & $0.55$ & $[-0.60,\, 1.40]$ & Heading yaw differential coxa sweep steering gain \\
11 & \texttt{y\_corridor\_kp} & $0.35$ & $[-0.60,\, 1.20]$ & Lateral drift $y$ corrective steering gain \\
\midrule
12 & \texttt{roll\_trim} (CPG-16) & $0.00$ & $[-0.30,\, 0.30]$ & Static left-right torso roll posture bias ($\text{rad}$) \\
13 & \texttt{pitch\_trim} (CPG-16) & $0.00$ & $[-0.30,\, 0.30]$ & Static fore-aft torso pitch posture bias ($\text{rad}$) \\
14 & \texttt{right\_side\_gain\_scale} (CPG-16) & $1.00$ & $[0.30,\, 1.80]$ & Right-side limbs $(\mathrm{FR},\mathrm{MR},\mathrm{RR})$ torque scale \\
15 & \texttt{left\_side\_gain\_scale} (CPG-16) & $1.00$ & $[0.30,\, 1.80]$ & Left-side limbs $(\mathrm{FL},\mathrm{ML},\mathrm{RL})$ torque scale \\
\bottomrule
\end{tabularx}
\end{table}

\section{Input Sanitization and Representative System Prompt Excerpts}
\label{app:sanitization}

To prevent prompt or telemetry leakage in unknown-shift and continual runs, our input filter and auditor enforce a two-layer barrier (Table~\ref{tab:app_whitelist}):
\begin{enumerate}[leftmargin=1.6em,itemsep=1.5pt]
  \item \textbf{19-Key Rollout Whitelist:} Before any episode dictionary enters a prompt, the sanitizer strips world metadata and restricts reports to $19$ allowed episode-level keys (including $8$ per-tick trajectory channels inside \texttt{samples\_05s}). Full-report requests in \texttt{E7} and the 20-phase streams populated $18$ of the $19$ permitted fields (omitting \texttt{torso\_contact\_steps} while retaining \texttt{error}), with trajectory samples spaced $0.5\,\text{s}$ apart in \texttt{E7} and $0.75\,\text{s}$ apart in the gate-course streams.
  \item \textbf{44 Blocked Regex Patterns and Prompt-Filter Substring Audit:} Every outgoing \texttt{system}, \texttt{user}, and \texttt{tool} message is checked against $44$ case-insensitive regex patterns covering fault labels, limb damage terms, friction/ice/slope/payload values, regime tags, and repair hints. A synthetic canary test verifies positive detection prior to scanning all $42$ \texttt{clean\_v1} transcripts ($0$ forbidden hits across all $42$ sessions) and all $968$ follow-up requests ($811$ locomotion $+$ $157$ visual). Independent inspection of those $968$ requests found $14$ containing \texttt{cond\_token} due to the unanchored \texttt{2+2} substring rule: $11$ altered echoed floating-point arithmetic expressions ($3$ in continual/delayed adaptation plus $8$ first-round requests across the four effort settings on two parent controllers in \texttt{f2b\_effort\_scaling}) and $3$ altered comments. Saved executable programs in \texttt{program.json}/\texttt{code.json} were unchanged, although altered prompt text may have influenced subsequent proposals in those calls; $0$ of the $231$ \texttt{p0\_p1\_p2\_live} requests contain \texttt{cond\_token}, and our \texttt{followup\_20261220} (\texttt{E3}/\texttt{E7}) harness spaces non-comment \texttt{2+2} arithmetic to \texttt{2 + 2} prior to echoing (only the explicit \texttt{L4} Oracle upper-bound arm intentionally discloses hardware fault parameters).
\end{enumerate}

\begin{table}[htbp]
\centering
\caption{\textbf{The 19 whitelisted rollout telemetry keys and exact 44 \texttt{FORBIDDEN\_INPUT\_PATTERNS} regexes in \texttt{scripts/clean\_feedback\_filter.py}.}}
\label{tab:app_whitelist}
\scriptsize
\setlength{\tabcolsep}{4.8pt}
\begin{tabularx}{\linewidth}{lX}
\toprule
\textbf{Audit Layer} & \textbf{Exact Code Specification} \\
\midrule
19 Whitelisted Rollout Keys & \texttt{episode\_idx}, \texttt{status}, \texttt{error}, \texttt{steps}, \texttt{horizon\_steps}, \texttt{task\_passed}, \texttt{score}, \texttt{max\_clean\_x\_m}, \texttt{final\_xyz}, \texttt{final\_v\_xyz}, \texttt{final\_rpy\_rad}, \texttt{final\_tilt\_rad}, \texttt{mean\_vx\_m\_s}, \texttt{mean\_vy\_m\_s}, \texttt{nonfoot\_contact\_steps}, \texttt{torso\_contact\_steps}, \texttt{per\_leg\_contact\_duty}, \texttt{per\_leg\_rms\_dq}, and $0.5\,\text{s}$ downsampled \texttt{samples\_05s} ($8$ tick keys: \texttt{t, xyz, v\_xyz, rpy, q, dq, feet, nonfoot}). \\
\midrule
Exact 44 Regex Strings (\texttt{clean\_feedback\_filter.py}) & \texttt{\textbackslash bM1\_fr}, \texttt{\textbackslash bM2\_ice}, \texttt{\textbackslash bM3\_fr}, \texttt{complete\_loss}, \texttt{100pct}, \texttt{100\%}, \texttt{torque\_loss}, \texttt{72pct}, \texttt{72\%}, \texttt{gain\textbackslash s*[:=]\textbackslash s*0\textbackslash .28}, \texttt{1\textbackslash .8\textbackslash s*Nms}, \texttt{joint\textbackslash s+drag}, \texttt{wet\textbackslash s+ice}, \texttt{black\textbackslash s+ice}, \texttt{\textbackslash bice\textbackslash b}, \texttt{(?:mu|friction)\textbackslash s*[:=]?\textbackslash s*0\textbackslash .1[24]}, \texttt{cross[-\_\textbackslash s]?slope}, \texttt{3\textbackslash .2\textbackslash s*deg}, \texttt{gy\textbackslash s*[:=]?\textbackslash s*-0\textbackslash .55}, \texttt{payload}, \texttt{3\textbackslash .0\textbackslash s*kg}, \texttt{3kg}, \texttt{hidden\_payload}, \texttt{Regime\_A}, \texttt{Regime\_B}, \texttt{Regime\_C}, \texttt{FR\_Crippled}, \texttt{sever\_fr\_and\_ml}, \texttt{severed}, \texttt{amputat}, \texttt{crippled}, \texttt{dead\textbackslash s+leg}, \texttt{two\textbackslash s+legs\textbackslash s+have}, \texttt{dual[-\_\textbackslash s]?leg}, \texttt{0\%\textbackslash s*torque}, \texttt{limp\textbackslash s+leg}, \texttt{2\textbackslash +2}, \texttt{diagonal\textbackslash s+pairs}, \texttt{anti[-\_\textbackslash s]?slip}, \texttt{crab[-\_\textbackslash s]?angle}, \texttt{crab[-\_\textbackslash s]?walk}, \texttt{limping\textbackslash s+gait}, \texttt{\_secret\_}, \texttt{\_canary\_}. \\
\bottomrule
\end{tabularx}
\end{table}

Below are representative excerpts of the neutral system prompts supplied to the frozen model (shared across the Go2 structural-rewriting synthesis runs in M1, M2, M3, and Exp~06, while parameterized and stateless arms add format-specific instructions; zero-gait-hint on 18-DoF Hexapod Exp~10B and 10-DoF 3D Biped Exp~10A). The harness signaled the start of each phase; inside the verbatim prompt text below, ``unannounced'' means only that the model was not told which physical property had changed. Complete unabridged prompts appear in \texttt{evidence/.../messages\_0.json}:

\begin{lstlisting}[style=physcicode]
# Representative Neutral System Prompt Excerpt (Go2 Exp 05 M1/M2/M3 & Exp 06 Phases 1-5;
# full prompt in messages_0.json also lists joint sign conventions + 5-item AST sandbox rules):
You are synthesizing a closed-loop 500 Hz (dt = 0.002s) raw joint-torque controller
`def step(obs, dt, memory):` for a 12-DoF quadruped robot (Unitree Go2) after an
unannounced change in the robot or environment.
ROBOT SPECIFICATION (Nominal Healthy URDF):
- 12 torque actuators in order [FR_hip, FR_thigh, FR_calf, FL_hip, FL_thigh, FL_calf,
  RR_hip, RR_thigh, RR_calf, RL_hip, RL_thigh, RL_calf].
- Torque limits: hip/thigh [-23.7, 23.7] Nm, calf [-45.43, 45.43] Nm.
- Nominal standing angles: [0.0, 0.78, -1.56] * 4 (z ~ 0.30 m); crouch start: z ~ 0.18 m.
- Available obs keys: obs['time_s'], obs['q'] (12), obs['dq'] (12), obs['imu_gyro'] (3),
  obs['imu_acc'] (3), obs['body'] (position, height_m, linear_velocity_world,
  angular_velocity_body, roll_rad, pitch_rad, yaw_rad, tilt_rad, supporting_feet,
  nonfoot_ground_contacts), obs['feet'].
TASK OBJECTIVE (horizon = 6.0s = 3,000 steps, zero mid-episode snapshots):
- Stand up from the perturbed crouch and locomote forward along +x to achieve
  max_clean_x_m >= 1.05 while keeping |position[1]| <= 0.35 along path (<= 0.42 at t=6.0s),
  height_m >= 0.21, tilt_rad <= 0.42, and nonfoot_ground_contacts == 0.
- Inspect the observed joint angles q, joint velocities dq, body pose/velocities, and
  per-leg contact duties in the rollout telemetry to diagnose what changed physically,
  and adapt the controller accordingly.
\end{lstlisting}

\begin{lstlisting}[style=physcicode]
# Representative Neutral System Prompt Excerpt (18-DoF Hexapod Unknown Shift Exp 10B;
# full prompt in messages_0.json also lists nominal link geometry + 5-item AST sandbox rules):
You are synthesizing a closed-loop 500 Hz (dt = 0.002s) raw joint-torque controller
`def step(obs, dt, memory):` for an 18-DoF 6-legged robot after an unannounced physical change.
NOMINAL ROBOT SPECIFICATION:
- 6 legs in order: 0:FR [0..2], 1:FL [3..5], 2:MR [6..8], 3:ML [9..11], 4:RR [12..14], 5:RL [15..17].
- Each leg has 3 joints: [coxa_yaw, femur_pitch, tibia_pitch], torque limits [-28.0, 28.0] Nm.
- Sign convention: right legs (0:FR, 2:MR, 4:RR) press foot DOWN when femur_pitch > 0;
  left legs (1:FL, 3:ML, 5:RL) press foot DOWN when femur_pitch < 0.
TASK OBJECTIVE (horizon = 6.0s = 3,000 steps, zero mid-episode snapshots):
- Achieve clean forward distance >= 0.95 m along +x with final |y| <= 0.38 m, z >= 0.145 m,
  tilt_rad <= 0.35, and torso_contact_steps <= 15.
- Diagnose what changed from the observed joint/body/contact telemetry and adapt `step(obs, dt, memory)`.
\end{lstlisting}

\section{Additional Experimental Results and Per-Run Breakdowns}
\label{app:more_results}

Appendix~\ref{app:more_results} reports full stage-by-stage obstacle progression, per-phase continual cost trajectories, individual per-run outcomes across all skill formation (bootstrapping), coordination (linking), assimilation (recall), and accommodation (re-bootstrapping) benchmarks, and reconciliation with early exploratory runs.

\subsection{Granular Audits of the Unified Continual Loop, Delayed Outages, Effort Tiers, and Boundaries}

\begin{figure}[htbp]
\centering
\includegraphics[width=0.95\linewidth]{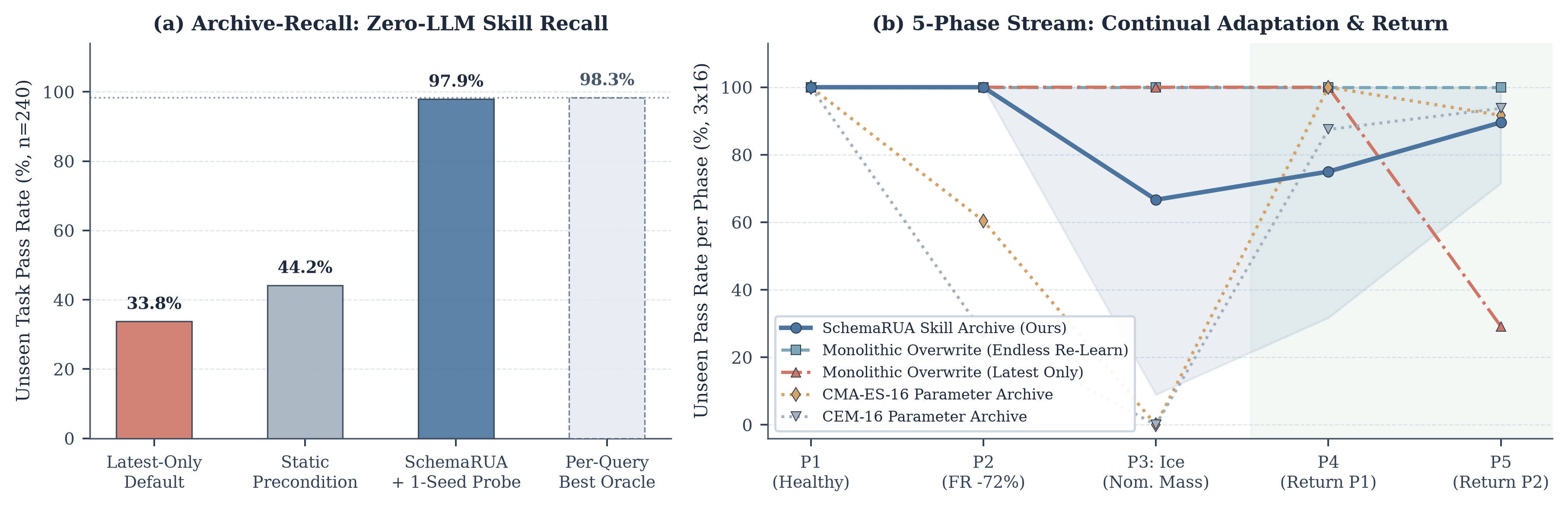}
\caption{\textbf{Multi-task \texttt{Archive-Recall} and single-stage 5-phase continual stream.} \textbf{(a)} Across $40$ queries $\times 6$ unseen starts $= 240$ trials over $6$ multi-stage Go2 archives, static preconditions plus one probe reach $97.9\%$ ($235/240$) vs.\ $33.8\%$ latest-only ($0$ LLM calls). \textbf{(b)} On the single-stage 5-phase stream from a healthy parent, SchemaRUA recalls $43/48$ ($89.6\%$) on returning fault Phase~5 vs.\ $14/48$ ($29.2\%$) for latest-only.}
\label{fig:app_q2_retention}
\end{figure}

\begin{figure}[htbp]
\centering
\includegraphics[width=0.98\linewidth]{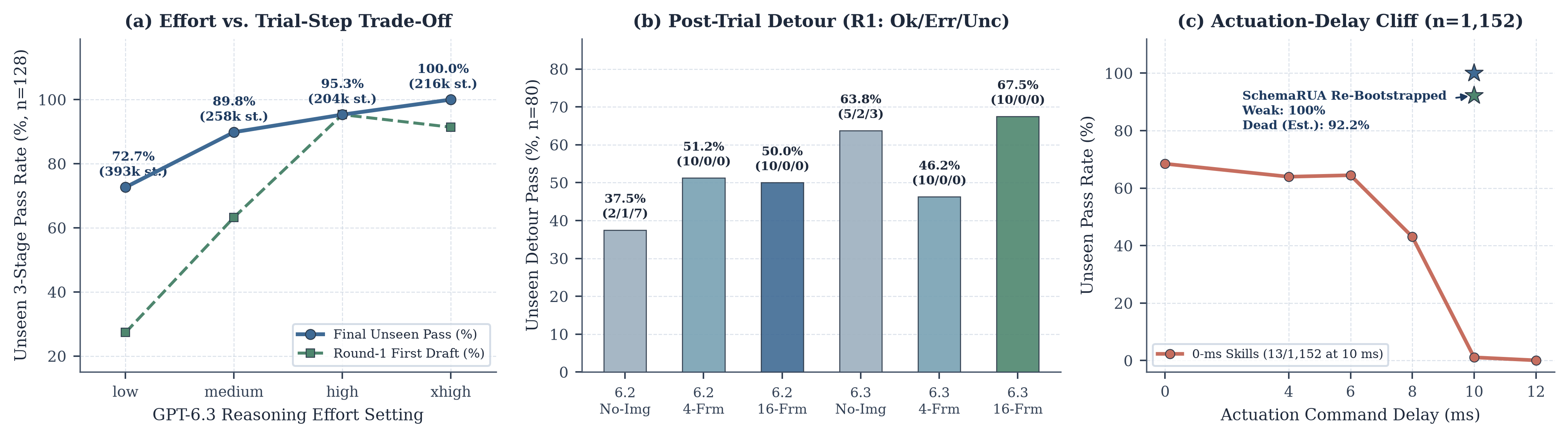}
\caption{\textbf{Reasoning-effort trade-off, exploratory post-trial visual detour, and actuation-delay sensitivity.} \textbf{(a)} \texttt{GPT-6.3} effort setting vs.\ unseen 3-stage dead-limb pass rate and development steps ($n=128$/tier). \textbf{(b)} Exploratory blind-wall detour pass rates ($n=80$/bar) annotated with Round-1 open-side diagnosis (\texttt{Correct/Wrong/Uncertain}). \textbf{(c)} Actuation-delay cliff of zero-delay skills ($789 \to 13 / 1{,}152$ at $10\,\text{ms}$) and delay-aware re-bootstrapping recovery.}
\label{fig:app_effort_visual}
\end{figure}

\begin{figure}[htbp]
\centering
\includegraphics[width=0.95\linewidth]{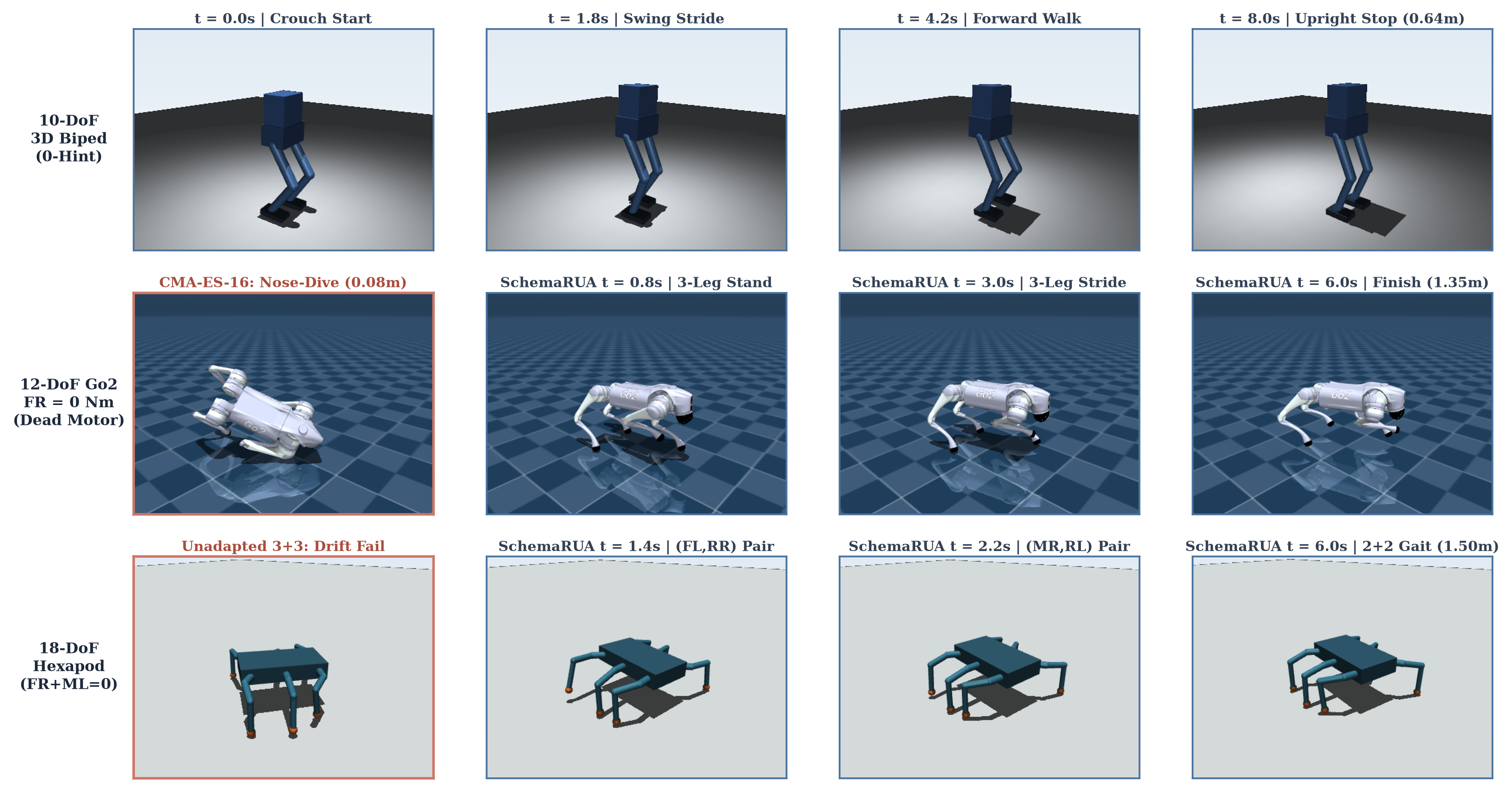}
\caption{\textbf{Rendered MuJoCo rollout keyframes from held-out evaluations ($N_{\text{snap}}=0$).} \textbf{Top:} Zero-hint 10-DoF 3D biped standing, striding, and stopping upright at $x_{\text{clean}}=0.64\,\text{m}$. \textbf{Middle:} Under Go2 Dead Motor ($0\,\text{N}\cdot\text{m}$), 16-D CMA-ES nose-dives at $0.08\,\text{m}$, while SchemaRUA re-bootstraps 3-leg support to reach $1.35\,\text{m}$. \textbf{Bottom:} Under Hexapod Dual-Dead ($\text{FR}+\text{ML}=0\,\text{N}\cdot\text{m}$), SchemaRUA re-bootstraps a $2{+}2$ gait reaching $1.50\,\text{m}$.}
\label{fig:app_mujoco_keyframes}
\end{figure}

Complementing Sec.\ref{sec:exp_fullloop} and Sec.\ref{sec:exp_q3} in the main text, Tables~\ref{tab:app_contact_impulse}--\ref{tab:app_boundaries_and_offline} and Figs.\ref{fig:app_q2_retention}--\ref{fig:app_mujoco_keyframes} document five granular analyses:

\begin{enumerate}[leftmargin=1.6em,itemsep=1.5pt]
  \item \textbf{Collision Geometry, Faulty-Foot Impulse, and $0.4\,\text{s}$ Non-Foot Contact Audit (Table~\ref{tab:app_contact_impulse}):} Unitree Go2's MuJoCo model contains $19$ active non-foot collision geoms (\texttt{contype=1, conaffinity=1}: $3$ torso geoms and $4$ hip/thigh/calf geoms per limb) alongside its $4$ spherical foot geoms, and peak active motor torque on dead limbs is $0.000\,\text{N}\cdot\text{m}$ across all rollouts. On the 3-stage twin-pillar course, stand-up completion is judge-verified ($125$ clean standing ticks); $381/384$ (\texttt{GPT-6.3} Slot-Chained) and $377/384$ (Single-File) initial dead-limb trials pass with zero non-foot contacts after stand-up. Among the $381$ passing Slot-Chained trials, $302/381$ ($79.3\%$) keep dead-foot contact duty below $1\%$, $21/381$ ($5.5\%$) record strictly zero supporting-contact steps across the entire episode, mean dead-foot contact duty is $0.75\%$, and the dead foot contributes $0.10\%$ of total four-foot vertical normal support impulse ($0.11\%$ on Single-File; denominator sums the four feet's normal impulses). On $6\,\text{s}$ straight walking, where no standalone stand-up judge exists, requiring trials to \emph{both} pass the primary task and record zero non-foot contacts after skipping the first $200$ steps ($0.4\,\text{s}$) reveals a symmetric pose-dependent contrast between iterative and independent drafts under \texttt{GPT-6.3}: under estimated online pose (\texttt{Est./Ext.}), iterative drafts lead on both primary passes ($118$ vs.\ $82/128$) and clean $>0.4\,\text{s}$ walks ($104/128 = 81.2\%$ vs.\ $79/128 = 61.7\%$; $68$ vs.\ $74/128$ across all $3{,}000$ ticks), whereas under exact simulator pose (\texttt{Ex./Ext.}), independent drafts walk more cleanly ($122/128 = 95.3\%$ vs.\ $88/128 = 68.8\%$ after $0.4\,\text{s}$, and $67$ vs.\ $48/128$ across all $3{,}000$ ticks). By contrast, tuning the 16-parameter fixed trot template drops from $30/128$ primary passes (\texttt{GPT-6.3}, $13/128$ on \texttt{GPT-6.2}) to $0/128$ ($0.0\%$) passing cleanly after $0.4\,\text{s}$ on both models (median non-foot contact duration $1.284\,\text{s} = 642$ steps among its $30$ \texttt{GPT-6.3} passes; among its $98$ failed trials, $50$ hit joint-speed constraint stops and $48$ completed $3{,}000$ ticks without passing, with $11$ of those $48$ reaching final $x \ge 1.05\,\text{m}$ [$14$ across all $98$], $8$ reaching clean $x \ge 1.05\,\text{m}$ [$10$ across all $98$], and $17$ failed trials recording zero non-foot contacts). In zero-delay \texttt{GPT-6.2} 8-run paired straight-walk controls ($5$ candidates/run), iterative rewriting passes $123/128$ vs.\ $76/128$ independent ($+36.7\,\text{pp}$, $[+16.4, +60.2]$, $6\text{-}0\text{-}2$) and $121/128$ numeric tuning ($71/128$ vs.\ $8/128$ passing with zero non-foot contacts over all $3{,}000$ steps). Aggregate \texttt{nonfoot\_ground\_contacts} counts do not isolate which specific link or joint carried load.
  \item \textbf{\texttt{No-History Overwrite} Prefix Construction, Mild-Shift Ceiling, and 5-Regime Offline Archive Reordering (Table~\ref{tab:app_boundaries_and_offline}A):} In Table~\ref{tab:fullloop_main}A, \texttt{No-History Overwrite} shares Phases~1--2 with the archive run, forces Phase~3 to initialize from Version~2 (reusing the $24/48$ runs across all four arms whose Phase~3 already initialized from Version~2 and re-running the $24/48$ runs that had fallen back to Version~1), and deploys Version~3 without archive recall on Phases~4--5. Under mild partial loss ($28\%$ remaining FR torque \texttt{B} and $18.21\,\text{kg}$ whole-robot ice-slope-load \texttt{C}), a single conservative gait synthesized by Phase~3 already passes $378/384$ (\texttt{GPT-6.2} Slots) and $376/384$ (\texttt{GPT-6.3} Slots) on returns without switching versions ($925/960$ and $934/960$ full loop; on Single-File, latest-only reaches $911/960$ and $943/960$, and archive recall lifts them to $943/960$ and $959/960$ by recovering $+32$ and $+16$ trials on \texttt{A$\to$C$\to$B$\to$A$\to$C}). Combining frozen programs from mild \texttt{\{A, B, C\}} and conflicting \texttt{\{A, R, L\}} runs yields $48$ composite 5-skill archives for an \emph{offline archive-reordering analysis} across all $4! = 24$ arrival orders ($2{,}700$ unique simulations including $300$ probes and $480$ unique test conditions per arm rescored across $24$ orders $= 11{,}520$ scored entries, not $11{,}520$ independent tests; Window-4 matches Full-5), raising return pass rates from $73.7\%$ (Window-2) to $97.8\%$ (Full-5) on \texttt{GPT-6.3} Slots ($+24.2\,\text{pp}$, $12\text{-}0\text{-}0$).
  \item \textbf{Multi-Task \texttt{Archive-Recall}, Two-Seed Probe Confirmation, and Single-Stage 5-Phase Stream (Fig.\ref{fig:app_q2_retention}, Table~\ref{tab:app_exp06_phases}):} Across $40$ queries $\times 6$ unseen starts $= 240$ trials over $6$ multi-stage Go2 archives, static preconditions plus one calibration probe reach $235/240$ ($97.9\%$, archive-level SD $3.5\%$ across unequal-size archives, $200.1\text{k}$ total steps, $0$ LLM calls) vs.\ $81/240$ ($33.8\%$, SD $18.3\%$) latest-only and $106/240$ ($44.2\%$, SD $15.6\%$) static precondition only ($236/240 = 98.3\%$ hindsight oracle). Across $270$ cross-condition selections over three straight-walk archives and three regimes, requiring two consecutive passing probes instead of one reduces mismatched false-accepts from $40/180$ to $24/180$ and lifts held-out pass rate from $82.0\%$ to $85.6\%$ ($+3.6\,\text{pp}$) at the cost of $+272$ additional calibration rollouts (consistent with Prop.\ref{prop:probe_bound}). On single-stage \texttt{Fault-Grid}, one $2.0\,\text{s}$ shared probe classifies $960$ skill-world pairs at $87.1\%\sd{8.3\%}$ accuracy in $24\times$ fewer steps.
  \item \textbf{Reasoning-Effort Trade-Off, Exploratory Post-Trial Visual Detour, and Manipulation Boundaries (Fig.\ref{fig:app_effort_visual}, Table~\ref{tab:app_boundaries_and_offline}B--C):} On 3-stage dead-limb adaptation from $8$ locked healthy programs, increasing \texttt{gpt-6.3-astra} reasoning effort (\texttt{low}, \texttt{medium}, \texttt{high}, \texttt{xhigh}) raises unseen pass counts from $93 \to 115 \to 122 \to 128 / 128$ (Round-1 first draft $35 \to 81 \to 122 \to 117 / 128$) while halving development physics steps ($392.9\text{k} \to 203.9\text{k}\text{--}216.0\text{k}$) at higher request latency ($981\,\text{s} \to 5{,}998\,\text{s}$ summed request time; framed as a trial-cost vs.\ wait-time trade-off on these starting programs rather than a universal scaling law). In exploratory blind-wall detour runs ($16\,\text{ms}$ delay, $8\,\text{ms}$ lag, colored gap-side marker, noisy velocity-integrated odometry, external camera used strictly post-trial; $10$ runs $\times 8$ unseen starts $= 80$ trials/arm), post-trial images resolve Round-1 open-side uncertainty ($40/40$ correct with $4$ or $16$ frames, vs.\ $2$ correct / $1$ wrong / $7$ uncertain on \texttt{GPT-6.2} and $5$ correct / $2$ wrong / $3$ uncertain on \texttt{GPT-6.3} without images), while unseen detour pass counts vary by model and montage layout ($30, 41, 40 / 80$ on \texttt{GPT-6.2}; $51, 37, 54 / 80$ on \texttt{GPT-6.3}, where 4-frame vs.\ 16-frame also changes total pixel resolution and requests included visible dev seed numbers). Table~\ref{tab:app_boundaries_and_offline}C lists de-privileged self-righting ($9/48 = 18.8\%$) and simulated noisy/delayed box manipulation ($4.2\%\text{--}7.5\%$).
  \item \textbf{Per-Run Breakdowns of Feedback Granularity (\texttt{E7}, Fig.\ref{fig:q3_rebootstrapping}c) and Prior Compatibility (\texttt{E3}, Table~\ref{tab:e3_warmstart}):} Across the $8$ paired seeds of \texttt{Go2 Dead FR ($0\,\text{N}\cdot\text{m}$) $+ 10\,\text{ms}$ Delay $+$ Online Est.\ Pose} (\texttt{gpt-6.3-astra}, \texttt{high}, max $6$ rounds, $16$ unseen starts/run $= 128$ trials/level), per-run unseen pass counts ($/16$) are $[0,0,0,0,0,0,0,0]$ for both \texttt{L1} (binary pass/fail, $0/128$, mean score $0.040$, $48$ calls, $296.8\text{k}$ dev steps) and \texttt{L2} (scalar score $+$ steps $+$ termination status, $0/128$, mean score $0.030$, $48$ calls, $331.1\text{k}$ dev steps); $[5,15,5,10,10,14,14,9]$ for \texttt{L0} (up to 6 independent proposals per run from Round-0 parent $p_{\text{init}}$'s 19-field failure summary without inter-round feedback, $82/128 = 64.1\%$, mean score $0.817$, $37$ calls, $332.0\text{k}$ dev steps); $[12,16,16,16,16,10,16,16]$ for \texttt{L3} (SchemaRUA iterative 19-field sensor summary, $118/128 = 92.2\%$, mean score $0.941$, $23$ calls, $247.3\text{k}$ dev steps; $\texttt{L3}-\texttt{L1/L2} = +92.2\,\text{pp}$, 95\% CI $[+81.2, +100.0]$, $8\text{-}0\text{-}0$); and $[16,14,16,12,16,16,16,16]$ for \texttt{L4} (fault-label oracle disclosing $\text{FR}=0\,\text{N}\cdot\text{m}$, $+1.8\,\text{N}\cdot\text{m}\cdot\text{s/rad}$ damping, $10\,\text{ms}$ torque delay, and stance-foot odometry, $122/128 = 95.3\%$, mean score $0.988$, $11$ calls, $132.0\text{k}$ dev steps, Round-1 unseen $84/128 = 65.6\%$ vs.\ $22/128 = 17.2\%$ on \texttt{L3}; $\texttt{L4}-\texttt{L3} = +3.1\,\text{pp}$, CI $[-9.4, +15.6]$, $2\text{-}2\text{-}4$). In \texttt{E3} Part~A ($12$ counterbalanced 3-stage Phase~3 runs $\times 16 = 192$ unseen trials), initializing from \texttt{ZERO\_SKILL\_PACKAGE} uses $26$ calls and $513.0\text{k}$ steps to pass $190/192$ ($99.0\%$, Round-1 dev $0/36$, Round-1 unseen $0/192$), whereas opposite-leg $v_2$ uses $16$ calls and $366.0\text{k}$ steps ($192/192$, Round-1 dev $26/36$) and SchemaRUA archive-selected $p_{\text{init}}$ uses $14$ calls and $342.7\text{k}$ dev steps ($+104.0\text{k}$ probe steps $= 446.7\text{k}$ total, $192/192$, Round-1 dev $32/36$). In \texttt{E3} Part~B ($8$ single-stage \texttt{Dead FR $+ 10\,\text{ms}$ Est.\ Pose} runs $\times 16 = 128$ unseen trials), initializing from the sensor-matched \texttt{Weak FR $28\% + 10\,\text{ms}$ Est.} winners passes $9/32$ Round-1 dev starts and $35/128$ Round-1 unseen trials ($[16,9,16,15,15,14,16,11] = 112/128 = 87.5\%$ final in $[4,6,1,5,3,3,1,2] = 25$ calls, $339.8\text{k}$ dev steps), compared against $4/32$ Round-1 dev and $22/128$ Round-1 unseen from the healthy $0\,\text{ms}$ parent ($118/128 = 92.2\%$ in $23$ calls, $247.3\text{k}$ dev steps) and $0/32$ Round-1 dev ($0/128$ Round-1 unseen) from the zero-torque stub ($[16,16,15,16,16,16,16,15] = 126/128 = 98.4\%$ final in $[2,3,3,4,2,4,2,2] = 22$ calls, $293.9\text{k}$ dev steps; healthy minus scratch $-6.2\,\text{pp}$, CI $[-17.2, +3.1]$, $2\text{-}2\text{-}4$; weak-FR prior minus scratch $-10.9\,\text{pp}$, CI $[-21.9, -1.6]$, $1\text{-}5\text{-}2$).
\end{enumerate}

\begin{table}[htbp]
\centering
\caption{\textbf{Granular motion-quality, non-foot ground contact, and faulty-foot support impulse audit on frozen controllers.} On 3-stage courses, non-foot contacts are counted after judge-verified stand-up; on $6\,\text{s}$ straight walk, they are counted after skipping the first $200$ steps ($0.4\,\text{s}$) and over all $3{,}000$ steps. Faulty-foot impulse share uses four-foot vertical normal support impulse as denominator.}
\label{tab:app_contact_impulse}
\scriptsize
\setlength{\tabcolsep}{3.0pt}
\begin{tabularx}{\linewidth}{>{\raggedright\arraybackslash}Xrrrrrr}
\toprule
\textbf{Benchmark \& Frozen Controller Arm} & \textbf{Primary Pass} & \textbf{Pass\&Clean ($>0.4$s / Stand)} & \textbf{Pass\&Clean (All)} & \textbf{Dead-Foot $<1\%$ Duty} & \textbf{Dead-Foot $0$ Contact} & \textbf{Dead-Foot Impulse} \\
\midrule
5-Ph.\ Dead-Limb Stages, GPT-6.3 Slot-Chained & $381/384$ ($99.2\%$) & $381/384$ ($99.2\%$) & \text{--} & $302/381$ ($79.3\%$) & $21/381$ ($5.5\%$) & $0.10\%$ ($0.75\%$ duty) \\
5-Ph.\ Dead-Limb Stages, GPT-6.3 Single-File & $377/384$ ($98.2\%$) & $377/384$ ($98.2\%$) & \text{--} & $270/377$ ($71.6\%$) & $31/377$ ($8.2\%$) & $0.11\%$ ($0.82\%$ duty) \\
Dead Motor $+10\,\text{ms}$, GPT-6.3 Est.\ Online Pose (Iter.) & $118/128$ ($92.2\%$) & $104/128$ ($81.2\%$) & $68/128$ ($53.1\%$) & \text{--} & \text{--} & $0.22\%$ (med.\ $0.000\,\text{s}$) \\
Dead Motor $+10\,\text{ms}$, GPT-6.3 Est.\ Online Pose (Indep.) & $82/128$ ($64.1\%$) & $79/128$ ($61.7\%$) & $74/128$ ($57.8\%$) & \text{--} & \text{--} & $0.27\%$ \\
Dead Motor $+10\,\text{ms}$, GPT-6.3 Exact Pose (Iter.) & $119/128$ ($93.0\%$) & $88/128$ ($68.8\%$) & $48/128$ ($37.5\%$) & \text{--} & \text{--} & $0.28\%$ (med.\ $0.052\,\text{s}$) \\
Dead Motor $+10\,\text{ms}$, GPT-6.3 Exact Pose (Indep.) & $124/128$ ($96.9\%$) & $122/128$ ($95.3\%$) & $67/128$ ($52.3\%$) & \text{--} & \text{--} & $0.21\%$ \\
Dead Motor $+10\,\text{ms}$, GPT-6.3 16-Param Template & $30/128$ ($23.4\%$) & $0/128$ ($0.0\%$) & $0/128$ ($0.0\%$) & \text{--} & \text{--} & $1.12\%$ (med.\ $1.284\,\text{s}$) \\
Dead Motor $+10\,\text{ms}$, GPT-6.2 16-Param Template & $13/128$ ($10.2\%$) & $0/128$ ($0.0\%$) & $0/128$ ($0.0\%$) & \text{--} & \text{--} & $1.20\%$ \\
Dead Motor $0\,\text{ms}$, GPT-6.2 Iterative & $123/128$ & \text{--} & $71/128$ & \text{--} & \text{--} & $0.44\%$ \\
Dead Motor $0\,\text{ms}$, GPT-6.2 Numeric & $121/128$ & \text{--} & $8/128$ & \text{--} & \text{--} & $1.69\%$ \\
\bottomrule
\end{tabularx}
\end{table}

\begin{table}[htbp]
\centering
\caption{\textbf{Offline 5-regime archive-reordering analysis (Block A), \texttt{GPT-6.3} reasoning-effort trade-off (Block B), and sensor/manipulation boundary benchmarks (Block C).} Block A evaluates $12$ composite 5-skill archives per row across $24$ balanced arrival orders ($11{,}520$ scored entries from $480$ unique test conditions per row; Window-4 matches Full-5). In Block C, Box-Push and Box-Hold read a \emph{simulated noisy/delayed relative box detector} rather than raw pixels.}
\label{tab:app_boundaries_and_offline}
\scriptsize
\setlength{\tabcolsep}{3.4pt}
\begin{tabularx}{\linewidth}{>{\raggedright\arraybackslash}Xrrrrrr}
\toprule
\textbf{Block A: 5-Regime Offline Reordering \texttt{\{A,B,C,R,L\}}} & \textbf{Window-1} & \textbf{Window-2} & \textbf{Window-3} & \textbf{Full-5} & \textbf{Full $-$ Win-2 (95\% CI)} & \textbf{Oracle} \\
\midrule
GPT-6.3 Astra, Slot-Chained ($12$ archives $\times 24$ orders) & $55.9\%$ & $73.7\%$ & $86.2\%$ & $\mathbf{97.8\%}$ & $+24.2\,\text{pp}$ $[+22.3, +26.0]$ & $99.6\%$ \\
GPT-6.3 Astra, Single-File ($12$ archives $\times 24$ orders) & $58.2\%$ & $75.9\%$ & $88.0\%$ & $\mathbf{98.4\%}$ & $+22.5\,\text{pp}$ $[+21.1, +24.0]$ & $99.2\%$ \\
GPT-6.2 Astra, Slot-Chained ($12$ archives $\times 24$ orders) & $49.3\%$ & $65.7\%$ & $75.7\%$ & $\mathbf{83.9\%}$ & $+18.2\,\text{pp}$ $[+15.7, +20.8]$ & $85.0\%$ \\
GPT-6.2 Astra, Single-File ($12$ archives $\times 24$ orders) & $41.5\%$ & $60.5\%$ & $71.9\%$ & $\mathbf{80.4\%}$ & $+19.9\,\text{pp}$ $[+14.2, +25.1]$ & $82.5\%$ \\
\midrule
\textbf{Block B: GPT-6.3 Effort Trade-Off ($3$-Stage Dead Limb)} & \textbf{R1 Dev ($/24$)} & \textbf{R1 Test ($/128$)} & \textbf{Final ($/128$)} & \textbf{Score} & \textbf{Total Calls / Dev Steps} & \textbf{Req.\ Time} \\
\midrule
\texttt{low} / \texttt{medium} ($8$ runs each) & $7$ / $17$ & $35$ / $81$ & $93$ / $115$ & $0.783 / 0.933$ & $22$ ($393\text{k}$) / $12$ ($258\text{k}$) & $981 / 1{,}182\,\text{s}$ \\
\texttt{high} / \texttt{xhigh} ($8$ runs each) & $24$ / $22$ & $122$ / $117$ & $122$ / $\mathbf{128}$ & $0.982 / \mathbf{1.000}$ & $\mathbf{8}$ ($\mathbf{204\text{k}}$) / $9$ ($216\text{k}$) & $3{,}606 / 5{,}998\,\text{s}$ \\
\midrule
\textbf{Block C: Sensor \& Manipulation Boundaries} & \multicolumn{2}{l}{\textbf{Interface}} & \textbf{Pooled} & \textbf{Pass\,\%} & \multicolumn{2}{l}{\textbf{Score \& Baseline Note}} \\
\midrule
Noisy Self-Righting ($48$ trials, $16\,\text{ms}$ delay) & \multicolumn{2}{l}{Noisy IMU + $\bm{q},\dot{\bm{q}}$ (no pose)} & $\mathbf{9/48}$ & $\mathbf{18.8\%}$ & \multicolumn{2}{l}{$0.749$ (vs.\ $0/48$, $0.355$ idealized)} \\
Blind-Wall Detour (GPT-6.3) & \multicolumn{2}{l}{No images} & $51/80$ & $63.8\%$ & \multicolumn{2}{l}{R1 correct/wrong/unsure: $5/2/3$ (GPT-6.2 pass: $30/80$)} \\
& \multicolumn{2}{l}{4 frames} & $37/80$ & $46.2\%$ & \multicolumn{2}{l}{R1 correct/wrong/unsure: $10/0/0$ (GPT-6.2 pass: $41/80$)} \\
& \multicolumn{2}{l}{16 frames} & $\mathbf{54/80}$ & $\mathbf{67.5\%}$ & \multicolumn{2}{l}{R1 correct/wrong/unsure: $10/0/0$ (GPT-6.2 pass: $40/80$)} \\
Box-Push ($48$) \& Box-Hold ($80$, sim.\ noisy detector) & \multicolumn{2}{l}{Simulated noisy/delayed det.} & $2/48$, $\mathbf{6/80}$ & $4.2\%$, $\mathbf{7.5\%}$ & \multicolumn{2}{l}{$0.179$, $0.248$ (12-D CEM Box-Hold: $5/80 = 6.2\%$)} \\
\bottomrule
\end{tabularx}
\end{table}

\begin{figure}[htbp]
\centering
\includegraphics[width=\linewidth]{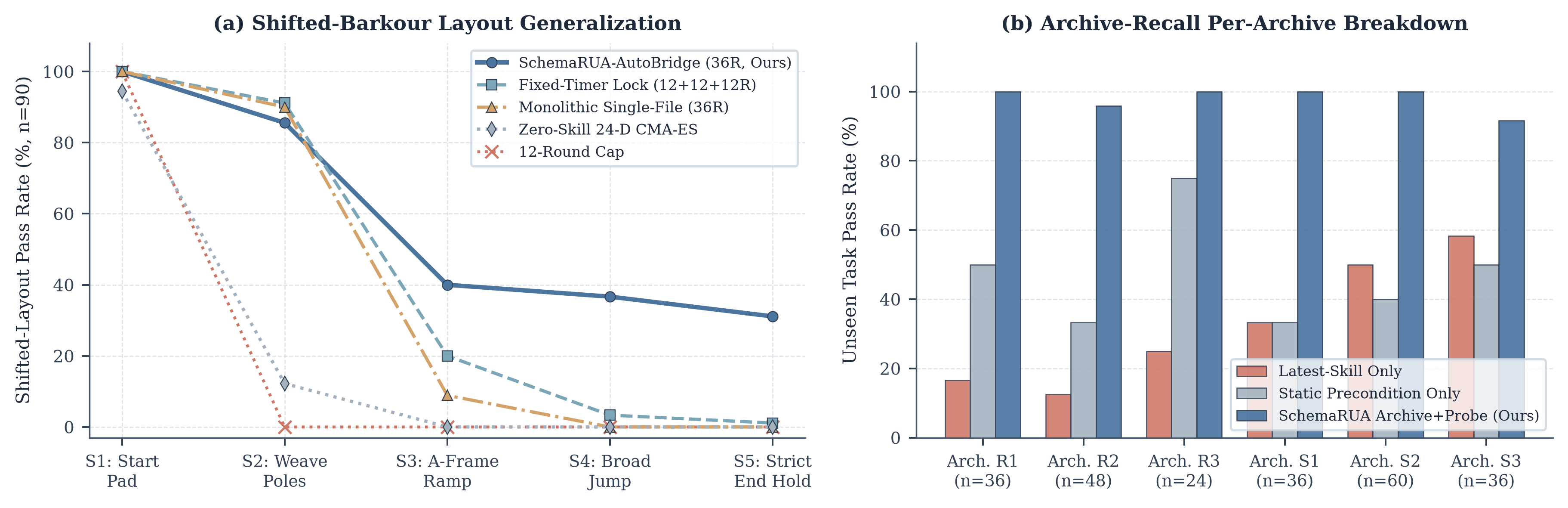}
\caption{\textbf{Additional skill chaining and archive recall evaluations.} \textbf{(a)} Stage-by-stage pass rates across $90$ unseen shifted-layout Barkour trials ($5$ zero-skill runs $\times 6$ shifted layouts $\times 3$ starts), showing SchemaRUA-AutoBridge reaching $31.1\%$ ($28/90$) vs.\ $\le 1.1\%$ for baselines. \textbf{(b)} Per-archive unseen skill recall accuracy across all $6$ continual skill archives (\texttt{R1..R3, S1..S3}) in Archive-Recall ($0$ LLM calls).}
\label{fig:app_barkour_bank}
\end{figure}

\subsection{Shifted-Layout Barkour Generalization and Per-Archive Recall (Fig.\ref{fig:app_barkour_bank})}
Fig.\ref{fig:app_barkour_bank}a and Table~\ref{tab:app_barkour_stages} detail stage-by-stage pass counts across all five obstacles of the $60\,\text{s}$ Barkour course on both the $160$ unseen standard starts ($5$ runs $\times 32$ starts) and the $90$ unseen shifted-layout trials ($5$ runs $\times 6$ shifted obstacle layouts $\times 3$ starts supplied via \texttt{course\_gates}):
\begin{enumerate}[leftmargin=1.6em,itemsep=1.5pt]
  \item \textbf{Where Ungated Baselines Stall ($640$-Trial Frozen Trajectory Replay \texttt{E2}):} Replaying all $20$ frozen Barkour controllers across $32$ unseen standard starts ($640$ rollouts of up to $60\,\text{s}$, exact stage-count checksum match) shows that \textbf{Monolithic Single-File (36R)} and \textbf{Fixed-Schedule Stage Locking ($12{+}12{+}12$)} both master Stage~1 ($159\text{--}160/160$) and Stage~2 slalom weave ($145\text{--}148/160$ standard; $81\text{--}82/90$ shifted), with $135\text{--}137$ weave finishers reaching the A-frame entrance plane (median lateral offset $0.010\text{--}0.016\,\text{m}$, median heading error $2.6^\circ\text{--}5.2^\circ$, whereas 24-D CMA-ES exhibits $42.1^\circ$ median heading error and $0/160$ A-frame passes). However, without mastery gating, empirical terminal-pose handoff reports, and transition-specific guidance across the two $\approx 145^\circ$ arena hairpins, \textbf{Fixed-Schedule} drops to $33/160$ on the $30^\circ$ A-frame ramp ($11/160$ Monolithic) and $1/160$ across the broad-jump chasm ($0/160$ end-table hold).
  \item \textbf{Mastery-Gated Handoffs and Shifted-Layout Transfer:} Combining mastery-gated promotion ($\ge 2/3$ dev passes) with measured terminal poses and transition guidance allows \textbf{SchemaRUA-AutoBridge} to nearly double A-frame survival ($64/160$) and convert $51/64$ ($79.7\%$) across the broadjump and $47/64$ ($73.4\%$) to strict $5\,\text{s}$ end-table holds, reaching $29.4\%$ ($47/160$, per-run $[16,0,0,31,0]/32$) on standard starts and $31.1\%$ ($28/90$, per-run $[12,0,0,16,0]/18$) on unseen shifted layouts. For zero-skill formation tasks in Table~\ref{tab:q1_bootstrapping}, individual per-run pass counts are $[16,16,16,16,16]/16$ (SchemaRUA Single-File 4-Stage), $[16,13,16,16,16]/16$ (SchemaRUA Modular 4-Stage), $[16,16,16]/16$ (Biped Stand+Push and Hexapod Walk), $[0,0,0]/16$ (Biped CEM-10), $[15,3,3]/16$ (Biped Hint), and $[14,16,16]/16$ (Biped Zero-Hint).
\end{enumerate}

\begin{table}[htbp]
\centering
\caption{\textbf{Stage-by-stage skill chaining on the 60\,s 5-obstacle Barkour course from zero pre-built skills ($\mathcal{S}_0 = \varnothing$, $N=5$ runs/arm, $N_{\text{snap}}=0$).} Reports both $160$ unseen standard trials and $90$ unseen shifted-layout trials.}
\label{tab:app_barkour_stages}
\scriptsize
\setlength{\tabcolsep}{2.2pt}
\begin{tabularx}{\linewidth}{>{\raggedright\arraybackslash}p{1.95cm}>{\raggedright\arraybackslash}Xccccccr}
\toprule
\textbf{Eval.\ Set} & \textbf{Method} & \textbf{S1} & \textbf{S2} & \textbf{S3} & \textbf{S4} & \textbf{S5: End} & \textbf{Per-Run} & \textbf{Steps} \\
\midrule
\multirow{5}{*}{\shortstack[l]{Unseen Std.\\($160$ Trials,\\$5 \times 32$)}}
  & SchemaRUA Chained (12R) & $159$ & $0$ & $0$ & $0$ & $0/160$ ($0.0\%$) & $[0,0,0,0,0]$ & $1.64\text{M}$ \\
  & Zero-Skill 24-D CMA-ES & $153$ & $22$ & $0$ & $0$ & $0/160$ ($0.0\%$) & $[0,0,0,0,0]$ & $3.72\text{M}$ \\
  & Single-Script (36R) & $159$ & $145$ & $11$ & $0$ & $0/160$ ($0.0\%$) & $[0,0,0,0,0]$ & $5.77\text{M}$ \\
  & Fixed-Schedule ($12{\times}3$) & $160$ & $148$ & $33$ & $1$ & $0/160$ ($0.0\%$) & $[0,0,0,0,0]$ & $4.52\text{M}$ \\
  & \cellcolor{OursRow}\textbf{SchemaRUA-AutoBridge} & \cellcolor{OursRow}$\mathbf{160}$ & \cellcolor{OursRow}$\mathbf{148}$ & \cellcolor{OursRow}$\mathbf{64}$ & \cellcolor{OursRow}$\mathbf{51}$ & \cellcolor{OursRow}$\mathbf{47/160}$ ($\mathbf{29.4\%}$) & \cellcolor{OursRow}$[16,0,0,31,0]$ & \cellcolor{OursRow}$\mathbf{3.69\text{M}}$ \\
\midrule
\multirow{5}{*}{\shortstack[l]{Unseen Shift\\($90$ Trials,\\$5 \times 18$)}}
  & SchemaRUA Chained (12R) & $90$ & $0$ & $0$ & $0$ & $0/90$ ($0.0\%$) & $[0,0,0,0,0]$ & N/A \\
  & Zero-Skill 24-D CMA-ES & $85$ & $11$ & $0$ & $0$ & $0/90$ ($0.0\%$) & $[0,0,0,0,0]$ & N/A \\
  & Single-Script (36R) & $90$ & $81$ & $8$ & $0$ & $0/90$ ($0.0\%$) & $[0,0,0,0,0]$ & N/A \\
  & Fixed-Schedule ($12{\times}3$) & $90$ & $82$ & $18$ & $3$ & $1/90$ ($1.1\%$) & $[0,0,0,1,0]$ & N/A \\
  & \cellcolor{OursRow}\textbf{SchemaRUA-AutoBridge} & \cellcolor{OursRow}$\mathbf{90}$ & \cellcolor{OursRow}$77$ & \cellcolor{OursRow}$\mathbf{36}$ & \cellcolor{OursRow}$\mathbf{33}$ & \cellcolor{OursRow}$\mathbf{28/90}$ ($\mathbf{31.1\%}$) & \cellcolor{OursRow}$[12,0,0,16,0]$ & \cellcolor{OursRow}N/A \\
\bottomrule
\end{tabularx}
\end{table}

\begin{figure}[htbp]
\centering
\includegraphics[width=\linewidth]{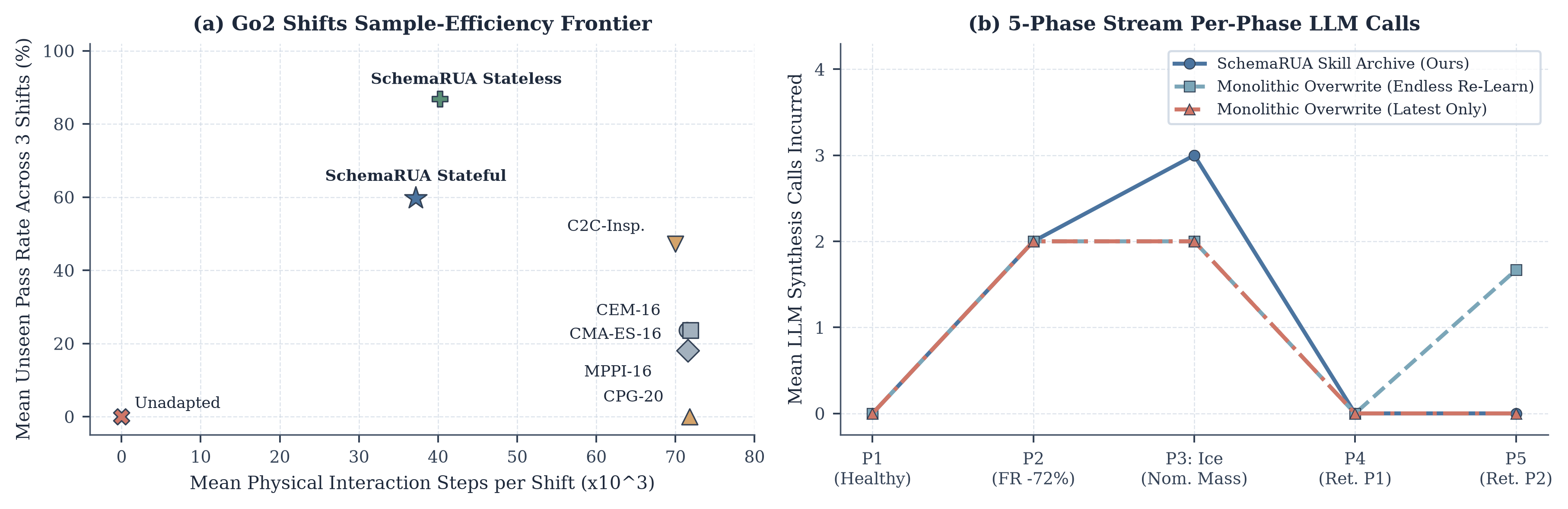}
\caption{\textbf{Sample-efficiency trade-off and continual LLM query cost.} \textbf{(a)} Mean physical interaction steps vs.\ mean unseen pass rate across Go2 M1, M2, and M3 ($37.2\text{k}$ and $40.2\text{k}$ steps for SchemaRUA Stateful and Stateless vs.\ $70.0\text{k}\text{--}71.9\text{k}$ for baselines). \textbf{(b)} Mean LLM calls per phase across the unlabeled 5-phase stream (Exp~06), showing SchemaRUA spending $0$ LLM calls on Phases~4 and~5.}
\label{fig:app_pareto_cost}
\end{figure}

\subsection{Sample-Efficiency Trade-Off and 5-Phase Continual Stream Ledger (Fig.\ref{fig:app_pareto_cost})}
Fig.\ref{fig:app_pareto_cost}a plots mean unseen pass rate across Go2 M1, M2, and M3 against mean physical interaction steps per shift (computed directly in \texttt{results/unified\_paper\_metrics.json}). Both multi-round SchemaRUA modes occupy the upper-left frontier, averaging \textbf{37.2k steps} (SchemaRUA Stateful, $59.7\%$ mean pass) and \textbf{40.2k steps} (SchemaRUA Stateless, $86.8\%$ mean pass) vs.\ \textbf{70.0k steps} for \texttt{C2C-Inspired} ($47.2\%$ mean pass) and \textbf{71.5k--71.9k steps} for continuous optimizers ($0.0\%\text{--}23.6\%$ mean pass, with Adaptive CPG-20 at $0.0\%$ and CEM/CMA-ES/MPPI at $18.1\%\text{--}23.6\%$).

Fig.~\ref{fig:app_pareto_cost}b and Table~\ref{tab:app_exp06_phases} detail the phase-by-phase breakdown of \textbf{Exp~06} ($3$ runs/arm, $240$ unseen trials/arm; Exp~01 warm-start shifted Barkour per-run counts under the original scorer are $[0,0,0]/36$ CEM-20, $[15,11,0]/36 = 26/108$ SchemaRUA Single-File, and $[18,4,11]/36 = 33/108$ SchemaRUA Modular; shifting the timing scorer's end-table center with the physical table on the same frozen trajectories gives $29/108$ Modular and $26/108$ Single-File, where all four disputed modular runs crossed the final gate and satisfied the $5\,\text{s}$ physical table hold, while Exp~13 shifted completion counts remain $28/90$ AutoBridge and $1/90$ Fixed-Schedule). Under our primary disjoint calibration probes (\texttt{62001..62005}) re-selecting over the archived Phase~1--3 skills (\texttt{audit/exp06\_disjoint\_probe\_sensitivity.json}, $0$ LLM call changes on Phases~1--3 and $0$ LLM calls on Phases~4--5), SchemaRUA achieves $207/240$ ($86.2\%$), scoring $36/48$ ($75.0\%$, $[4, 16, 16]/16$) on Phase~4 (Return Healthy) and $43/48$ ($89.6\%$, $[16, 16, 11]/16$) on Phase~5 (Return FR $-72\%$) vs.\ $14/48$ ($29.2\%$) for Single-Script Latest-Only. On Phase~4 Run~0, the Phase-3 skill (\texttt{v2\_Phase\_3}) passed the single calibration seed and generalized to $4/16$ unseen starts; in the original logged run (\texttt{61000+p} probes), Phase~5 recalled \texttt{v1\_Phase\_2} on all three runs ($48/48$, $212/240 = 88.3\%$).

\begin{table}[htbp]
\centering
\caption{\textbf{Phase-by-phase unseen pass counts ($/48$ per phase) and cost across the unlabeled 5-phase stream (Exp~06, $3$ runs $\times 16$ unseen starts/phase $= 240$ trials/arm).} Parentheses list $(\text{phase LLM calls},\, \text{mean phase physics steps})$.}
\label{tab:app_exp06_phases}
\scriptsize
\setlength{\tabcolsep}{1.8pt}
\begin{tabularx}{\linewidth}{>{\raggedright\arraybackslash}Xccccccr}
\toprule
\textbf{Method} & \textbf{P1: Hlth.} & \textbf{P2: $-72\%$} & \textbf{P3: Ice} & \textbf{P4: Ret.\ P1} & \textbf{P5: Ret.\ P2} & \textbf{Total} & \textbf{Calls/Steps} \\
\midrule
Unadapted Parent & $\mathbf{48}$ ($0, 0$) & $0$ ($0, 0$) & $0$ ($0, 0$) & $\mathbf{48}$ ($0, 0$) & $0$ ($0, 0$) & $96/240$ ($40.0\%$) & $0$ / $0$ \\
CEM-16 Archive & $\mathbf{48}$ ($0, 3\text{k}$) & $13$ ($0, 75\text{k}$) & $0$ ($0, 78\text{k}$) & $42$ ($0, 3\text{k}$) & $\mathbf{45}$ ($0, 56\text{k}$) & $148/240$ ($61.7\%$) & $0$ / $644.9\text{k}$ \\
CMA-ES-16 Archive & $\mathbf{48}$ ($0, 3\text{k}$) & $29$ ($0, 75\text{k}$) & $0$ ($0, 74\text{k}$) & $\mathbf{48}$ ($0, 3\text{k}$) & \underline{$44$} ($0, 5\text{k}$) & $169/240$ ($70.4\%$) & $0$ / $480.5\text{k}$ \\
Monolithic (Latest) & $\mathbf{48}$ ($0, 3\text{k}$) & $\mathbf{48}$ ($6, 27\text{k}$) & $\mathbf{48}$ ($6, 27\text{k}$) & $\mathbf{48}$ ($0, 0$) & $14$ ($0, 0$) & \underline{$206/240$} (\underline{$85.8\%$}) & $12$ / $171.0\text{k}$ \\
\rowcolor{OursRow} \textbf{SchemaRUA (Disjoint, Ours)} & $\mathbf{48}$ ($0, 3\text{k}$) & $\mathbf{48}$ ($6, 27\text{k}$) & $32$ ($9, 38.3\text{k}$) & $36$ ($\mathbf{0}, 3\text{k}$) & $43$ ($\mathbf{0}, 3.5\text{k}$) & $\mathbf{207/240}$ ($\mathbf{86.2\%}$) & $15$ / $224.2\text{k}$ \\
\emph{SchemaRUA (Logged Audit)} & \emph{48} ($0, 3\text{k}$) & \emph{48} ($6, 27\text{k}$) & \emph{32} ($9, 35.3\text{k}$) & \emph{36} ($0, 3\text{k}$) & \emph{48} ($0, 4.4\text{k}$) & \emph{212/240} (\emph{88.3\%}) & \emph{15 / 218.1k} \\
\emph{Monolithic (Re-Learn)} & \emph{48} ($0, 3\text{k}$) & \emph{48} ($6, 27\text{k}$) & \emph{48} ($6, 27\text{k}$) & \emph{48} ($0, 3\text{k}$) & \emph{48} ($5, 26\text{k}$) & \emph{240/240} (\emph{100\%}) & \emph{17 / 258.0k} \\
\bottomrule
\end{tabularx}
\end{table}

\subsection{Complete Per-Run Breakdown Across Unknown-Shift Benchmarks}
Table~\ref{tab:app_per_learner} reports the individual unseen test outcome of every independent run (\texttt{L0}, \texttt{L1}, \texttt{L2}) across all $31$ method-condition rows in single-shift skill re-bootstrapping and zero-hint Biped bootstrapping. Every $0/16$ run is included in all reported means and standard deviations.

\begin{table}[htbp]
\centering
\caption{\textbf{Complete per-run unseen test outcomes ($16$ starts/run) across all unknown-shift and zero-hint benchmarks.} Lists individual pass counts $[\mathrm{L0}, \mathrm{L1}, \mathrm{L2}]/16$, mean scores $[\bar{J}_0, \bar{J}_1, \bar{J}_2]$, LLM calls, and physics steps.}
\label{tab:app_per_learner}
\scriptsize
\setlength{\tabcolsep}{1.8pt}
\begin{tabularx}{\linewidth}{l>{\raggedright\arraybackslash}Xccccr}
\toprule
\textbf{Regime} & \textbf{Method} & \textbf{Pass $/16$} & \textbf{Scores $[\bar{J}_0, \bar{J}_1, \bar{J}_2]$} & \textbf{Calls} & \textbf{Steps ($\text{k}$)} & \textbf{Mean (\%)} \\
\midrule
\multirow{8}{*}{\shortstack[l]{Go2 M1\\(FR $-72\%$)}}
  & Unadapted Parent & $[0,0,0]$ & $[0.775, 0.775, 0.775]$ & $[0,0,0]$ & $[0, 0, 0]$ & $0.0\sd{0.0}$ \\
  & Fixed CEM-16 & $[0,16,16]$ & $[0.775, 1.000, 1.000]$ & $[0,0,0]$ & $[72.0, 72.0, 72.0]$ & $66.7\sd{57.7}$ \\
  & Diagonal CMA-ES-16 & $[1,15,16]$ & $[0.527, 0.991, 1.000]$ & $[0,0,0]$ & $[72.0, 72.0, 72.0]$ & $66.7\sd{52.4}$ \\
  & Adaptive CPG-20 & $[0,0,0]$ & $[0.775, 0.775, 0.775]$ & $[0,0,0]$ & $[72.0, 72.0, 72.0]$ & $0.0\sd{0.0}$ \\
  & Episodic MPPI-16 & $[16,0,10]$ & $[1.000, 0.775, 0.929]$ & $[0,0,0]$ & $[72.0, 72.0, 72.0]$ & $54.2\sd{50.5}$ \\
  & C2C-Inspired & $[16,16,16]$ & $[1.000, 1.000, 1.000]$ & $[1,1,1]$ & $[72.0, 72.0, 72.0]$ & $\mathbf{100.0}\sd{0.0}$ \\
  & \cellcolor{OursRow}SchemaRUA (Stateless) & \cellcolor{OursRow}$[16,16,16]$ & \cellcolor{OursRow}$[1.000, 1.000, 1.000]$ & \cellcolor{OursRow}$[2,2,3]$ & \cellcolor{OursRow}$[24.0, 24.0, 24.0]$ & \cellcolor{OursRow}$\mathbf{100.0}\sd{0.0}$ \\
  & \cellcolor{OursRow}SchemaRUA (Stateful) & \cellcolor{OursRow}$[16,16,16]$ & \cellcolor{OursRow}$[1.000, 1.000, 1.000]$ & \cellcolor{OursRow}$[2,2,2]$ & \cellcolor{OursRow}$[24.0, 24.0, 24.0]$ & \cellcolor{OursRow}$\mathbf{100.0}\sd{0.0}$ \\
\midrule
\multirow{8}{*}{\shortstack[l]{Go2 M3\\(FR $-100\%$)}}
  & Unadapted Parent & $[0,0,0]$ & $[0.016, 0.016, 0.016]$ & $[0,0,0]$ & $[0, 0, 0]$ & $0.0\sd{0.0}$ \\
  & Fixed CEM-16 & $[0,0,0]$ & $[0.070, 0.094, 0.030]$ & $[0,0,0]$ & $[69.8, 72.0, 72.0]$ & $0.0\sd{0.0}$ \\
  & Diagonal CMA-ES-16 & $[0,0,0]$ & $[0.060, 0.049, 0.453]$ & $[0,0,0]$ & $[72.0, 72.0, 72.0]$ & $0.0\sd{0.0}$ \\
  & Adaptive CPG-20 & $[0,0,0]$ & $[0.085, 0.054, 0.405]$ & $[0,0,0]$ & $[72.0, 70.2, 72.0]$ & $0.0\sd{0.0}$ \\
  & Episodic MPPI-16 & $[0,0,0]$ & $[0.171, 0.029, 0.043]$ & $[0,0,0]$ & $[69.1, 72.0, 72.0]$ & $0.0\sd{0.0}$ \\
  & C2C-Inspired & $[0,4,0]$ & $[0.580, 0.282, 0.371]$ & $[1,1,1]$ & $[53.7, 72.0, 72.0]$ & $8.3\sd{14.4}$ \\
  & \cellcolor{OursRow}SchemaRUA (Stateful) & \cellcolor{OursRow}$[7,13,0]$ & \cellcolor{OursRow}$[0.438, 0.813, 0.175]$ & \cellcolor{OursRow}$[5,5,5]$ & \cellcolor{OursRow}$[43.1, 35.3, 27.9]$ & \cellcolor{OursRow}\underline{$41.7$}$\sd{40.7}$ \\
  & \cellcolor{OursRow}SchemaRUA (Stateless) & \cellcolor{OursRow}$[12,1,16]$ & \cellcolor{OursRow}$[0.758, 0.764, 1.000]$ & \cellcolor{OursRow}$[5,5,3]$ & \cellcolor{OursRow}$[50.1, 60.0, 36.0]$ & \cellcolor{OursRow}$\mathbf{60.4}\sd{48.5}$ \\
\midrule
\multirow{8}{*}{\shortstack[l]{Go2 M2\\(Ice, nom.)}}
  & Unadapted Parent & $[0,0,0]$ & $[0.272, 0.272, 0.272]$ & $[0,0,0]$ & $[0, 0, 0]$ & $0.0\sd{0.0}$ \\
  & Fixed CEM-16 & $[0,2,0]$ & $[0.534, 0.746, 0.272]$ & $[0,0,0]$ & $[69.3, 72.0, 72.0]$ & $4.2\sd{7.2}$ \\
  & Diagonal CMA-ES-16 & $[2,0,0]$ & $[0.746, 0.272, 0.505]$ & $[0,0,0]$ & $[72.0, 72.0, 71.0]$ & $4.2\sd{7.2}$ \\
  & Adaptive CPG-20 & $[0,0,0]$ & $[0.272, 0.629, 0.546]$ & $[0,0,0]$ & $[72.0, 72.0, 72.0]$ & $0.0\sd{0.0}$ \\
  & Episodic MPPI-16 & $[0,0,0]$ & $[0.401, 0.543, 0.316]$ & $[0,0,0]$ & $[72.0, 71.0, 72.0]$ & $0.0\sd{0.0}$ \\
  & C2C-Inspired & $[0,0,16]$ & $[0.272, 0.272, 1.000]$ & $[1,1,1]$ & $[72.0, 72.0, 72.0]$ & $33.3\sd{57.7}$ \\
  & \cellcolor{OursRow}SchemaRUA (Stateful) & \cellcolor{OursRow}$[3,0,15]$ & \cellcolor{OursRow}$[0.712, 0.309, 0.994]$ & \cellcolor{OursRow}$[5,5,5]$ & \cellcolor{OursRow}$[52.9, 56.3, 47.2]$ & \cellcolor{OursRow}\underline{$37.5$}$\sd{49.6}$ \\
  & \cellcolor{OursRow}SchemaRUA (Stateless) & \cellcolor{OursRow}$[16,16,16]$ & \cellcolor{OursRow}$[1.000, 1.000, 1.000]$ & \cellcolor{OursRow}$[5,2,5]$ & \cellcolor{OursRow}$[60.0, 24.0, 60.0]$ & \cellcolor{OursRow}$\mathbf{100.0}\sd{0.0}$ \\
\midrule
\multirow{6}{*}{\shortstack[l]{Hex.\ 10B\\($2{\times}0\,\text{Nm}$)}}
  & Unadapted Parent & $[0,0,0]$ & $[0.848, 0.848, 0.848]$ & $[0,0,0]$ & $[0, 0, 0]$ & $0.0\sd{0.0}$ \\
  & Fixed $3{+}3$ CEM-12 & $[14,16,0]$ & $[0.953, 1.000, 0.848]$ & $[0,0,0]$ & $[60.0, 60.0, 60.0]$ & \underline{$62.5$}$\sd{54.5}$ \\
  & Fixed $3{+}3$ CMA-ES-12 & $[0,0,9]$ & $[0.848, 0.848, 0.847]$ & $[0,0,0]$ & $[60.0, 60.0, 60.0]$ & $18.8\sd{32.5}$ \\
  & Adaptive CPG-16 & $[10,0,16]$ & $[0.869, 0.848, 1.000]$ & $[0,0,0]$ & $[60.0, 60.0, 60.0]$ & $54.2\sd{50.5}$ \\
  & C2C-Inspired & $[16,16,16]$ & $[1.000, 1.000, 1.000]$ & $[1,1,1]$ & $[60.0, 60.0, 60.0]$ & $\mathbf{100.0}\sd{0.0}$ \\
  & \cellcolor{OursRow}SchemaRUA Re-Bootstrap & \cellcolor{OursRow}$[16,16,16]$ & \cellcolor{OursRow}$[1.000, 1.000, 1.000]$ & \cellcolor{OursRow}$[2,2,2]$ & \cellcolor{OursRow}$[36.0, 36.0, 36.0]$ & \cellcolor{OursRow}$\mathbf{100.0}\sd{0.0}$ \\
\midrule
\rowcolor{OursRow} Biped 10A & SchemaRUA (0-Hint) & $[14,16,16]$ & $[0.922, 1.000, 1.000]$ & $[7,2,4]$ & $[67.6, 31.6, 27.0]$ & $\mathbf{95.8}\sd{7.2}$ \\
\bottomrule
\end{tabularx}
\end{table}

\subsection{Reconciliation with Early Exploratory Runs and Harness Audit Fixes}
During internal pre-release verification (documented in \texttt{audit/materials\_receipt.csv} and \texttt{scripts/fix\_c2c\_go2\_stage2\_cmaes.py}), we identified and corrected three engineering confounds:
\begin{itemize}[leftmargin=1.6em,itemsep=1.5pt]
  \item \textbf{Healthy Parent Calibration:} In our earliest exploratory Pillar~5 script, an inverted yaw-steering sign gave the Go2 parent only $2/16$ ($12.5\%$) healthy pass rate, where the exploratory 14-D CEM baseline passed $14/48$ ($29.2\%$; $0/48$ on M2 ice). Rebuilding the verified $32/32$ ($100.0\%$) healthy parent and 16-D parameterization yielded $32/48$ ($66.7\%$) for both CEM-16 and CMA-ES-16 on M1, confirming baseline competitiveness under partial torque loss while isolating their $0/48$ failure under complete $0\,\text{N}\cdot\text{m}$ loss (M3).
  \item \textbf{Go2 \texttt{C2C-Inspired} Observation Alias Fix:} In initial Go2 logging, the system prompt documented \texttt{obs['body']['linear\_velocity\_world']} while \texttt{OpenWorld.observation()} populated \texttt{velocity\_world}, causing single-round \texttt{C2C-Inspired} templates to abort at tick~0 during Stage-2 CMA-ES ($12.0\text{k}$ steps). Populating that exact documented alias and replaying Stage-2 CMA-ES deterministically on the original Round-1 transcripts (\texttt{messages\_0..2.json}) restores the full $65.9\text{k}\text{--}72.0\text{k}$ step budget, yielding $48/48$ on M1, $16/48$ on M2, and $4/48$ on M3.
  \item \textbf{Zero-Hint Validation:} Stripping fault labels and gait hints on 18-DoF Hexapod Exp~10B preserved $48/48$ ($100.0\%$), showing that joint-velocity RMS serves as an informative cue alongside joint angles, pose, and contacts. Comparing early Raibert-hinted 3D Biped walking ($21/48 = 43.8\%$) with our zero-hint run ($46/48 = 95.8\%$) confirms strong zero-hint synthesis under the tested setup.
\end{itemize}

\subsection{Twenty-Phase Eight-Condition Lifelong Stream and Shift-Trigger Replay}
\label{app:lifelong20}

\begin{figure}[!t]
\centering
\includegraphics[width=0.92\linewidth]{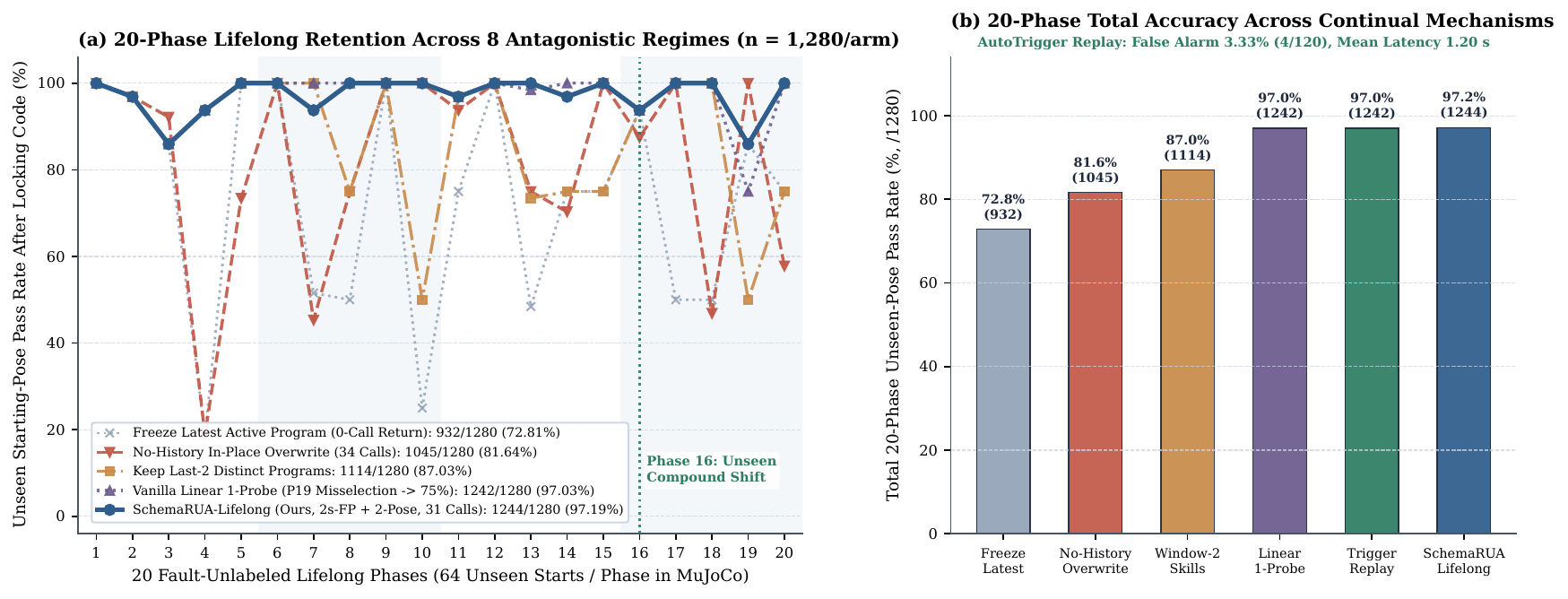}
\caption{\textbf{Twenty-phase continual skill retention across eight physical conditions (\texttt{gpt-6.3-astra}, $1{,}280$ unseen trials/arm).} \textbf{(a)} Phase-by-phase unseen starting-pose pass rates across Phases~1--20 ($64$ unseen trials/phase). \textbf{(b)} Aggregate 20-phase unseen pass rates ($/1{,}280$) across the six continual strategies, including $200$-episode conditional \texttt{AutoTrigger} replay ($1{,}242/1{,}280 = 97.0\%$, $3.33\%$ quiet false alarms, $1.20\,\text{s}$ stream-mean latency).}
\label{fig:app_lifelong20_nondecay}
\vspace{8pt}
\includegraphics[width=0.92\linewidth]{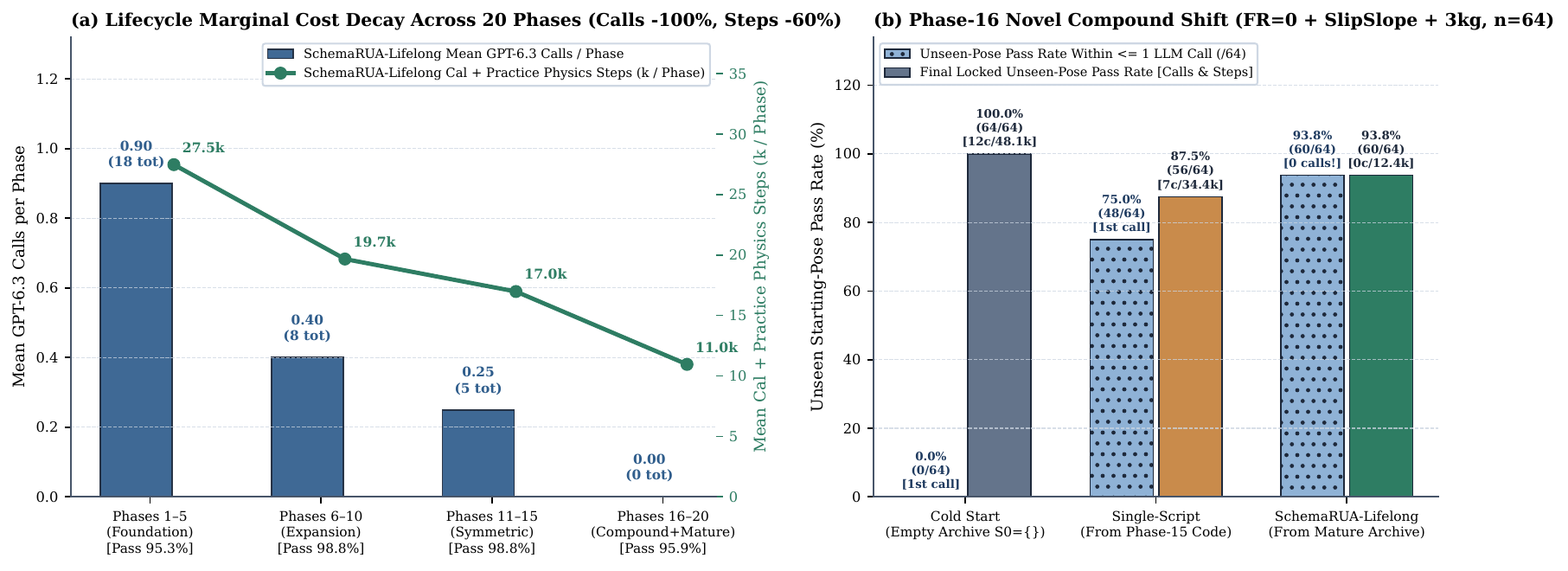}
\caption{\textbf{Quarterly marginal cost decay and Phase-16 novel compound shift transfer.} \textbf{(a)} Mean \texttt{GPT-6.3} calls/phase ($0.90 \to 0.00$) and mean calibration plus practice physics steps/phase ($27.5\text{k} \to 11.0\text{k}$, $-60.1\%$) across Quarters~Q1--Q4. \textbf{(b)} Phase-16 compound shift (\texttt{D\_FR\_SLIP020}, $n=64$ unseen trials) pass rates within $\le 1$ call and final locked evaluation from $\mathcal{S}_0 = \varnothing$, single-script Phase~15, and the 15-phase archive ($60/64$ at $0$ calls). Calls are totals across four streams; steps are means per stream.}
\label{fig:app_lifelong20_compounding}
\end{figure}

To evaluate whether programmatic motor schemas continue scaling or degrade under code bloat and growing archive size, we run four mirror-balanced 20-phase streams from $\mathcal{S}_0 = \varnothing$ on the 12-DoF Go2 $9.0\,\text{s}$ ($4{,}500$-step, $500\,\text{Hz}$, $N_{\text{snap}}=0$) 3-stage twin-pillar gate course using frozen \texttt{gpt-6.3-astra} (\texttt{high} effort, at most $4$ synthesis rounds, $3$ dev starts/round, and $16$ disjoint unseen test starts/phase $= 1{,}280$ held-out rollouts/arm across $80$ stream-phase cells; all $66$ unique live prompt-reply transcripts, comprising $31$ \texttt{SchemaRUA-Lifelong} calls, $23$ post-Phase-2 \texttt{In-Place Overwrite} calls sharing $11$ identical Phase~1--2 prefix calls, and $12$ Phase-16 \texttt{Cold-Start} calls, pass our $53$-rule telemetry audit with $0$ forbidden hits). Across Quarters~Q1--Q4 (\texttt{P1--5}, \texttt{P6--10}, \texttt{P11--15}, \texttt{P16--20}), each stream encounters $4, 2, 1, 1$ novel arrivals ($512$ trials) and $1, 3, 4, 4$ unlabeled (phase-signaled) returns ($768$ trials) spanning eight physical conditions: healthy ground (\texttt{A}, $15.21\,\text{kg}$ whole-robot mass, $\mu=0.80$), four individual $0\,\text{N}\cdot\text{m}$ limb outages adding $1.8\,\text{N}\cdot\text{m}\cdot\text{s/rad}$ passive damping (\texttt{D\_FR}, \texttt{D\_FL}, \texttt{D\_RR}, \texttt{D\_RL}), two opposing-gravity $\mu=0.12$ icy $3.2^\circ$ cross-slopes with $3.0\,\text{kg}$ rigid torso loads (\texttt{C\_L}, \texttt{C\_R}, $18.21\,\text{kg}$ whole-robot mass, fixed inertial lateral offset with mirrored visual load marker), and a Phase-16 out-of-distribution compound shift (\texttt{D\_FR\_SLIP020}: \texttt{FR} $0\,\text{N}\cdot\text{m}$ outage plus $\mu=0.20$, $3.2^\circ$ slip cross-slope and $3.0\,\text{kg}$ offset load). On returns, the three shared-history retrieval replays (\texttt{Freeze-Latest}, \texttt{Window-2}, \texttt{Linear 1-Probe}) and novel-only \texttt{In-Place Overwrite} ($34{+}0$ calls) enforce $\texttt{allow\_learn}=0$ ($0$ revisit calls), whereas regime-blind online \texttt{SchemaRUA-Lifelong} tries the best candidate in practice if neither shortlisted skill passes and requests edits only if practice also fails ($28$ novel $+$ $3$ Stream-3 revisit calls $= 31$ total). Table~\ref{tab:app_lifelong20} splits LLM calls, calibration steps, and development steps across novel and revisit phases, and Figs.~\ref{fig:app_lifelong20_nondecay}--\ref{fig:app_lifelong20_compounding} summarize four findings:

\begin{table}[!t]
\centering
\caption{\textbf{Twenty-phase eight-regime lifelong continual benchmark from $\mathcal{S}_0 = \varnothing$ (Block A, $4$ streams $\times 20$ phases $\times 16$ unseen starts $= 1{,}280$ trials/arm) and Phase-16 novel compound shift acquisition (Block B, $64$ unseen trials, \texttt{gpt-6.3-astra}).} Costs are split explicitly into \textbf{Calls (Nov+Rev)}, \textbf{Cal.\ Steps (Nov+Rev)} for probe/fingerprint screening, and \textbf{Dev Steps (Nov+Rev)} for candidate editing.}
\label{tab:app_lifelong20}
\scriptsize
\setlength{\tabcolsep}{3.0pt}
\resizebox{\linewidth}{!}{%
\begin{tabular}{lrrrrrrl}
\toprule
\textbf{A: 20-Phase Continual Arm} & \textbf{Novel ($/512$)} & \textbf{Revisit ($/768$)} & \textbf{Total ($/1{,}280$)} & \textbf{Calls (N+R)} & \textbf{Cal.\ (N+R)} & \textbf{Dev (N+R)} & \textbf{Per-Stream ($/320$) \& Diff.\ vs.\ Ours} \\
\midrule
Freeze-Latest (Shared Replay) & $497$ ($97.1\%$) & $435$ ($56.6\%$) & $932$ ($72.8\%$) & $0\text{ rev}^\ast$ & $0.27{+}0.00\text{M}$ & $0\text{ rev}^\ast$ & $[224,228,217,263]$, $+24.4\,\text{pp}$ $[+17.8,+29.5]$ \\
Window-2 Distinct (2-Pose Replay) & $497$ ($97.1\%$) & $617$ ($80.3\%$) & $1{,}114$ ($87.0\%$) & $0\text{ rev}^\ast$ & $0.27{+}0.47\text{M}$ & $0\text{ rev}^\ast$ & $[240,312,284,278]$, $+10.2\,\text{pp}$ $[+0.9,+20.8]$ \\
Vanilla Linear 1-Probe (Replay) & $497$ ($97.1\%$) & $745$ ($97.0\%$) & $1{,}242$ ($97.0\%$) & $0\text{ rev}^\ast$ & $0.27{+}0.37\text{M}$ & $0\text{ rev}^\ast$ & $[320,312,300,310]$, $+0.2\,\text{pp}$ $[-1.4,+2.2]$ \\
In-Place Overwrite (Novel-Only) & $480$ ($93.8\%$) & $565$ ($73.6\%$) & $1{,}045$ ($81.6\%$) & $34{+}0$ & $0.15{+}0.38\text{M}$ & $0.74{+}0.00\text{M}$ & $[275,240,236,294]$, $+15.5\,\text{pp}$ $[+8.4,+21.9]$ \\
\texttt{AutoTrigger} Replay ($0$ sig.)$^\dagger$ & \text{--} & \text{--} & $1{,}242$ ($97.0\%$) & $0\text{ extra}^\dagger$ & \text{--} & \text{--} & $[320,316,311,295]$, $3.3\%$ FA, $1.20\,\text{s}$ \\
\rowcolor{OursRow} \textbf{SchemaRUA-Lifelong (Online 2s-FP)} & $\mathbf{497}$ ($\mathbf{97.1\%}$) & $\mathbf{747}$ ($\mathbf{97.3\%}$) & $\mathbf{1{,}244}$ ($\mathbf{97.2\%}$) & $\mathbf{28{+}3}$ & $0.27{+}0.48\text{M}$ & $0.67{+}0.08\text{M}$ & $[320,306,310,308]$, \gain{$+15.5\,\text{pp}$} vs.\ Overw. \\
\midrule
\textbf{B: Phase-16 Shift (\texttt{D\_FR\_SLIP020})} & \textbf{$\le 1$-Call Budget ($/64$)} & \textbf{Final ($\le 4$ edits/str)} & \textbf{$\le 1\text{c}$ Pass\,\%} & \textbf{Tot.\ Calls} & \textbf{Cal./Str.} & \textbf{Dev/Str.} & \textbf{Per-Stream ($/16$) \& Mechanism Note} \\
\midrule
Cold Start from $\mathcal{S}_0 = \varnothing$ & $0$ ($0.0\%$ at $1\text{c}$) & $\mathbf{64}$ ($100.0\%$) & $0.0\%$ & $12$ ($3.0$/str) & $0.0\text{k}$ & $48.1\text{k}$ & $[16,16,16,16]$ in $[3,3,3,3]$c ($[0,0,0,0]$ R1) \\
Single-Script Overwrite (from P15) & $48$ ($75.0\%$ at $1\text{c}$) & $56$ ($87.5\%$) & $75.0\%$ & $7$ ($1.75$/str) & $2.7\text{k}$ & $31.7\text{k}$ & $[8,16,16,16]$ in $[4,1,1,1]$c ($[0,16,16,16]$ R1) \\
\rowcolor{OursRow} \textbf{SchemaRUA-Lifelong (15-Ph.\ Lib.)} & $\mathbf{60}$ ($\mathbf{93.8\%}$ at $\mathbf{0\text{c}}$) & $60$ ($93.8\%$) & $\mathbf{93.8\%}$ & $\mathbf{0}$ ($\mathbf{0.0}$/str) & $\mathbf{9.0\text{k}}$ & $\mathbf{3.4\text{k}}^\ddagger$ & $[16,13,15,16]$ in $[0,0,0,0]$c (reused, no edits) \\
\bottomrule
\end{tabular}%
}
\par\vspace{1.5pt}
\parbox{0.98\linewidth}{\scriptsize $^\ast$Shared-history retrieval replays run at $\texttt{allow\_learn}=0$ ($0$ revisit calls, $0$ revisit dev steps) over the archive snapshots accumulated along the four \texttt{SchemaRUA-Lifelong} streams ($28$ novel $+$ $3$ Stream-3 P7/P8 revisit calls, $0.67\text{M}+0.08\text{M}=0.75\text{M}$ dev steps). Including revisit active-skill checks, \texttt{In-Place Overwrite} totals $0.53\text{M}$ cal.\ $+$ $0.74\text{M}$ dev $= 1.27\text{M}$ steps vs.\ $0.75\text{M}+0.75\text{M}=1.50\text{M}$ for \texttt{SchemaRUA-Lifelong}. $^\dagger$Conditional trigger replay testing onboard detection on entry/quiet rollouts and deploying the corresponding phase's archived skill upon trigger. $^\ddagger$Stream~2 logged a 3-pose dev check ($13.5\text{k}/4 = 3.4\text{k}$) with $0$ LLM edits.}
\end{table}

\begin{enumerate}[leftmargin=1.6em,itemsep=1.5pt]
  \item \textbf{Shared-History Forgetting vs.\ Single-Script Editing (Table~\ref{tab:app_lifelong20}A, Fig.~\ref{fig:app_lifelong20_nondecay}a,b):} Under strict $\texttt{allow\_learn}=0$ retrieval on identical archive histories ($0$ revisit calls across all $48$ returns $= 768$ trials), \texttt{Freeze-Latest} passes $435/768$ ($56.6\%$), \texttt{Window-2} passes $617/768$ ($80.3\%$, checking $70$ candidates across $109$ two-pose walks), and \texttt{Linear 1-Probe} passes $745/768$ ($97.0\%$ in $85$ walks, $+40.4\,\text{pp}$ over current-only). In the end-to-end system comparison, novel-phase \texttt{In-Place Overwrite} ($34$ novel calls, $0$ revisit calls, $11$ failed revisit calibrations without re-editing) expands mean script length from $416$ lines (Phase~1) to $853.8$ lines over Phases~3--5 ($854.5, 854.5, 852.5$), peaking at $1{,}399$ lines ($44{,}770$ characters) on Stream~0 Phase~3. On Stream~0 Phase~16 it reaches $8/16$ after $4$ calls, and on Stream~2 Phase~5 (\texttt{D\_RL} edited atop \texttt{C\_L}) it scores $0/16$ after $4$ calls ($69{,}992$ steps vs.\ $16/16$ in $1$ call for \texttt{SchemaRUA-Lifelong}), yielding $1{,}045/1{,}280$ ($81.6\%$). While online \texttt{SchemaRUA-Lifelong} spends $3$ revisit calls on Stream~3 Phases~7--8 (\texttt{C\_R}, \texttt{D\_RR}), both systems spend strictly $0$ revisit calls across Streams~0--2, where \texttt{SchemaRUA-Lifelong} passes $561/576$ ($97.4\%$) vs.\ $395/576$ ($68.6\%$, $+166$ return trials, $+28.8\,\text{pp}$) for \texttt{In-Place Overwrite} ($n=4$ streams for Table~\ref{tab:app_lifelong20} paired intervals).
  \item \textbf{Constant-Probe-Budget Response-Fingerprint Pre-Filtering (At Most Two Candidates; Alg.~\ref{alg:app_lifelong_fp}):} Compared with \texttt{Linear 1-Probe} ($1{,}242/1{,}280 = 97.0\%$, one single-seed misselection on Stream~2 Phase~19 scoring $0/16$), \texttt{SchemaRUA-Lifelong} runs one $2.0\,\text{s}$ ($1{,}000$-step) diagnostic rollout under $p_1$ to extract an 18-D proprioceptive response fingerprint and tests at most the Top-2 archived candidates on two calibration poses. Calibration directly confirmed an archived program at zero model calls on $44/48$ returns and $9/32$ first encounters, while on $2$ additional returns and $1$ first encounter (Stream~2 Phase~16) the unchanged initial candidate passed all three practice starts with zero model calls (arrival sequences in Table~\ref{tab:app_lifelong20_schedule}). Across the $32$ Q3--Q4 return phases, Top-2 pre-filtering averaged $10{,}017$ calibration steps/phase ($-15.6\%$ vs.\ $11{,}862$ for linear two-pose scanning; linear one-probe averaged $7{,}503$), selected a fallback candidate passing $11/16$ on Stream~2 Phase~19 (where both Top-2 candidates failed two-pose confirmation, vs.\ $0/16$ for linear one-probe), and reached $1{,}244/1{,}280$ ($97.2\%$; Stream~0 passed $320/320 = 100\%$ in $6$ calls with $0$ calls across Phases~13--20; \texttt{clean\_slate\_triggers $= 0/80$}).
  \item \textbf{Quarterly Cost Decay and Compound-Fault Reuse Without Code Edits (Table~\ref{tab:app_lifelong20}B, Fig.~\ref{fig:app_lifelong20_compounding}a,b):} Across Q1--Q4 ($320$ unseen trials/quarter), \texttt{SchemaRUA-Lifelong} sustains $95.3\%, 98.8\%, 98.8\%, 95.9\%$ unseen pass rates while mean LLM calls decay from $0.90 \to 0.40 \to 0.25 \to 0.00$/phase ($18, 8, 5, 0$ total calls) and mean adaptation physics steps drop by $60.1\%$ ($27.5\text{k} \to 11.0\text{k}$). This decay reflects both coverage of the eight conditions ($4, 2, 1, 1$ novel arrivals) and reuse without code edits on Phase~16's unseen compound shift \texttt{D\_FR\_SLIP020}: archived 3-leg schemas pass $60/64$ ($93.8\%$) unseen trials at $0$ LLM calls ($9.0\text{k}$ calibration $+$ $3.4\text{k}$ practice steps/stream), whereas cold start from $\mathcal{S}_0 = \varnothing$ scores $0/64$ within $\le 1$ call ($12$ calls and $48.1\text{k}$ dev steps/stream to reach $64/64$) and single-script overwrite from Phase~15 passes $48/64$ ($75.0\%$) after $1$ call/stream and $56/64$ ($87.5\%$) after $7$ calls.
  \item \textbf{Conditional Shift-Trigger Replay via \texttt{AutoTrigger} (Fig.~\ref{fig:app_lifelong20_nondecay}b):} We evaluated a conditional trigger replay across $200$ episode slots ($4$ inherited initial phases, $76$ transition checks, and $120$ unchanged continuation checks $= 196$ actively monitored episodes) monitoring four simulator-derived body envelopes after the $0.5\,\text{s}$ stand-up transient without receiving phase-boundary signals: body tilt $> 0.38\,\text{rad}$ for $0.25\,\text{s}$, base height $< 0.19\,\text{m}$, lateral drift outside corridor bounds, or terminal box-hold miss. The detector triggered on $39/76$ transitions with $1.20\,\text{s}$ stream-mean latency ($1.21\,\text{s}$ pooled across the $39$ triggers), upon which the replay used the archived controller and held-out outcome recorded for that online phase; across the $37$ non-triggered transitions, testing the active controller directly yielded $35$ at $16/16$, one at $12/16$, and one harmful miss at $1/16$, alongside $4/120$ ($3.33\%$) false alarms counted on unchanged episodes. The resulting $1{,}242/1{,}280$ ($97.03\%$; coincidentally equal to \texttt{Linear 1-Probe}) is conditional on the existing archive and does not measure an independently trained trigger-driven system.
\end{enumerate}

\begin{table}[!t]
\centering
\caption{\textbf{Exact 20-phase regime arrival sequences across Streams~0--3 (\texttt{protocol.json}).} Bold labels mark each regime's first arrival in that stream ($8$ novel arrivals and $12$ returns per stream; \texttt{SLIP} denotes Phase~16's compound shift \texttt{D\_FR\_SLIP020}).}
\label{tab:app_lifelong20_schedule}
\scriptsize
\setlength{\tabcolsep}{2.4pt}
\begin{tabularx}{\linewidth}{l>{\raggedright\arraybackslash}X}
\toprule
\textbf{Stream} & \textbf{Phases $\mathrm{P1} \to \mathrm{P20}$ (\textbf{Bold} = First Encounter, Plain = Return)} \\
\midrule
Stream~0 & $\mathbf{A} \to \mathbf{D\_FR} \to \mathbf{D\_FL} \to \mathrm{D\_FR} \to \mathbf{C\_L} \to \mathbf{D\_RR} \to \mathrm{D\_FL} \to \mathrm{A} \to \mathbf{C\_R} \to \mathrm{D\_FR} \to \mathrm{C\_L} \to \mathbf{D\_RL} \to \mathrm{D\_RR} \to \mathrm{C\_R} \to \mathrm{D\_FL} \to \mathbf{SLIP} \to \mathrm{D\_RL} \to \mathrm{C\_L} \to \mathrm{D\_FR} \to \mathrm{SLIP}$ \\
Stream~1 & $\mathbf{A} \to \mathbf{D\_FL} \to \mathbf{D\_FR} \to \mathrm{D\_FL} \to \mathbf{C\_R} \to \mathbf{D\_RL} \to \mathrm{D\_FR} \to \mathrm{C\_R} \to \mathbf{C\_L} \to \mathrm{D\_RL} \to \mathrm{A} \to \mathbf{D\_RR} \to \mathrm{D\_FL} \to \mathrm{C\_L} \to \mathrm{D\_RR} \to \mathbf{SLIP} \to \mathrm{C\_R} \to \mathrm{D\_RL} \to \mathrm{SLIP} \to \mathrm{D\_FL}$ \\
Stream~2 & $\mathbf{A} \to \mathbf{D\_RR} \to \mathbf{C\_L} \to \mathrm{D\_RR} \to \mathbf{D\_RL} \to \mathbf{D\_FR} \to \mathrm{C\_L} \to \mathrm{D\_RL} \to \mathbf{C\_R} \to \mathrm{A} \to \mathrm{D\_FR} \to \mathbf{D\_FL} \to \mathrm{C\_R} \to \mathrm{D\_RR} \to \mathrm{D\_FL} \to \mathbf{SLIP} \to \mathrm{C\_L} \to \mathrm{D\_FL} \to \mathrm{SLIP} \to \mathrm{C\_R}$ \\
Stream~3 & $\mathbf{A} \to \mathbf{D\_RL} \to \mathbf{C\_R} \to \mathrm{D\_RL} \to \mathbf{D\_RR} \to \mathbf{D\_FL} \to \mathrm{C\_R} \to \mathrm{D\_RR} \to \mathbf{C\_L} \to \mathrm{D\_FL} \to \mathrm{C\_L} \to \mathbf{D\_FR} \to \mathrm{A} \to \mathrm{D\_RL} \to \mathrm{D\_FR} \to \mathbf{SLIP} \to \mathrm{D\_RR} \to \mathrm{C\_R} \to \mathrm{D\_FL} \to \mathrm{SLIP}$ \\
\bottomrule
\end{tabularx}
\end{table}

\clearpage
\section{Mechanistic Case Studies and Failure Mode Forensics}
\label{app:case_studies}

\begin{figure}[htbp]
\centering
\includegraphics[width=0.97\linewidth]{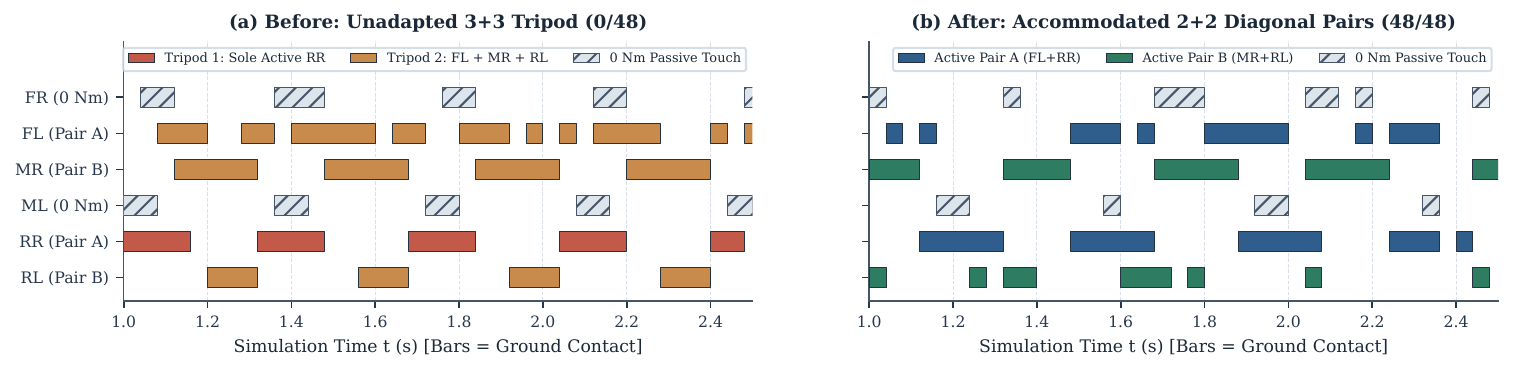}
\caption{\textbf{Equal $1.5\,\text{s}$ foot-contact intervals on held-out 18-DoF Hexapod Dual-Dead ($\mathrm{FR}+\mathrm{ML}=0\,\text{N}\cdot\text{m}$) before ($3{+}3$ tripod, $0/48$) and after ($2{+}2$ diagonal pairs, $48/48$) skill accommodation (Case Study~G.1).}}
\label{fig:app_hexapod_contact}
\end{figure}

We inspect shortened and reformatted excerpts from five recorded controllers synthesized during formal runs, covering three structural discoveries and two failure-mode forensics.

\begin{casestudy}{Case Study G.1: Zero-Hint $3{+}3 \to 2{+}2$ Gait Accommodation on 18-DoF Hexapod (Exp 10B, 16/16 Pass)}
\textbf{Physical Context \& Sanitized Telemetry:} Under undisclosed zeroing of $\mathrm{FR}$ (joints $0..2$) and $\mathrm{ML}$ (joints $9..11$) to $0\,\text{N}\cdot\text{m}$, the healthy $3{+}3$ tripod controller failed all $16$ tests because its clean forward distance reached only $0.874\text{--}0.914\,\text{m}$, below the $0.95\,\text{m}$ target (Fig.\ref{fig:app_hexapod_contact}a). In the first four practice trials, $\mathrm{FR}$ and $\mathrm{ML}$ recorded joint-speed RMS values of $0.405\text{--}0.466\,\text{rad/s}$, compared with $1.097\text{--}1.677\,\text{rad/s}$ on the four powered legs, with $\mathrm{FR}$/$\mathrm{ML}$ contact duty ranging from $17.0\%$ to $22.1\%$. The revised controller paired the four powered legs into two alternating diagonal groups, $(\mathrm{FL}=1,\mathrm{RR}=4)$ and $(\mathrm{MR}=2,\mathrm{RL}=5)$, passing $16/16$ unseen tests (Fig.\ref{fig:app_hexapod_contact}b).

\begin{lstlisting}[style=physcicode]
# Reformatted Excerpt of Promoted Controller (Exp 10B, Run 0, sha256: 9e07cac448..., 16/16 Unseen Pass):
def step(obs, dt, memory):
    if memory is None: memory = {}
    t = obs["time_s"]
    q, dq, b = obs["q"], obs["dq"], obs["body"]
    roll, pitch, pos, yaw = b["roll_rad"], b["pitch_rad"], b["position"], b["yaw_rad"]
    steer = max(-0.78, min(0.70, -0.49 - 1.15 * yaw - 2.3 * pos[1]))
    ramp = min(1.0, max(0.0, (t - 0.28) / 0.24))
    ph0 = max(0.0, t - 0.28) * 2.65
    out = []
    for l in range(6):
        r = 1.0 if l % 2 == 0 else -1.0
        fore = [1.0, 1.0, 0.0, 0.0, -1.0, -1.0][l]
        # Rewritten from healthy [0, 0.5, 0.5, 0, 0, 0.5] to 2+2 diagonal (FL=1,RR=4) vs (MR=2,RL=5)
        ph = (ph0 + [0.0, 0.0, 0.5, 0.5, 0.0, 0.5][l]) % 1.0
        duty, amp, ti = 0.61, 0.34 * (1.0 + r * steer), -0.18
        bias = 0.18 if l == 2 else 0.0
        fe = 0.44 * min(1.0, t / 0.28) + 0.5 * r * roll + 0.55 * pitch * fore
        if ph < duty:
            sw = 1.0 - 2.0 * ph / duty
        else:
            s = (ph - duty) / (1.0 - duty)
            sw = -math.cos(math.pi * s)
            fe -= ramp * 0.39 * math.sin(math.pi * s)
        cy = r * (bias * min(1.0, t / 0.28) + ramp * amp * sw)
        if l == 0 or l == 3: cy = r * 0.10 * ramp * sw
        for j in range(3):
            i = 3 * l + j
            ref = [cy, r * fe, r * ti][j]
            out.append(max(-28.0, min(28.0, 68.0 * (ref - q[i]) - 1.6 * dq[i])))
    return out, memory
\end{lstlisting}
\end{casestudy}

\begin{casestudy}{Case Study G.2: Autonomous 3-Leg Barycentric Skill Re-Bootstrapping on Go2 M3 (13/16 Pass)}
\textbf{Physical Context:} Under complete $0\,\text{N}\cdot\text{m}$ motor loss on Go2 $\mathrm{FR}$ (joints $0..2$), the four fixed-template optimizers score $0/48$ (each averaging at most $0.22\,\text{m}$ of clean progression). Without fault labels, SchemaRUA Run~1 detects forward-right collapse over leg~0, zeroes leg-0 support weight (\texttt{ws[0] = 0}), and solves 2-D barycentric CoM load allocation across the $(\mathrm{FL}=1, \mathrm{RR}=2, \mathrm{RL}=3)$ support triangle:

\begin{lstlisting}[style=physcicode]
# Shortened Excerpt of Promoted Controller (Exp 05 M3, Run 1, sha256: d2d46e1c63..., 13/16 Pass):
tx, ty = (-my - z * fx) / fz, (mx - z * fy) / fz
ax, ay = xs[1] - xs[3], ys[1] - ys[3]
bx, by = xs[2] - xs[3], ys[2] - ys[3]
det = min(-0.012, ax * by - ay * bx)
w1 = ((tx - xs[3]) * by - (ty - ys[3]) * bx) / det
w2 = (ax * (ty - ys[3]) - ay * (tx - xs[3])) / det
# Zeroes disabled FR leg-0 weight; allocates vertical load over (FL, RR, RL) triangle:
ws = [0.0, max(0.01, min(1.0, w1)), max(0.01, min(1.0, w2)), max(0.01, min(1.0, 1.0 - w1 - w2))]
\end{lstlisting}
\end{casestudy}

\begin{casestudy}{Case Study G.3: Zero-Hint 10-DoF 3D Biped Walk \& Stop (Exp 10A, 16/16 Pass)}
\textbf{Inspection:} Under the zero-hint prompt, Run~1 derives analytic 2-link leg inverse kinematics, blends torso attitude damping (\texttt{64*roll + 10*gx}, \texttt{85*pitch + 12*gy}), and latches a smooth $0.7\,\text{s}$ deceleration ramp once $x > 0.54\,\text{m}$ (\texttt{memory["stop"]}):

\begin{lstlisting}[style=physcicode]
# Reformatted Excerpt of Promoted Controller (Exp 10A Zero-Hint, Run 1, 16/16 Unseen Pass):
def step(obs, dt, memory):
    if memory is None: memory = {}
    t, b, q, dq = obs["time_s"], obs["body"], obs["q"], obs["dq"]
    roll, pitch, yaw = b["roll_rad"], b["pitch_rad"], b["yaw_rad"]
    gx, gy, gz = obs["imu_gyro"]
    vx, vy, vz = b["velocity_world"]
    xx, y, z = b["position"]
    a, T = [], 0.76
    u = max(0.0, (t - 0.5) / T); p = u - int(u)
    ramp = min(1.0, max(0.0, (t - 0.32) / 0.32))
    if xx > 0.54 and memory.get("stop", -1) < 0: memory["stop"] = t
    if memory.get("stop", -1) >= 0: ramp *= max(0.0, 1.0 - (t - memory["stop"]) / 0.7)
    for i in range(2):
        j, s = 5 * i, 1 - 2 * i
        ph = (p + 0.5 * i) % 1.0
        h, stride = 0.551, 0.083
        if ph < 0.58:
            x, lift = stride * (0.5 - ph / 0.58), 0.0
        else:
            f = (ph - 0.58) / 0.42
            x, lift = stride * (f * f * (3 - 2 * f) - 0.5), 0.044 * (math.sin(math.pi * f) ** 1.6)
        x = x * ramp + 0.004; h = h - ramp * lift
        k = 2 * math.acos(min(0.995, math.sqrt(h * h + x * x) / 0.6))
        hip = -0.5 * k - math.atan2(x, h); ank = -hip - k
        ro = -(0.037 * math.cos(2 * math.pi * (p - 0.28)) * ramp) / h + 0.008 * s
        if ph > 0.58: ro += ramp * max(-0.08, min(0.08, 0.13 * vy + 0.15 * y)) * math.sin(math.pi * f)
        w = 0.5 * (1 - ramp) + max(0.0, min(1.0, (0.65 - ph) / 0.10, ph / 0.09 + 0.35)) * ramp
        a.extend([230*(ro-q[j])-9*dq[j]+w*(64*roll+10*gx), 110*(-0.4*yaw-q[j+1])-5*dq[j+1]+w*(15*yaw+2*gz),
                  245*(hip-q[j+2])-9*dq[j+2]+w*(85*pitch+12*gy), 275*(k-q[j+3])-10*dq[j+3]-w*41.4*math.sin(k*0.5),
                  160*(ank-q[j+4])-7*dq[j+4]-w*(32*pitch+6*gy+18*vx)])
    return a, memory
\end{lstlisting}
\end{casestudy}

\begin{casestudy}{Case Study G.4 (Failure Forensics): When Short-Term Controller Memory Hurts on Slippery Ground}
\textbf{Mechanistic Comparison (Go2 Ice-Slope M2 in \texttt{clean\_v1}, $\mu=0.12$ Ice + $3.2^\circ$ Slope, Nominal $15.21\,\text{kg}$ Whole-Robot Mass):} Comparing failed stateful Run~1 ($0/16$ pass) with successful stateless Run~0 ($16/16$ pass) illustrates the filter analysis in Lemma~\ref{prop:slip_windup}. Stateful Run~1 wrote first-order exponential finite-difference filters on both forward and lateral speeds (\texttt{vx}, \texttt{vy} $= 0.976\,m + 0.024\,\Delta p / \Delta t$, bounded gain with low-frequency group delay $\tau_{\text{group}} \approx 81.3\,\text{ms}$ relative to sampled velocity and characteristic time scale $\Delta t/(1-\lambda) \approx 83.3\,\text{ms}$) at a $3.0\,\text{Hz}$ trot without gyro yaw damping. In our controlled replay (\texttt{scripts/run\_g4\_single\_line\_filter\_replay.py}), replacing either the single exponential \texttt{vy} filter line (\texttt{audit/g4\_vy\_only\_single\_line\_diff.patch}) or both the \texttt{vx} and \texttt{vy} filter lines (\texttt{audit/g4\_both\_vxy\_two\_line\_diff.patch}) with instantaneous world velocity leaves Run~1 at $0/16$ across all $16$ unseen test starts (mean score $0.309$ to $0.306$ in both patches). Replacing the filters alone did not recover success; the successful stateless Run~0 controller also used a slower gait ($2.45\,\text{Hz}$ vs.\ $3.0\,\text{Hz}$) and instantaneous \texttt{imu\_gyro} yaw-rate feedback:
\begin{lstlisting}[style=physcicode]
# [FAILED STATEFUL RUN 1, 0/16 Pass] Exponential finite-difference lag (tau_lag = 83.3 ms) + 3.0 Hz gait:
vy = 0.976 * memory.get("vy", 0.0) + 0.024 * (y - memory.get("y", y)) / dt
memory["vy"], memory["y"] = vy, y
steer = max(-0.7, min(0.75, 1.35 * (0.40 - yaw) - 1.65 * y - 0.5 * vy))

# [PROMOTED STATELESS RUN 0, 16/16 Pass] Instantaneous gyro damping + 2.45 Hz clock-indexed phase:
w = obs.get("imu_gyro", [0.0, 0.0, 0.0])
walk = max(0.0, t - 0.70)
ph = (walk * 2.45 + (0.5 if i == 1 or i == 2 else 0.0)) % 1.0
steer = max(-0.60, min(0.60, -1.10 * yaw - 2.5 * y + 0.63 - 0.14 * w[2]))
\end{lstlisting}
\end{casestudy}

\begin{casestudy}{Case Study G.5 (Failure Forensics): Why One-Shot \texttt{C2C-Inspired} Drops to 4/48 on Go2 M3}
\textbf{Inspection:} Under Go2 partial loss (M1) and Hexapod 10B, \texttt{C2C-Inspired} synthesizes a viable Round-1 template and diagonal CMA-ES tunes its parameters to $48/48$. Under complete Go2 FR zero-torque loss (M3), all three one-shot runs received the healthy parent's failure traces and identified a front-right leg problem, generating parameterized templates with different phase offsets; after parameter search ($53.7\text{k}\text{--}72.0\text{k}$ steps), the promoted controllers passed $0/16$, $4/16$, and $0/16$ unseen tests ($4/48 = 8.3\%$). Under the same zero-delay fault, stateless multi-round SchemaRUA passed $29/48$ tests ($60.4\%$), showing that identifying the affected leg did not guarantee a working one-shot template without follow-up rollout revisions.
\end{casestudy}

\section{Limitations, Broader Impacts, and Sim-to-Real Safety Guardrails}
\label{app:limitations}

\textbf{Detailed Limitations.}
(1) \emph{Simulation Scope and Phase-Boundary Signaling:} All quantitative learning loops run in MuJoCo simulation with harness-signaled phase boundaries; while App.\ref{app:lifelong20} audits onboard attitude-and-height envelope detection via conditional replay across $200$ unlabeled episodes ($3.3\%$ quiet false alarms, $1.20\,\text{s}$ latency), closing fully online trigger-driven synthesis, gradual wear, external standardized locomotion suites (\textit{e.g.}, \texttt{dm\_control}~\cite{tunyasuvunakool2020dmcontrol}), and physical hardware under thermal derating and footpad compliance is an important next step. (2) \emph{Long-Horizon Variance and Pre-Selected Memory Mode:} On $60\,\text{s}$ 5-obstacle Barkour from $\mathcal{S}_0 = \varnothing$, $2/5$ runs complete all five obstacles while $3/5$ plateau after weave poles, and memory mode $\mu_{\text{mem}} \in \{\texttt{slot}, \texttt{stateless}\}$ is pre-selected per task family rather than chosen online. (3) \emph{Single-Seed Probe Fallback and Severe-Outage Onboard Self-Evaluation:} When all candidates fail a single calibration start, fallback scoring can misselect in larger archives (\textit{e.g.}, Run~07 icy-slope return in Table~\ref{tab:fullloop_main}B), while replacing external post-trial displacement and contact judging with purely onboard estimates under dead-limb shock introduces marked self-assessment divergence ($42/128$ vs.\ $118/128$ in Table~\ref{tab:q3_rebootstrapping}A). (4) \emph{Contact-Rich Manipulation:} Both programmatic synthesis and 12-D CEM remain below $10\%$ strict hold on randomized box pushing under noisy delayed detection, motivating hybrid architectures pairing SchemaRUA skill governance with learned visuomotor policies.

\textbf{Broader Impacts and Hardware Safety Guardrails.}
Synthesizing human-readable Python torque skills enables engineers to inspect torque bounds, feedback signs, and support equations line-by-line before deployment, unlike black-box neural weights. Because executing synthesized motor code on physical legged robots carries collision risks if unguarded, hardware deployment needs multi-layer runtime safeguards: static AST sandboxing (Table~\ref{tab:app_ast_rules}), joint torque and slew-rate limiters, real-time attitude/height soft-crouch E-stops, and sim-in-the-loop screening before hardware execution.

\section{Reproducibility Package Layout and Rollout Video Index}
\label{app:reproducibility}

The release bundle (\texttt{arxiv\_v1\_release/}) packages the manuscript LaTeX sources, simulation harnesses, frozen evaluator configs, raw prompt-reply transcripts, continual and delayed-fault experiment directories (\texttt{followup\_20261216/}, \texttt{followup\_20261220/}, and \texttt{followup\_20261222\_lifelong20/}), the 80-stage lifelong selection ledger (\texttt{audit/lifelong20\_80stage\_selection\_ledger.csv}), offline recomputation and contact-audit pipelines (\texttt{scripts/recompute\_results.py}, \texttt{scripts/verify\_followup\_results.py}), and deterministic skill replay scripts (\texttt{scripts/replay\_controllers.py}). Table~\ref{tab:app_videos} indexes $15$ representative HUD-annotated $1.0\times$ real-time \texttt{.mp4} rollout videos in \texttt{media/videos/} (internal artifact filenames and legacy Python symbols retain the project's initial code-name prefix \texttt{physci\_} to preserve evidence paths), reporting clean pre-fall forward progress $x_{\text{clean}}$ across both successful SchemaRUA skills and representative failure cases.

\begin{table}[htbp]
\centering
\caption{\textbf{Index of 15 representative deterministic $1.0\times$ real-time MuJoCo rollout videos (\texttt{media/videos/}).} Reports clean upright forward progress $x_{\text{clean}}$ (m) across successful SchemaRUA skills and representative failure rollouts.}
\label{tab:app_videos}
\scriptsize
\setlength{\tabcolsep}{1.5pt}
\begin{tabularx}{\linewidth}{>{\raggedright\arraybackslash}Xl>{\raggedright\arraybackslash}p{2.35cm}ccr}
\toprule
\textbf{Video File (\texttt{media/videos/})} & \textbf{Condition} & \textbf{Method} & \textbf{Seed} & \textbf{Ctrl.\ SHA} & \textbf{$x_{\text{clean}}$ (m)} \\
\midrule
\texttt{v01\_go2\_healthy\_parent\_nominal.mp4} & Go2 Healthy & Healthy (\texttt{PASS}) & \texttt{50001} & \texttt{bbda5499} & $1.542$ \\
\texttt{v02\_go2\_m1\_unadapted\_failure.mp4} & Go2 M1 ($-72\%$) & Unadapted (\texttt{FAIL}) & \texttt{51101} & \texttt{bbda5499} & $0.911$ \\
\texttt{v03\_go2\_m2\_unadapted\_failure.mp4} & Go2 M2 (Ice, nom.) & Unadapted (\texttt{FAIL}) & \texttt{51101} & \texttt{bbda5499} & $0.333$ \\
\texttt{v04\_go2\_m1\_cmaes16\_clean\_v1.mp4} & Go2 M1 ($-72\%$) & CMA-ES-16 (\texttt{PASS}) & \texttt{51101} & \texttt{21d75e57} & $1.601$ \\
\texttt{v05\_go2\_m1\_physci\_clean\_v1.mp4} & Go2 M1 ($-72\%$) & SchemaRUA (\texttt{OURS}) & \texttt{51101} & \texttt{66333492} & $1.896$ \\
\texttt{v06\_go2\_m2\_cmaes16\_clean\_v1.mp4} & Go2 M2 (Ice, nom.) & CMA-ES-16 (\texttt{FAIL}) & \texttt{51101} & \texttt{4f0626f4} & $0.967$ \\
\texttt{v07\_go2\_m2\_physci\_clean\_v1.mp4} & Go2 M2 (Ice, nom.) & SchemaRUA R2 (\texttt{OURS}) & \texttt{51101} & \texttt{7986cf28} & $2.502$ \\
\texttt{v07\_go2\_m2\_physci\_clean\_v1\_failed\_lineage.mp4} & Go2 M2 (Ice, nom.) & SchemaRUA R1 (\texttt{FAIL}) & \texttt{51101} & \texttt{35a90153} & $0.380$ \\
\texttt{v07b\_go2\_m3\_cmaes16\_failure.mp4} & Go2 M3 ($0\,\text{N}\cdot\text{m}$) & CMA-ES-16 (\texttt{FAIL}) & \texttt{51101} & \texttt{3358a2d7} & $0.079$ \\
\texttt{v07c\_go2\_m3\_physci\_clean\_v1.mp4} & Go2 M3 ($0\,\text{N}\cdot\text{m}$) & SchemaRUA R1 (\texttt{OURS}) & \texttt{51102} & \texttt{d2d46e1c} & $1.355$ \\
\texttt{v07c\_go2\_m3\_physci\_clean\_v1\_failed\_lineage.mp4} & Go2 M3 ($0\,\text{N}\cdot\text{m}$) & SchemaRUA R2 (\texttt{FAIL}) & \texttt{51101} & \texttt{0d78a16b} & $0.000$ \\
\texttt{v08\_hexapod\_healthy\_3plus3\_tripod.mp4} & Hex.\ Healthy & $3{+}3$ Parent (\texttt{PASS}) & \texttt{102101} & \texttt{be4a70cd} & $1.867$ \\
\texttt{v09\_hexapod\_severed\_unadapted\_failure.mp4} & Hex.\ $2{\times}0\,\text{N}\cdot\text{m}$ & Unadapted (\texttt{FAIL}) & \texttt{102101} & \texttt{be4a70cd} & $0.900$ \\
\texttt{v10\_hexapod\_severed\_physci\_clean\_v1.mp4} & Hex.\ $2{\times}0\,\text{N}\cdot\text{m}$ & SchemaRUA $2{+}2$ (\texttt{OURS}) & \texttt{102101} & \texttt{9e07cac4} & $1.496$ \\
\texttt{v11\_biped3d\_empty\_lib\_walk\_clean\_v1.mp4} & 3D Biped 0-Hint & SchemaRUA (\texttt{OURS}) & \texttt{101101} & \texttt{4ce7c4ab} & $0.637$ \\
\bottomrule
\end{tabularx}
\end{table}

\end{document}